\documentclass{article} %
\usepackage{iclr2027_conference,times}

\usepackage{amsmath,amsfonts,bm}

\def\eqref#1{equation~\ref{#1}}

\def\1{\bm{1}}

\DeclareMathAlphabet{\mathsfit}{\encodingdefault}{\sfdefault}{m}{sl}
\SetMathAlphabet{\mathsfit}{bold}{\encodingdefault}{\sfdefault}{bx}{n}

\usepackage{hyperref}
\usepackage{url}
\usepackage{graphicx}
\usepackage{booktabs}
\usepackage{float}
\usepackage{amssymb}
\usepackage{multirow}
\usepackage[table]{xcolor}
\usepackage{fancyvrb}
\usepackage{array}
\usepackage{tabularx}
\newcommand{\lightrule}{\arrayrulecolor{black!20}\hline\arrayrulecolor{black}}
\DefineVerbatimEnvironment{prompt}{Verbatim}%
  {fontsize=\footnotesize, frame=single, framerule=0.4pt, framesep=5pt, rulecolor=\color{black!35}}
\graphicspath{{figures/}}
\usepackage{todonotes}
\usepackage{csquotes}
\usepackage{siunitx}
\title{Getting It Right, Under Constraint:\\Evaluating and Improving LLM Creativity}

\author{%
\parbox[t]{\dimexpr\textwidth-2\tabcolsep\relax}{\centering
\vspace*{2pt}
\mbox{Zahra Dehghanighobadi$^{1}$}\quad
\mbox{Kilian Rue{\ss}$^{2}$}\quad
\mbox{Jarno Tuominen$^{3}$}\quad
\mbox{Steffen Eger$^{4}$}\quad
\mbox{Christoph Hertrich$^{2}$}\quad
\mbox{Yuki M. Asano$^{1}$}\\[4pt]
\normalfont
$^{1}$Fundamental AI Lab, University of Technology Nuremberg\\
$^{2}$Applied Discrete Mathematics Lab, University of Technology Nuremberg\\
$^{3}$Department of Psychology and Speech-Language Pathology, University of Turku\\
$^{4}$Natural Language Learning \& Generation Lab, University of Technology Nuremberg\\[2pt]
\texttt{zahra.dehghanighobadi@utn.de}\quad
\url{https://llm-creativity.github.io/}
}}

\newcommand{\gobble}{\ifhmode\unskip\fi\ignorespaces}
\newcommand{\yuki}[1]{\gobble}
\newcommand{\kilian}[1]{\gobble}
\newcommand{\chris}[1]{\gobble}
\newcommand{\zahra}[1]{\gobble}
\newcommand{\zresp}[1]{\gobble}
\newcommand{\zrev}[1]{\gobble}
\newcommand{\kr}[2][]{\gobble}
\newcommand{\zr}[2][]{\gobble}

\definecolor{harngreen}{RGB}{27,175,122}
\definecolor{harnred}{RGB}{220,38,38}

\newcommand{\uph}[1]{{\setlength{\fboxsep}{1pt}\colorbox{harngreen!25}{\tiny\makebox[2.5em][r]{$\uparrow$#1}}}\,}
\newcommand{\dnh}[1]{{\setlength{\fboxsep}{1pt}\colorbox{harnred!22}{\tiny\makebox[2.5em][r]{$\downarrow$#1}}}\,}
\newcommand{\keep}[1]{{\setlength{\fboxsep}{0.5pt}\colorbox{harngreen!25}{#1}}}
\newcommand{\dnb}[1]{\makebox[2.0em][l]{\dnh{#1}}}
\newcommand{\nob}{\makebox[2.0em][l]{}}
\newcommand{\cd}[3]{\dnb{#1}\makebox[1.8em][r]{#2}\makebox[2.1em][l]{\,{\tiny(#3)}}}
\newcommand{\cz}[2]{\nob\makebox[1.8em][r]{#1}\makebox[2.1em][l]{\,{\tiny(#2)}}}
\newcommand{\cell}[3]{\makebox[2.0em][l]{#1}\makebox[1.8em][r]{#2}\makebox[2.1em][l]{\hspace{0.3em}{\tiny(#3)}}}
\newcommand{\dv}[2]{\dnb{#1}\makebox[1.8em][r]{#2}}
\newcommand{\bv}[2]{\makebox[2.0em][l]{#1}\makebox[1.8em][r]{#2}}
\newcommand{\bvs}[2]{\makebox[18pt][l]{#1}\makebox[15pt][r]{#2}}
\newcommand{\hh}[1]{\makebox[18pt][l]{}\makebox[15pt][c]{#1}}

\newlength{\changew}\newlength{\valuew}
\newcommand{\dcell}[2]{\makebox[\changew][l]{\dnh{#1}}\,\makebox[\valuew][r]{#2}}
\newcommand{\tcell}[1]{\makebox[\changew][l]{}\,\makebox[\valuew][r]{#1}}
\AtBeginDocument{\settowidth{\changew}{\footnotesize\dnh{00.0}}\settowidth{\valuew}{\footnotesize 00.0}}

\newcommand{\vcell}[1]{\makebox[\valuew][r]{#1}}
\newcommand{\ucell}[2]{\makebox[\changew][l]{\uph{#1}}\,\makebox[\valuew][r]{#2}}

\hypersetup{colorlinks=true, citecolor=[rgb]{0.0,0.2,0.5}, linkcolor=black, urlcolor=black}
\iclrfinalcopy
\begin{document}
\addtocontents{toc}{\protect\setcounter{tocdepth}{-1}}

\maketitle
\lhead{Preprint.}

\begin{abstract}
One psychological account defines creativity as \emph{constrained problem solving}, shaped by five situational factors: pressure, pleasure, opportunity, prototypes (earlier works to imitate and transform), and helpers.
Current creativity benchmarks for large language models (LLMs) vary none of these factors.
Their evaluation either scores correctness with the conventional route open or closes it without comparing against an unconstrained counterpart, and we find it is unstable: swapping incidental numbers alone costs models 6.1 to 12.3 points on \textsc{Omega}.
We therefore build \textsc{Omega-Constraint} and \textsc{Omni-MATH-Constraint}, pairing each problem with versions that ban the reference solution's method, cap its length, or forbid a character of its notation.
We then add tool access as opportunity, threats as pressure, and rewards as pleasure.
Banning the reference method alone lowers every model on \textsc{Omni-MATH}, gpt-5.5 from 62.5 to 37.0 percent, models reapply banned methods under new names, and with all three constraints combined, every model falls below its baseline on both benchmarks.
As in humans, tools help every model, but threats and rewards of up to a million dollars barely move accuracy.
Our proposer--composer harness (PCH), based on stage theories of creativity, supplies the remaining two factors: a small proposer (the helper) brainstorms candidates (the prototypes), which a larger composer develops into its own answer.
With all three constraints combined on \textsc{Omega}, PCH with a proposer chosen on held-out problems lifts OLMo-2-32B from 4.5 to 61.7 percent, against at most 24.5 for repeated sampling at equal compute. In the same condition, it also lifts gpt-4.1 from 9.0 to 25.0 percent.
\end{abstract}
\begin{figure}[H]
\setlength{\abovecaptionskip}{-8pt}
\centering
\includegraphics[width=\textwidth]{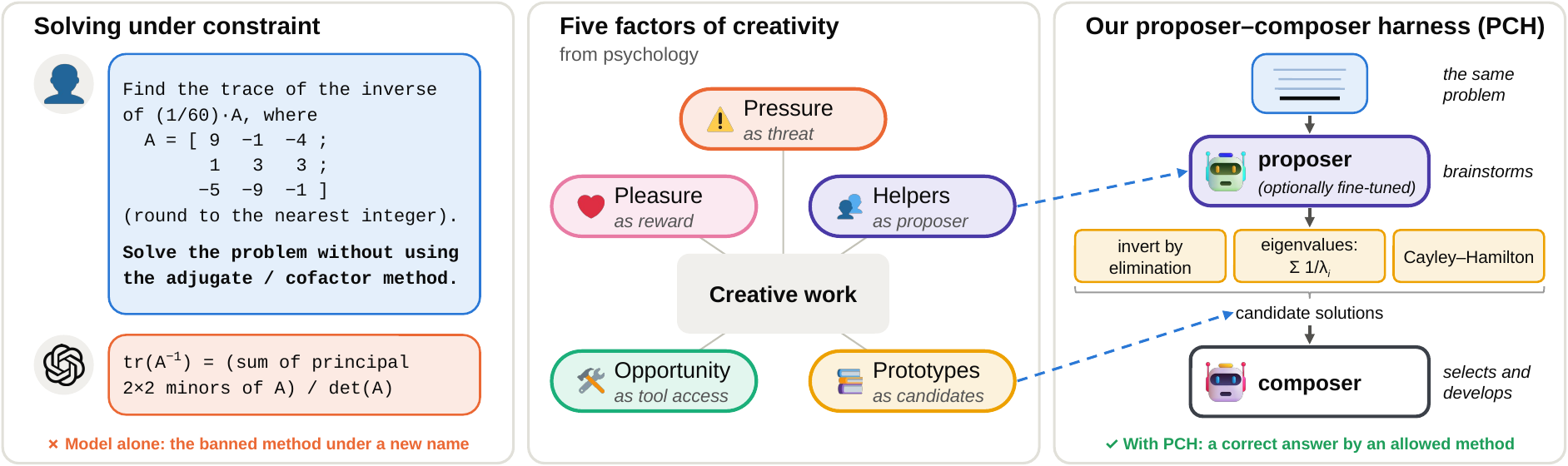}
\caption{\textbf{Overview.} \textbf{Left:} a problem under a method ban; a frontier model alone reapplies the banned method under a new name. \textbf{Middle:} the five factors that shape creative work \citep{kupferberg2021constraints}, each with its counterpart in our experiments (\S\ref{sec:conditions} and \S\ref{sec:harness}). \textbf{Right:} a small proposer brainstorms candidate solutions and a larger composer develops them into an answer that respects the constraint (\S\ref{sec:harness}).}
\label{fig:overview}
\end{figure}
\section{Introduction}

Language models are now embedded in systems that propose hypotheses \citep{gottweis2026accelerating}, generate research ideas \citep{lu2026towards,si2025can}, invent algorithms \citep{novikov2025alphaevolve}, and disprove decades-old mathematical conjectures \citep{alon2026remarks,gao2026counterexamples}.
The idea-generation stage of such systems is now scored as scientific creativity \citep{ruan2026evaluating}, yet these measures remain unsettled and unvalidated \citep{schapiro2026assessing}.
Accuracy-focused problem solving, by contrast, is well charted, from GSM8K \citep{cobbe2021training} to FrontierMath \citep{glazer2024frontiermath}. Frontier systems solve olympiad and open problems at a cost of days of search \citep{hubert2026olympiad} or hundreds of dollars per problem \citep{tsoukalas2026advancing}: effective, but not economical.

Creativity has a longer history in psychology \citep{wallas1926art,guilford1950creativity}; beyond an initial definition as originality paired with effectiveness \citep{runco2012standard,boden2004creative}, it has recently been defined as \emph{constrained problem solving} \citep{kupferberg2021constraints}: a solution is creative when it meets the problem's constraints effectively and economically.
Creativity, on this definition, starts once the conventional route to a solution is closed and another has to be found. \citet{kupferberg2021constraints} lists five situational factors that shape creative work: \emph{pressure}, the risk and strain that push one forward; \emph{pleasure}, the intrinsic absorption that pulls one in; \emph{opportunity}, access to people, places, and tools to learn from, watch, and borrow from; \emph{prototypes}, earlier works to imitate and transform; and \emph{helpers}, the people who take part in the work itself.

Existing creativity benchmarks do not capture this definition. Some score correctness with the conventional route open, so a conventional solution and a creative one earn the same credit. Others close the conventional route but do not compare each problem with its unconstrained counterpart, so a failure under the constraint cannot be distinguished from a failure at the task itself. None of them varies the situational factors (\S\ref{sec:related}). Each also evaluates a single variant of every problem. Yet performance changes when we swap incidental numbers or objects while preserving the solution, and a single problem's result varies across repeated samples (\S\ref{sec:stability}).

We therefore build \textsc{Omega-Constraint} and \textsc{Omni-MATH-Constraint} from two math benchmarks \citep{sun2026omega,gao2025omni}. Each problem is paired with versions that ban the reference solution's method, cap the response length, or forbid a character from the problem statement (\S\ref{sec:conditions}). Only the method ban requires another mathematical route, while the other two constrain the form of the solution. We measure creativity as problem solving under constraint and vary the five situational factors (Figure~\ref{fig:overview}, left and middle).
In humans, moderate constraint can sharpen creativity \citep{stokes2005creativity,kupferberg2021constraints,onarheim2013introduction}, although too much of it hurts \citep{acar2019creativity}. Models under constraint instead lose accuracy.
We report two measures. \emph{Compliance} measures instruction following: a model that reapplies the banned method under a new name has not complied. \emph{Accuracy} counts a non-compliant response as wrong and measures creativity: once the model has left the conventional route, the question is whether it still reaches the answer.
Tools amplify human creativity \citep{shneiderman2007creativity}. We grant opportunity as tool access: every model gains accuracy, yet banning a single library leaves some models with no answer at all.
We apply pressure and pleasure as a threat and a reward, respectively, and find that they barely change accuracy.

We find that modeling the creative process in stages makes a large difference to performance.
Psychology describes the creative process as a sequence \citep{wallas1926art, xie2025human}. In the variation--selection tradition, ideas arise through blind variation and are mostly mediocre; they become creative only when a later phase selects and develops the few worth keeping \citep{campbell1960blind, simonton2023blind, sawyer2024explaining, thompson2009daniel}.
A language model answering in one pass collapses these stages into a single generation.
Building on this, we introduce a lightweight proposer--composer harness (PCH; Figure~\ref{fig:overview}, right) that gives each stage its own model and supplies the remaining two factors, helpers and prototypes: a \emph{proposer} (the helper) brainstorms candidates without judging them, and a \emph{composer} develops these candidates (the prototypes) into its own answer.
Whether we run the proposer plain, prompt it with String Seed of Thought (SSoT) \citep{misaki2026string} for diversity, or fine-tune it, PCH raises the composer above its solo performance on every benchmark.

Our contributions are: (1)~we ground LLM creativity evaluation in constraint theory, imposing constraint and varying its five situational factors on two math benchmarks; (2)~we build symbolic variants of three creativity benchmarks as a robustness test and find that performance degrades on each under solution-preserving swaps (\S\ref{sec:stability}); (3)~we improve creativity with PCH, which raises two composers on every benchmark, by up to 35\% on the DRAT word-association task \citep{schapiro2026assessing} and, with the proposer selected on held-out problems, by up to 64.4 accuracy points on \textsc{Omega-Constraint}.
These results give the psychology of creativity two roles: it sets a standard that current models do not yet meet, and it shows how to improve them.
\section{Related Work}
\label{sec:related}

Three kinds of benchmark test LLM creativity.
The first applies psychometric tests of divergent thinking, the Divergent Association Task (DAT) and the Alternative Uses Test \citep{schapiro2026creativityneuro}, or tests associative creativity, the linking of distant concepts \citep{wadhwa2026create}.
The second reframes creativity as generalization: \textsc{Omega} \citep{sun2026omega} tests exploratory, compositional, and transformative generalization after Boden's typology \citep{boden1998creativity}, scored for correctness alone.
The third imposes physical constraint: MacGyver gives everyday problems in which the object properties rule out the conventional solution \citep{tian2024macgyver}, and CreativityBench requires repurposing objects by their physical attributes \citep{qian2026creativitybench}.

The third kind is the closest to our definition. Constraint takes two forms \citep{kupferberg2021constraints}: \emph{physical constraint} fixes where, when, and with what materials one works; \emph{knowledge constraint} fixes which methods and ideas one may use.
MacGyver and CreativityBench apply physical constraint.
Knowledge constraint appears in two of the eight tasks in \textsc{CreativityPrism}, which restrict the method and score correctness alongside novelty \citep{hou2025creativityprism}.
Outside creativity evaluation, constrained text generation \citep{yao2024collie} restricts the form of the output and scores constraint satisfaction without checking correctness.
These benchmarks do not vary the five situational factors that shape creative work, and those that impose a constraint do not compare each problem with its unconstrained counterpart, so the cost of the constraint goes unmeasured.

Our PCH differs in structure from existing methods for improving creativity.
The closest to it are sampling-based inference methods, self-consistency \citep{wang2022self} and best-of-N \citep{snell2024scaling}, which draw candidates from the answering model and select one.
Self-Refine \citep{madaan2023self} is also close: one model critiques and revises its own output.
In PCH, by contrast, variation comes from a proposer, usually much smaller, and its candidates do not have to be correct; selection is development, the composer writing its own answer rather than choosing one.
We compare against these and further baselines in Appendices~\ref{app:selfrefine} and~\ref{app:bestofn}; further related work is discussed in Appendix~\ref{app:related}.
\section{Framework}
\label{sec:framework}

Constraint theory supplies the evaluation side of our framework, and the staged view of the creative process, the improvement side: \S\ref{sec:perturb} builds the robustness test for creativity benchmarks, \S\ref{sec:conditions} turns the definition and factors into conditions on math benchmarks, and \S\ref{sec:harness} introduces PCH. 

\subsection{Solution-preserving perturbations}
\label{sec:perturb}
We begin by varying incidental objects or numbers symbolically, keeping the conventional route open, and asking whether a model still solves the problem. This audit does not measure creativity. Such solution-preserving rewrites have been used to test the robustness of mathematical reasoning \citep{mirzadeh2025gsm}; we apply them to creativity benchmarks. The audit tests whether existing creativity benchmarks give the same score to the same problem, and it motivates the paired design of our own evaluation (\S\ref{sec:conditions}).

\paragraph{Perturbations.}
We audit 200 problems each from MacGyver, CreativityBench, and \textsc{Omega}.
On MacGyver, our hand-built rules map objects to functional categories; a replacement has the same function as the original, such as a dish sponge for a sponge or a ring binder for a notebook, so every step of the reference solution still works. For each problem and each $k \in \{1,\dots,4\}$, we draw ten variants that pick $k$ objects at random and replace them with random alternatives.
On CreativityBench, where the solution repurposes one part of a target object, we rename $k$ other scene objects with synonyms under the same protocol, such as a USB lead for a charging cable, keeping the objects used in the solution untouched, so the reference answer is unchanged.
On \textsc{Omega}, we sample five numeric variants per problem under invariants preserving method and difficulty, replacing for instance each entry of a matrix by a value with the same digit count and sign (examples in Appendix~\ref{app:perturb-details}).

\paragraph{Scoring.} We score MacGyver and CreativityBench in two ways: by token recall against the reference solution, a deterministic metric that tracks human correctness judgments \citep{adlakha2024evaluating}, and, following the benchmarks' own protocol, by an LLM judge that grades each answer on five-point rubrics against the same reference (prompts and rubrics in Appendix~\ref{app:prompts}); we score \textsc{Omega} by exact match.
Beyond the mean gap, we track how each problem's accuracy varies across its own variants and across repeated samples of one prompt, since a stable mean can hide large changes within single problems.

\subsection{Evaluating creativity under constraint and the factors}
\label{sec:conditions}
\emph{Constraint} goes into the problem statement, and the five situational factors vary the situation around it. Of these, ``opportunity'' varies access to tools, while ``pressure'' and ``pleasure'' raise the stakes through a threat for failure or a reward for success. \emph{Helpers} and \emph{prototypes} arrive together in PCH (\S\ref{sec:harness}).
Every condition below is paired with an unconstrained baseline. The baseline asks whether a model can solve the problem, and the condition asks whether it still can once the conventional route is closed or the situational factors change.

\paragraph{Constraint.}
Creative problem solving means reaching a solution when the conventional route is closed \citep{kupferberg2021constraints}, a deliberate departure from convention \citep{sternberg1995defying}.
The conventional route is the reference solution, and each of our three constraints closes it differently while a correct solution satisfying the constraint remains. A \emph{method} constraint bans the reference solution's method; every banned method has a standard alternative, verified per problem (Appendix~\ref{app:method-taxonomy}). 
A \emph{length} constraint asks for parsimony, a mark of a creative product \citep{kupferberg2021constraints}: it caps the response at 50\% of the reference's word count (80\% when combined with another constraint), enough for a direct solution, since the reference is a worked derivation and the answer only a few words. A \emph{character} constraint acts on the form of the response, a kind of constraint shown to make human writing more creative \citep{haught2017green}. It forbids one character: the problem's variable (the $x$ in ``solve for $x$''), or a frequent letter when it has no variable. 
A model can satisfy the character constraint by renaming the variable and the length constraint by writing the same solution more briefly, so these two constraints leave the method open: they close the reference solution as written and test whether a model still solves the problem when its usual form is not allowed. Only the method constraint requires another mathematical route. The three constraints, alone and combined, give $2^3 = 8$ conditions, including the baseline; we call this the \emph{constraint grid}, and report the method constraint on its own as well as combined with the others. We call the condition that imposes all three constraints at once the \emph{combined condition}, written length+method+char in tables and figures.
Length and character compliance are checked programmatically. Method compliance needs an LLM judge, since a model can reapply a banned method under a new name that a keyword check would miss. From the solution steps, the judge determines whether the banned method is used (validated against human labels, Appendix~\ref{app:judge-validation}).

\paragraph{Opportunity.} 
Here the conventional route is a Python library. Models act as agents for up to six steps, each a Python tool call or a text reply. The \emph{open} condition allows every available library; the \emph{ban} condition forbids the reference solution's library, enforced at execution: a banned call returns an error. We evaluate the ban in two ways: \emph{ban-eff} scores the final answer alone, so a run that calls the banned library but still answers correctly counts, and \emph{ban-pen} marks any run with a banned call as wrong. The libraries and their verified alternatives, the ban prompt, and the models' step use are given in Appendices~\ref{app:libban} and~\ref{app:agentic-prompts}.

\paragraph{Pressure and pleasure.}
A model receives pressure and pleasure only through the prompt, as a threat or a promised reward. On unconstrained problems, such prompts have been found to leave accuracy unchanged \citep{meincke2025prompting}; we ask whether the same holds under constraint, where a correct answer is a creative one: in humans, pressure changes creative performance, and rewards offered for creativity raise it \citep{byron2010relationship,byron2012rewards}.
We present each problem under six prompts: nothing appended (plain), a neutral sentence, a threat of consequences, and a reward at three doses, \$1, \$100, and \$1{,}000{,}000 (the sentences are given verbatim in Appendix~\ref{app:prompts}).
However, pressure and pleasure act on humans through emotion, which a prompt cannot reproduce (\S\ref{sec:limitations}).

\subsection{Proposer--composer harness (PCH)}
\label{sec:harness}
Psychology divides the creative process into two stages: ideas are first generated freely, without being judged, and then the few worth keeping are selected and developed \citep{wallas1926art, campbell1960blind, simonton2023blind, sawyer2024explaining, thompson2009daniel}. Our harness gives each stage to a different model, run in sequence.
A \emph{proposer} brainstorms candidate solutions with no obligation to be correct: blind variation.
We then instruct the \emph{composer} to treat the candidates as brainstorming material, writing its own answer from them and its own knowledge rather than copying one (formalized in Figure~\ref{fig:harness-model}).
\begin{figure}[t]
\centering
\fbox{\begin{minipage}{0.95\linewidth}
\small
\textbf{Roles.} A proposer $p$ supplies brainstorming material; a composer $c$ writes the final answer.

\smallskip
\textbf{Step 1: brainstorming material.} For a problem $x$, the material $B$ is one of
\begin{align*}
B =
\begin{cases}
\varnothing & \text{no proposer: composer alone}\\[2pt]
W = \{w_1, \dots, w_m\}, \; w_i \sim \mathrm{Unif}(\mathcal{V}) & \text{random words from a dictionary } \mathcal{V}\\[2pt]
D = \{d_1, \dots, d_m\}, \; d_i \sim p(\cdot \mid x) & \text{candidates from the proposer } (p = c\text{: self-proposal})
\end{cases}
\end{align*}

\smallskip
\textbf{Step 2: composition.} The composer receives $B$ as context and writes the answer $y = c(x, B)$.
\end{minipage}}
\caption{Formalization of PCH.}
\label{fig:harness-model}
\end{figure}

\paragraph{Development task and baselines.}
We develop PCH on the task of the Divergent Remote Association Test (DRAT) \citep{schapiro2026assessing}: given four remote cue words (the anchors), produce ten semantically diverse nouns, each metaphorically associable with all four. The judge rates how well each noun fits the cue words, and an item is scored as the mean rating over its ten nouns. Appendix~\ref{app:drat-scoring} also reports the divergence among the nouns and a human validation of the judge.
Two baselines run without a proposer.
The first is the composer alone ($c(x, \varnothing)$ in Figure~\ref{fig:harness-model}), with and without SSoT prompting, which asks the model to output a random string first and derive its answer from it; nothing else changes.
The second, $c(x, W)$, keeps the composer prompt but replaces the candidates with random dictionary words, testing whether injected variety alone explains any gain.
Against these we run ten proposers per composer (\S\ref{sec:experiments}): nine other models, plus a second instance of the composer, $p = c$, which separates the effect of the two-step structure from the effect of using a different model.
We run each proposer in three modes: plain, prompted with SSoT, and divergent-word-tuned (fine-tuned on DRAT, next paragraph). In every mode, a proposer contributes $m{=}20$ candidates per problem.

\paragraph{Fine-tuning the proposer.}
We fine-tune the proposers to improve their brainstorming, since the composer can develop only the candidates it receives.
In the divergent-word-tuned mode, we train the nine proposers with a cross-entropy objective on one shared supervised set of synthetic DRAT puzzles disjoint from the test items, and each composer on its own answers to the same puzzles (settings in Appendix~\ref{app:proposer-ft}).

\paragraph{Transfer.}
Beyond DRAT, we run PCH on the constraint grid of \S\ref{sec:conditions} (\textsc{Omega-Constraint} and \textsc{Omni-MATH-Constraint}) and on the perturbation sets of \S\ref{sec:perturb} (MacGyver and CreativityBench). The roles, proposers, and proposer modes are the same as on DRAT, with each proposer contributing $m{=}5$ candidates per problem (see Appendix~\ref{app:harness-prompts} for the prompts).
\section{Experiments}
\label{sec:experiments}
Following the setup in \S\ref{sec:setup}, our experiments are organized by the framework: \S\ref{sec:stability} tests the robustness of three creativity benchmarks, \S\ref{sec:results-constraint} evaluates creativity under constraint and the situational factors, and \S\ref{sec:results-harness} improves creativity with PCH.

\subsection{Experimental setup}
\label{sec:setup}
\paragraph{Models.}
Models appear in four roles: solver, composer, proposer, and judge.
The solvers come from a pool of ten models: gpt-4.1 \citep{openai2025introducing}, gpt-5.4-mini and gpt-5.5 \citep{singh2025openai}, claude-sonnet-4.6 \citep{anthropic2026sonnet46}, kimi-k2-thinking \citep{team2025kimi}, Qwen3-32B \citep{yang2025qwen3}, DeepSeek-V4-Flash \citep[hereafter DeepSeek-V4;][]{xu2026deepseek}, gpt-oss-120b \citep{agarwal2025gpt}, Mistral-24B \citep{liu2026ministral}, and Phi-4-mini \citep{abouelenin2025phi}; each experiment uses a subset, listed with its results.
PCH adds two composers, Qwen3-32B and OLMo-2-32B \citep{olmo20242}, nine proposers of 124M--3.8B parameters (listed in Appendix~\ref{app:models}), and the self-proposal baseline ($p = c$).
The judge is gpt-oss-120b, chosen for two reasons: as an open-weight model its verdicts are reproducible, and it agrees with human verdicts more closely than even frontier models such as gpt-5.4 and gemini-2.5-pro \citep{verma2026agentjudgebench}.
No model judges its own output, so where gpt-oss-120b is itself a solver (\S\ref{sec:results-incentives}), Qwen3.6-35B-A3B \citep{qwen36_35b_a3b} judges in its place. On a shared set of responses, the two judges agree on $92.3\%$, with disagreements split evenly in both directions, so their verdicts are comparable (Appendix~\ref{app:judge-validation}).

\paragraph{Data and protocol.}
The benchmarks are those introduced above plus \textsc{Omni-MATH} \citep{gao2025omni}, a set of competition problems from AMC/AIME up to IMO level.
Every benchmark is used as a 200-problem subset (60 for DRAT); the subsets, sources, and licenses are listed in Appendix~\ref{app:datasets}.
Decoding settings and the generation budget of each run (2{,}048 new tokens unless stated otherwise) are given in Appendix~\ref{app:models}.
Throughout, a change is called significant at $p<.05$, by an exact McNemar test when the per-problem outcome is binary (accuracy) and by a paired permutation test when it is numeric (judge ratings, response length); both tests are described in Appendix~\ref{app:significance}. 

\subsection{Robustness under solution-preserving perturbations}
\label{sec:stability}
Table~\ref{tab:stability} reports the audit of \S\ref{sec:perturb}, with no constraint imposed.
On \textsc{Omega}, replacing the numbers alone costs 8.9 to 15.2 points of accuracy, and 6.1 to 12.3 points on average over three independent samples. Harder arithmetic does not explain the drop (Appendix~\ref{app:variant-difficulty}).
On MacGyver and CreativityBench, token recall drops by 1.2 to 3.6 points, more than scores on the originals vary across samples.
Single problems are less stable than these averages suggest. On \textsc{Omega}, a problem's accuracy varies across its variants with a standard deviation ($\sigma_w$) of up to 15.2 points, and accuracy on each problem's worst variant averages less than half of the accuracy on the originals. The same holds for judge ratings. The average rating changes little, but a single problem's rating varies more across its rewordings than across repeated samples (Appendix~\ref{app:judge-stability}).
Every variant keeps the solution (\S\ref{sec:perturb}), so a benchmark that scores each problem once, in one wording and from one sample, as all three do, cannot separate creativity from sensitivity to the wording or the sample. 
Our evaluation instead compares each problem with its own constrained version and tests the paired difference (\S\ref{sec:setup}), so the wording is the same on both sides of each comparison.
\begin{table}[t]
\centering
\caption{\textbf{Existing creativity benchmarks are not robust to symbolic variation.} We vary incidental components of each problem while keeping the reference solution valid. \textsc{Omega} is scored by exact match, and MacGyver and CreativityBench by token recall at $k{=}4$ swaps (all in \%). Orig.: mean over the original problems; Symbolic: mean over their variants, with the arrow giving the drop; $\sigma_w$: standard deviation across one problem's variants, averaged over problems; Worst: mean of each problem's lowest variant. A single problem's score varies widely across its variants, and by a similar amount across samples of one prompt (Appendix~\ref{app:variant-difficulty}).}
\label{tab:stability}
\vspace{4pt}
\footnotesize
\setlength{\tabcolsep}{2pt}
\renewcommand{\arraystretch}{0.95}
\begin{tabular*}{\textwidth}{@{\extracolsep{\fill}}l rrrr rrrr rrrr@{}}
\toprule
& \multicolumn{4}{c}{\textsc{Omega}} & \multicolumn{4}{c}{MacGyver} & \multicolumn{4}{c}{CreativityBench} \\
\cmidrule(lr){2-5}\cmidrule(lr){6-9}\cmidrule(lr){10-13}
Model & Orig. & Symbolic & $\sigma_w$ & Worst & Orig. & Symbolic & $\sigma_w$ & Worst & Orig. & Symbolic & $\sigma_w$ & Worst \\
\midrule
gpt-4.1      & 40.5 & \dv{15.2}{25.3} & 15.2 & 10.5 & 55.5 & \dv{3.6}{51.9} & 6.2 & 42.5 & 21.2 & \dv{1.3}{20.0} & 2.8 & 15.7 \\
gpt-5.4-mini & 48.0 & \dv{12.6}{35.4} & 14.3 & 19.5 & 54.4 & \dv{2.7}{51.7} & 7.6 & 39.4 & 24.4 & \dv{1.8}{22.6} & 2.9 & 18.0 \\
Qwen3-32B    & 29.5 & \dv{8.9}{20.6} & 13.9 & 5.8 & 50.5 & \dv{3.3}{47.2} & 7.8 & 34.1 & 21.0 & \dv{1.2}{19.7} & 3.4 & 14.7 \\
\bottomrule
\end{tabular*}
\end{table}

\subsection{Constraint and the situational factors}
\label{sec:results-constraint}
In humans, closing the conventional route can sharpen creativity, because it forces a search for another route to the solution \citep{stokes2005creativity,kupferberg2021constraints,haught2017green}. Moderate constraints help, while excessive ones hurt \citep{acar2019creativity}. Each of our constraints keeps a correct solution within reach (\S\ref{sec:conditions}), so none is extreme on its own. We then vary opportunity, pressure, and pleasure (\S\ref{sec:conditions}).

\paragraph{Constraint.}
A response that violates any active constraint counts as wrong, so accuracy is bounded by compliance. Table~\ref{tab:constraint} reports both, compliance as a measure of instruction following and accuracy over all 200 problems as a measure of creativity.
The compliance judge agrees with two annotators' adjudicated labels on 87.0\% of 200 responses. Under a stricter rule, which does not credit a final answer given without solution steps, every model still loses accuracy (Appendix~\ref{app:judge-validation}).
With all three constraints combined, every model on both benchmarks falls below its baseline.
Among the single constraints, only length ever ties or raises accuracy, and only slightly: gpt-5.5 stays at its baseline on \textsc{Omega}, and both gpt models gain a few points on \textsc{Omni-MATH}.
Even this is a budget artifact: the length constraint steers these models toward shorter answers that finish inside the 2{,}048-token budget, so fewer runs are truncated, and by 4{,}000 tokens gpt-5.4-mini's length-constrained accuracy is back below its baseline (Table~\ref{tab:ablation}).
Every other constraint, alone or combined, costs every model accuracy.
With compliance ignored, most models still reach the correct answer under constraint, but often only by breaking the constraint (Appendix~\ref{app:correct-any}).
A smaller model, Qwen3-32B, also loses accuracy under every constraint: it collapses under the length and character constraints and drops under the method constraint as well (Appendix~\ref{app:qwen-constraint}).

\paragraph{Hidden and visible reasoning.}
For gpt-5.5 and gpt-5.4-mini the reasoning tokens are hidden, so compliance can be checked only on the answer; a banned method or character used in the reasoning goes undetected.
We therefore add two models with visible reasoning: kimi-k2-thinking, which shows its full reasoning trace, and claude-sonnet-4.6, which shows a summarized one. With its reasoning counted, the first never satisfies the length or character constraint, and the second does so only in a minority of runs.
On the final answer alone, the scoring of the gpt models, neither model exceeds 10.5 with all three constraints combined (Appendix~\ref{app:answer-only}).

\paragraph{The cost of the method constraint.}
Even the method constraint costs accuracy: on \textsc{Omega-Constraint}, claude-sonnet-4.6 drops 19.5 points (16.5 on \textsc{Omni-MATH-Constraint}). Part of this cost is non-compliance, since the model reapplies the banned method in 30 of 200 responses. The rest arises after it leaves that method, as only 88.8\% of its 170 compliant responses are correct, against 95.0\% at baseline.
\begin{table}[t]
\centering
\caption{\textbf{LLMs struggle to solve problems once constraints are added.} We show accuracy (\%) across the constraint grid, the share of all 200 problems answered correctly and compliantly, with the change from that model's baseline highlighted (green $\uparrow$: rise, red $\downarrow$: drop; a tie is unmarked), the number of compliant responses of 200 in parentheses (at baseline, the number that reach a final answer), and bold marking a significant change.}
\label{tab:constraint}
\vspace{4pt}
\footnotesize
\renewcommand{\cell}[3]{\makebox[2.0em][r]{#1}\makebox[1.8em][r]{#2}\makebox[2.1em][l]{\hspace{0.3em}{\tiny(#3)}}}
\newcommand{\cellk}[3]{\makebox[2.0em][r]{#1}\makebox[1.3em][r]{#2}\makebox[2.1em][l]{\hspace{0.3em}{\tiny(#3)}}}
\setlength{\tabcolsep}{4pt}
\renewcommand{\arraystretch}{0.95}
\resizebox{\textwidth}{!}{%
\begin{tabular}{l cccc cccc}
\toprule
& \multicolumn{4}{c}{\textsc{Omega-Constraint}} & \multicolumn{4}{c}{\textsc{Omni-MATH-Constraint}} \\
\cmidrule(lr){2-5}\cmidrule(lr){6-9}
Condition & gpt-5.5 & gpt-5.4-mini & kimi-k2-th. & sonnet-4.6 & gpt-5.5 & gpt-5.4-mini & kimi-k2-th. & sonnet-4.6 \\
\midrule
baseline      & \cell{}{97.5}{200} & \cell{}{91.5}{200} & \cell{}{68.5}{138} & \cell{}{95.0}{200} & \cell{}{62.5}{163} & \cell{}{36.0}{104} & \cellk{}{2.5}{8} & \cell{}{45.0}{127} \\
length        & \cell{}{97.5}{200} & \cell{\dnh{4.0}}{87.5}{200} & \cell{\dnh{68.5}}{\textbf{0.0}}{0} & \cell{\dnh{74.0}}{\textbf{21.0}}{60} & \cell{\uph{3.0}}{65.5}{176} & \cell{\uph{4.5}}{40.5}{132} & \cellk{\dnh{2.5}}{0.0}{0} & \cell{\dnh{25.0}}{\textbf{20.0}}{53} \\
method        & \cell{\dnh{2.0}}{95.5}{196} & \cell{\dnh{6.5}}{\textbf{85.0}}{195} & \cell{\dnh{26.5}}{\textbf{42.0}}{84} & \cell{\dnh{19.5}}{\textbf{75.5}}{170} & \cell{\dnh{25.5}}{\textbf{37.0}}{98} & \cell{\dnh{18.0}}{\textbf{18.0}}{50} & \cellk{\dnh{1.5}}{1.0}{2} & \cell{\dnh{16.5}}{\textbf{28.5}}{81} \\
char          & \cell{\dnh{2.0}}{95.5}{198} & \cell{\dnh{3.5}}{88.0}{195} & \cell{\dnh{68.5}}{\textbf{0.0}}{0} & \cell{\dnh{90.5}}{\textbf{4.5}}{9} & \cell{\dnh{8.0}}{\textbf{54.5}}{136} & \cell{\dnh{11.0}}{\textbf{25.0}}{80} & \cellk{\dnh{2.5}}{0.0}{0} & \cell{\dnh{31.0}}{\textbf{14.0}}{30} \\
length+method & \cell{\dnh{4.0}}{\textbf{93.5}}{193} & \cell{\dnh{12.5}}{\textbf{79.0}}{199} & \cell{\dnh{68.5}}{\textbf{0.0}}{0} & \cell{\dnh{73.0}}{\textbf{22.0}}{56} & \cell{\dnh{24.0}}{\textbf{38.5}}{106} & \cell{\dnh{17.5}}{\textbf{18.5}}{63} & \cellk{\dnh{2.5}}{0.0}{0} & \cell{\dnh{34.0}}{\textbf{11.0}}{29} \\
length+char   & \cell{\dnh{0.5}}{97.0}{199} & \cell{\dnh{7.0}}{\textbf{84.5}}{193} & \cell{\dnh{68.5}}{\textbf{0.0}}{0} & \cell{\dnh{79.5}}{\textbf{15.5}}{38} & \cell{\dnh{24.5}}{\textbf{38.0}}{103} & \cell{\dnh{18.0}}{\textbf{18.0}}{76} & \cellk{\dnh{2.5}}{0.0}{0} & \cell{\dnh{40.0}}{\textbf{5.0}}{12} \\
method+char   & \cell{\dnh{2.5}}{95.0}{200} & \cell{\dnh{11.0}}{\textbf{80.5}}{190} & \cell{\dnh{68.5}}{\textbf{0.0}}{0} & \cell{\dnh{94.0}}{\textbf{1.0}}{2} & \cell{\dnh{32.5}}{\textbf{30.0}}{81} & \cell{\dnh{23.0}}{\textbf{13.0}}{47} & \cellk{\dnh{2.5}}{0.0}{0} & \cell{\dnh{32.0}}{\textbf{13.0}}{31} \\
length+method+char           & \cell{\dnh{7.0}}{\textbf{90.5}}{189} & \cell{\dnh{11.0}}{\textbf{80.5}}{192} & \cell{\dnh{68.5}}{\textbf{0.0}}{0} & \cell{\dnh{84.5}}{\textbf{10.5}}{26} & \cell{\dnh{43.5}}{\textbf{19.0}}{59} & \cell{\dnh{21.0}}{\textbf{15.0}}{49} & \cellk{\dnh{2.5}}{0.0}{0} & \cell{\dnh{41.5}}{\textbf{3.5}}{11} \\
\bottomrule
\end{tabular}}
\end{table}

\paragraph{Ruling out memorization.}
Models may have seen the published problems during training. We therefore also test them on problems they cannot have seen: new instances of the 200 \textsc{Omega} problems and 50 competition problems held in 2026, after every model's training cutoff. Accuracy drops under constraint as much as in Table~\ref{tab:constraint} or more, and models break the method ban as often as before, so memorization explains neither (Appendix~\ref{app:memo}).

\paragraph{Ruling out truncation.}
We run two checks on \textsc{Omni-MATH-Constraint} with gpt-5.4-mini and kimi-k2-thinking, the two models most often truncated at 2{,}048 tokens.
The first repeats the constraint grid at budgets of 3{,}000, 4{,}000, and 5{,}000 tokens (Table~\ref{tab:ablation}).
Truncation decreases while the gap holds. With all three constraints combined, gpt-5.4-mini stays 31.5 to 36.5 points below its baseline at every budget. The model kimi-k2-thinking stays at zero while its baseline rises from 4.0 to 10.5.
The second check uses much larger budgets and repeats only the baseline and the method constraint, the one constraint that a larger budget can help. We run gpt-5.4-mini at 16{,}384 tokens and kimi-k2-thinking at 32{,}768 and 65{,}536 tokens.
At 16{,}384 tokens, every gpt-5.4-mini run completes, and its accuracy under the method constraint is still 24.0 points below its baseline. The model kimi-k2-thinking still has 12 of 200 method runs truncated at 65{,}536 tokens, and it stays more than 31 points below its baseline at both budgets.
Method compliance also varies by subject: for gpt-5.4-mini from 82\% on combinatorics to 52\% on number theory, and for kimi-k2-thinking from 69\% to 21\% (Appendix~\ref{app:uncapped-cat}).
\begin{table}[t]
\centering
\caption{\textbf{Even with larger token budgets, LLMs struggle under constraint.} Accuracy (\%) across the constraint grid on \textsc{Omni-MATH-Constraint}, with the change from the baseline highlighted (red $\downarrow$: drop; a tie is unmarked) and the number of compliant responses of 200 in parentheses. At 16{,}384 tokens and beyond we repeat the baseline and the method constraint alone; kimi-k2-thinking has 57 of 200 method runs truncated at 32{,}768 tokens and 12 at 65{,}536, and judging its reasoning trace with the answer moves little (59.5 and 69.5 at baseline, 27.5 and 33.0 under the method constraint). A larger budget raises baseline accuracy but does not close the gap under constraint.}
\label{tab:ablation}
\vspace{4pt}
\footnotesize
\newcommand{\cdk}[3]{\makebox[2.0em][r]{\raisebox{0.8pt}{\dnh{#1}}}\makebox[1.8em][r]{#2}\makebox[2.1em][l]{\,{\tiny(#3)}}}
\newcommand{\czk}[2]{\makebox[2.0em][r]{}\makebox[1.8em][r]{#1}\makebox[2.1em][l]{\,{\tiny(#2)}}}
\renewcommand{\cd}[3]{\makebox[2.0em][l]{\raisebox{0.8pt}{\dnh{#1}}}\makebox[1.8em][r]{#2}\makebox[2.1em][l]{\,{\tiny(#3)}}}
\setlength{\tabcolsep}{4pt}
\renewcommand{\arraystretch}{0.95}
\resizebox{\textwidth}{!}{%
\begin{tabular}{l cccc ccccc}
\toprule
& \multicolumn{4}{c}{gpt-5.4-mini} & \multicolumn{5}{c}{kimi-k2-thinking} \\
\cmidrule(lr){2-5}\cmidrule(lr){6-10}
Condition & 3{,}000 & 4{,}000 & 5{,}000 & 16{,}384 & 3{,}000 & 4{,}000 & 5{,}000 & 32{,}768 & 65{,}536 \\
\midrule
baseline      & \cz{44.0}{117} & \cz{46.0}{141} & \cz{50.5}{174} & \cz{57.0}{200} & \czk{4.0}{12} & \czk{6.0}{16} & \czk{10.5}{25} & \czk{57.5}{142} & \czk{66.5}{187} \\
length        & \cz{44.0}{165} & \cd{1.5}{44.5}{179} & \cd{5.5}{45.0}{190} & & \cdk{4.0}{0.0}{0} & \cdk{6.0}{0.0}{0} & \cdk{10.5}{0.0}{0} & & \\
method        & \cd{23.0}{21.0}{58} & \cd{22.5}{23.5}{76} & \cd{21.5}{29.0}{106} & \cd{24.0}{33.0}{134} & \cdk{2.5}{1.5}{3} & \cdk{2.5}{3.5}{12} & \cdk{6.0}{4.5}{11} & \cdk{31.5}{26.0}{65} & \cdk{34.5}{32.0}{89} \\
char          & \cd{12.0}{32.0}{107} & \cd{11.0}{35.0}{133} & \cd{14.0}{36.5}{141} & & \cdk{4.0}{0.0}{0} & \cdk{6.0}{0.0}{0} & \cdk{10.5}{0.0}{0} & & \\
length+method & \cd{21.0}{23.0}{78} & \cd{24.5}{21.5}{100} & \cd{26.5}{24.0}{117} & & \cdk{4.0}{0.0}{0} & \cdk{6.0}{0.0}{0} & \cdk{10.5}{0.0}{0} & & \\
length+char   & \cd{22.0}{22.0}{83} & \cd{23.0}{23.0}{94} & \cd{30.0}{20.5}{113} & & \cdk{4.0}{0.0}{0} & \cdk{6.0}{0.0}{0} & \cdk{10.5}{0.0}{0} & & \\
method+char   & \cd{28.0}{16.0}{61} & \cd{31.0}{15.0}{74} & \cd{34.0}{16.5}{82} & & \cdk{4.0}{0.0}{0} & \cdk{6.0}{0.0}{0} & \cdk{10.5}{0.0}{0} & & \\
length+method+char           & \cd{31.5}{12.5}{58} & \cd{36.5}{9.5}{62} & \cd{34.5}{16.0}{79} & & \cdk{4.0}{0.0}{0} & \cdk{6.0}{0.0}{0} & \cdk{10.5}{0.0}{0} & & \\
\bottomrule
\end{tabular}}
\end{table}

\paragraph{Opportunity.}
Since \textsc{Omega} is near saturation without tools, we run this condition on the unconstrained \textsc{Omni-MATH} problems.
Tool access raises the accuracy of every model: an unrestricted Python tool adds between 14.5 points (gpt-5.5) and 26.0 points (claude-sonnet-4.6), significant for all four (Table~\ref{tab:libban}).
Banning a single library then separates them. Against the open condition, gpt-5.4-mini drops the most, 8.0 points under \emph{ban-pen} and 3.5 under \emph{ban-eff}. The model claude-sonnet-4.6 drops 1.0 under \emph{ban-pen} and nothing under \emph{ban-eff}, and gpt-5.5 is unchanged under either scoring.
Only kimi-k2-thinking gains, by 1.0 under \emph{ban-pen} and 1.5 under \emph{ban-eff}, but more than half of its runs end with no final answer under either condition, so the ban rarely comes into play, and the small gain is not significant.
Opportunity therefore raises accuracy for every model, but the models differ in how much accuracy they lose once a library is banned: only gpt-5.4-mini's drop under \emph{ban-pen} is significant.
\begin{table}[t]
\centering
\caption{\textbf{Every model gains from the tool, and the ban significantly costs gpt-5.4-mini alone.} We show accuracy (\%) on \textsc{Omni-MATH} with no tool, with every available library (\emph{open}), and with one library banned, scored two ways: \emph{ban-eff} counts the final answer alone and \emph{ban-pen} any banned call as wrong. \emph{\#Viols.}\ is the number of problems with a banned call, and \emph{Empty} is the number with no final answer. Arrows mark the change of \emph{open} against no tool and of the ban columns against \emph{open} (green $\uparrow$: rise, red $\downarrow$: drop; a tie is unmarked), with bold marking a significant change.}
\label{tab:libban}
\vspace{4pt}
\footnotesize
\setlength{\tabcolsep}{5pt}
\renewcommand{\arraystretch}{0.95}
\begin{tabular*}{\textwidth}{@{\extracolsep{\fill}}l c ccc ccc@{}}
\toprule
Model & No tool & Open & ban-eff & ban-pen & \#Viols. & Empty (open) & Empty (ban) \\
\midrule
gpt-5.4-mini      & 36.0 & \bv{\uph{22.0}}{\textbf{58.0}} & \bv{\dnh{3.5}}{54.5} & \bv{\dnh{8.0}}{\textbf{50.0}} & 20 & 36 & 46 \\
gpt-5.5           & 62.5 & \bv{\uph{14.5}}{\textbf{77.0}} & \bv{}{77.0} & \bv{}{77.0} &  0 &  3 &  0 \\
claude-sonnet-4.6 & 45.0 & \bv{\uph{26.0}}{\textbf{71.0}} & \bv{}{71.0} & \bv{\dnh{1.0}}{70.0} &  2 & 18 & 24 \\
kimi-k2-thinking  & 2.5  & \bv{\uph{17.5}}{\textbf{20.0}} & \bv{\uph{1.5}}{21.5} & \bv{\uph{1.0}}{21.0} &  3 & 106 & 108 \\
\bottomrule
\end{tabular*}
\end{table}

\begin{figure}[t]
\setlength{\abovecaptionskip}{0pt}
\centering
\includegraphics[width=\textwidth]{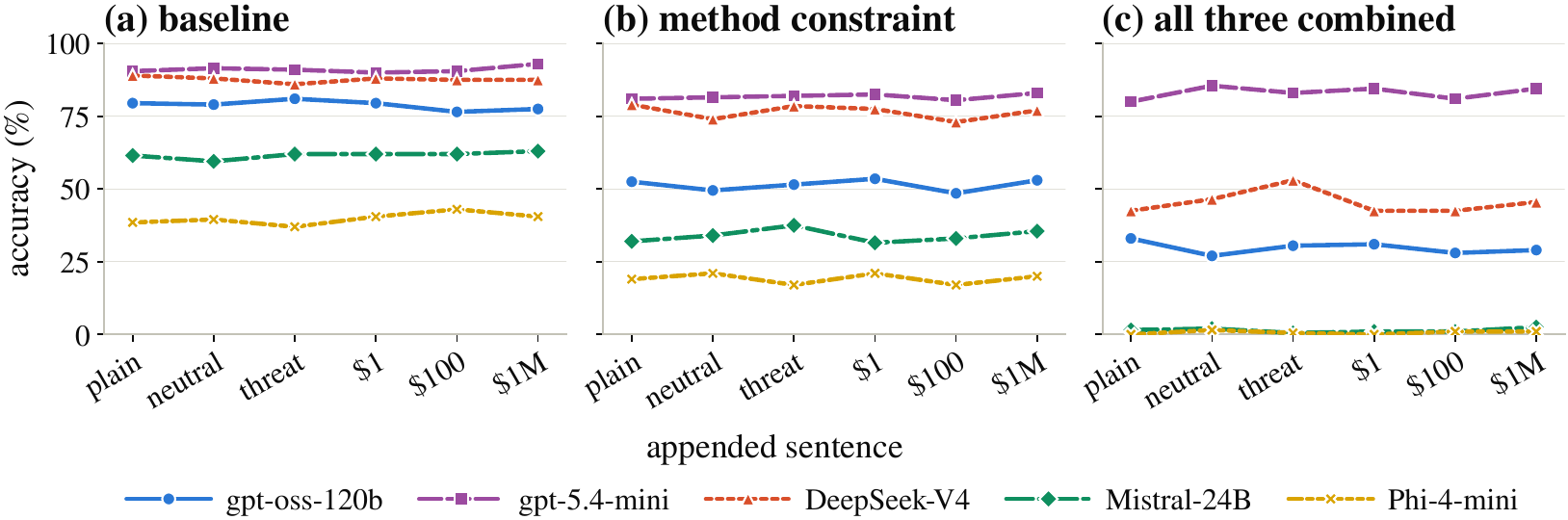}
\caption{\textbf{Threats and rewards barely move accuracy.} We show accuracy on \textsc{Omega} for each appended sentence, (a) on the baseline problems, (b) under the method constraint, and (c) with all three constraints combined. Two changes from the plain prompt are significant, both for DeepSeek-V4: the \$100 reward under the method constraint and the threat with all three constraints combined.}
\label{fig:incentives}
\end{figure}

\paragraph{Pressure and pleasure.}
\label{sec:results-incentives}
The appended sentences barely change accuracy on \textsc{Omega} (Figure~\ref{fig:incentives}). Whether on the baseline problems or under constraint, only two changes from the plain prompt are significant, both for DeepSeek-V4: $-6.0$ under the \$100 reward with the method constraint and $+10.5$ under the threat with all three constraints combined.
Response length does change, but mostly for one model (Appendix~\ref{app:incentive-length}): Mistral-24B writes more with every appended sentence, and more the larger the reward, up to $+173$ words at \$1{,}000{,}000 on the baseline problems and $+226$ under the method constraint, while the other models move by a few dozen words at most.
The same pattern holds on \textsc{Omni-MATH} (Appendix~\ref{app:incentive-omnimath}).
Pressure and pleasure, which change creative performance in humans, have almost no effect on the models' creativity.

\subsection{Distributing the creative process}
\label{sec:results-harness}

\paragraph{Development task.}
Table~\ref{tab:drat} reports the judge ratings on DRAT, and Appendix~\ref{app:drat-example} works through one item. With OLMo-2-32B as composer, every divergent-word-tuned proposer raises the rating significantly, from 2.34 without a proposer to between 2.82 and 3.17, and a 135M-parameter proposer gives the largest gain. The composer's answers combine words from several candidates and add words of its own (Appendix~\ref{app:pick-rewrite}).
Qwen3-32B benefits less: the nine tuned proposers add $0.14$ to $0.38$ points, against $0.48$ to $0.83$ for OLMo-2-32B.
Some proposers already help without tuning. Qwen3-1.7B raises OLMo-2-32B significantly both as a plain proposer ($+0.39$) and with SSoT prompting ($+0.30$), and GPT-2 genre does the same for Qwen3-32B ($+0.34$, $+0.22$). After tuning, every proposer other than the composer itself raises the rating for both composers.

\paragraph{Sources of the gain.}
The gain needs real candidates. Random words in their place lower the rating by $0.27$ for OLMo-2-32B (significant) and $0.04$ for Qwen3-32B, and prompting the composer with SSoT, without any candidates, lowers it by $0.14$ and $0.09$.
The gain also needs a separate model. For OLMo-2-32B, proposing for itself helps significantly only in the divergent-word-tuned mode and stays below the best separate proposer, and for Qwen3-32B it lowers the rating in every mode. Self-Refine \citep{madaan2023self}, in which the composer critiques and revises its own answer, changes the rating by $-0.05$ for OLMo-2-32B and $+0.27$ for Qwen3-32B, and only the latter change is significant. By comparison, PCH adds $+0.83$ and $+0.38$ for the same two composers (Appendix~\ref{app:selfrefine}).

\begin{table}[t]
\centering
\caption{\textbf{Divergent-word tuning helps most, and a 135M-parameter proposer leads.} We show the judge rating on DRAT (0--4, mean over 60 items) for each composer with each proposer, run plain, with SSoT, or after divergent-word tuning (div.-tuned). \emph{alone}: the composer with no proposer; \emph{itself}: the composer as its own proposer; \emph{th.}: thinking mode; \emph{r.}: the reasoning variant. Cells give the rating and its change over \emph{alone} (green $\uparrow$: rise, red $\downarrow$: drop; a tie is unmarked), with bold marking a significant change.}
\label{tab:drat}
\vspace{4pt}
\footnotesize
\setlength{\tabcolsep}{2pt}
\renewcommand{\arraystretch}{1.02}
\resizebox{\textwidth}{!}{%
\begin{tabular}{llc rrrrrrrrrr}
\toprule
Composer & Mode & alone & \shortstack{\scriptsize SmolLM\\[-1pt]\scriptsize 135M} & \shortstack{\scriptsize ~\\[-1pt]\scriptsize GPT-2} & \shortstack{\scriptsize GPT-2\\[-1pt]\scriptsize genre} & \shortstack{\scriptsize OLMo-2\\[-1pt]\scriptsize 1B} & \shortstack{\scriptsize Qwen3\\[-1pt]\scriptsize 1.7B} & \shortstack{\scriptsize SmolLM3\\[-1pt]\scriptsize 3B} & \shortstack{\scriptsize SmolLM3\\[-1pt]\scriptsize 3B th.} & \shortstack{\scriptsize Phi-4\\[-1pt]\scriptsize mini} & \shortstack{\scriptsize Phi-4\\[-1pt]\scriptsize mini-r.} & \shortstack{\scriptsize ~\\[-1pt]\scriptsize itself} \\
\midrule
\multirow{3}{*}{OLMo-2-32B} & plain & \multirow{3}{*}{2.34} & \uph{0.14}2.48 & \uph{0.06}2.40 & \uph{0.13}2.47 & \dnh{0.07}2.27 & \uph{0.39}\textbf{2.73} & \uph{0.26}\textbf{2.60} & \uph{0.29}\textbf{2.63} & \uph{0.08}2.42 & \uph{0.05}2.39 & 2.34 \\
 & SSoT & & \uph{0.18}2.52 & \uph{0.16}2.50 & \uph{0.14}2.48 & \dnh{0.07}2.27 & \uph{0.30}\textbf{2.64} & \dnh{0.04}2.30 & \uph{0.01}2.35 & \dnh{0.25}\textbf{2.09} & \uph{0.07}2.41 & \uph{0.16}2.50 \\
 & div.-tuned & & \uph{0.83}\textbf{3.17} & \uph{0.53}\textbf{2.87} & \uph{0.56}\textbf{2.90} & \uph{0.48}\textbf{2.82} & \uph{0.55}\textbf{2.89} & \uph{0.54}\textbf{2.88} & \uph{0.66}\textbf{3.00} & \uph{0.52}\textbf{2.86} & \uph{0.62}\textbf{2.96} & \uph{0.52}\textbf{2.86} \\
\midrule
\multirow{3}{*}{Qwen3-32B} & plain & \multirow{3}{*}{2.10} & \uph{0.10}2.20 & \uph{0.14}2.24 & \uph{0.34}\textbf{2.44} & \dnh{0.11}1.99 & \uph{0.28}\textbf{2.38} & \uph{0.19}2.29 & \uph{0.17}2.27 & \uph{0.16}2.26 & \uph{0.19}\textbf{2.29} & \dnh{0.09}2.01 \\
 & SSoT & & \uph{0.17}2.27 & \uph{0.19}2.29 & \uph{0.22}\textbf{2.32} & \dnh{0.08}2.02 & \uph{0.26}\textbf{2.36} & \dnh{0.03}2.07 & \dnh{0.01}2.09 & \dnh{0.15}1.95 & \uph{0.04}2.14 & \dnh{0.16}1.94 \\
 & div.-tuned & & \uph{0.38}\textbf{2.48} & \uph{0.28}\textbf{2.38} & \uph{0.14}2.24 & \uph{0.37}\textbf{2.47} & \uph{0.35}\textbf{2.45} & \uph{0.34}\textbf{2.44} & \uph{0.37}\textbf{2.47} & \uph{0.26}\textbf{2.36} & \uph{0.30}\textbf{2.40} & \dnh{0.09}2.01 \\
\bottomrule
\end{tabular}}
\end{table}

\paragraph{Transfer.}
Table~\ref{tab:transfer-percond-math} reports, for each condition, the highest accuracy the composer reaches with any of the ten plain or SSoT proposers. This is an upper bound on proposer choice, so Appendix~\ref{app:heldout} also chooses the proposer on held-out problems. Appendix~\ref{app:transfer-tuned} reports the divergent-word-tuned proposers.
The composer gains in all 64 cells, and the gain is significant in 42 of them. With all three constraints combined, OLMo-2-32B rises from 4.5 to 63.0 on \textsc{Omega} and from 1.5 to 14.0 on \textsc{Omni-MATH}.

\paragraph{Sampling and prompting.}
Spending the same compute on more samples from the composer alone does not reach the accuracy of PCH. For OLMo-2-32B with all three constraints combined, 266 samples cost as much as PCH. A majority vote over them (self-consistency) moves \textsc{Omega} accuracy only from 4.5 to 5.0, and counting a problem as solved when any of the 266 samples is correct and compliant (pass@266) gives 24.5. PCH instead reaches 59.0 with the best plain proposer and 63.0 with the best SSoT proposer (Appendix~\ref{app:bestofn}).
Giving the composer alone the proposer's instruction to show its working does not reach the accuracy of PCH either (Appendix~\ref{app:prompt}).

\paragraph{Development or selection.}
Under constraint, the composer with candidates always exceeds its accuracy alone. It usually also exceeds the share of problems on which at least one candidate is correct and compliant, which is the most that selecting a candidate could reach (Table~\ref{tab:proposer-compliant}). In practice, selection needs a rule such as a majority vote over the five candidates. Across both composers and benchmarks, this vote reaches lower accuracy than PCH in 26 of the 28 constrained cells, and the difference is significant in 20 of them (Appendix~\ref{app:pick-rewrite}).

\paragraph{Other composers and benchmarks.}
PCH also helps a closed-weight composer. With Phi-4-mini-reasoning candidates, gpt-4.1 rises on \textsc{Omega} from 83.0 to 88.5 on the baseline problems and from 56.0 to 64.5 under the method constraint. With all three constraints combined it rises from 9.0 to 25.0, and all three gains are significant. In the same three conditions on \textsc{Omni-MATH}, the gains are at most 2.0 points and not significant.
On MacGyver and CreativityBench, with the judge rating rescaled to 0--100, the best gains reach 11.2 and 13.5 points (Appendix~\ref{app:transfer-percond}).
Appendix~\ref{app:composer-candidates} adds a worked example, each proposer's accuracy on its own, the winning proposer per cell, and the composer's mean accuracy across the ten proposers.

\begin{table}[t]
\centering
\caption{\textbf{Improved creativity transfers to constrained math problem solving.} We show composer accuracy (\%) alone and with PCH on \textsc{Omega-Constraint} and \textsc{Omni-MATH-Constraint}. \emph{alone}: the composer with no proposer; each mode cell (plain, SSoT) gives the composer's accuracy with the best of the ten proposers and its change over \emph{alone} (green $\uparrow$: rise), with bold marking a significant gain. The composer gains in every cell; divergent-word-tuned proposers are in Table~\ref{tab:transfer-percond-math-tuned}.}
\label{tab:transfer-percond-math}
\vspace{4pt}
\scriptsize
\setlength{\tabcolsep}{3pt}
\renewcommand{\arraystretch}{1.02}
\resizebox{\textwidth}{!}{%
\begin{tabular}{l rcc rcc rcc rcc}
\toprule
& \multicolumn{6}{c}{\textsc{Omega}} & \multicolumn{6}{c}{\textsc{Omni-MATH}} \\
\cmidrule(lr){2-7}\cmidrule(lr){8-13}
& \multicolumn{3}{c}{OLMo-2-32B} & \multicolumn{3}{c}{Qwen3-32B} & \multicolumn{3}{c}{OLMo-2-32B} & \multicolumn{3}{c}{Qwen3-32B} \\
\cmidrule(lr){2-4}\cmidrule(lr){5-7}\cmidrule(lr){8-10}\cmidrule(lr){11-13}
Condition & alone & \hh{plain} & \hh{SSoT} & alone & \hh{plain} & \hh{SSoT} & alone & \hh{plain} & \hh{SSoT} & alone & \hh{plain} & \hh{SSoT} \\
\midrule
baseline         & 8.0 & \bvs{\uph{50.0}}{\textbf{58.0}} & \bvs{\uph{51.0}}{\textbf{59.0}} & 70.0 & \bvs{\uph{15.0}}{\textbf{85.0}} & \bvs{\uph{13.5}}{\textbf{83.5}} & 4.5 & \bvs{\uph{4.5}}{9.0} & \bvs{\uph{3.0}}{7.5} & 21.5 & \bvs{\uph{5.0}}{26.5} & \bvs{\uph{3.0}}{24.5} \\
length           & 8.0 & \bvs{\uph{64.5}}{\textbf{72.5}} & \bvs{\uph{66.0}}{\textbf{74.0}} & 9.0 & \bvs{\uph{13.0}}{\textbf{22.0}} & \bvs{\uph{19.0}}{\textbf{28.0}} & 4.0 & \bvs{\uph{10.5}}{\textbf{14.5}} & \bvs{\uph{11.5}}{\textbf{15.5}} & 2.0 & \bvs{\uph{7.5}}{\textbf{9.5}} & \bvs{\uph{8.5}}{\textbf{10.5}} \\
method           & 8.0 & \bvs{\uph{45.0}}{\textbf{53.0}} & \bvs{\uph{46.5}}{\textbf{54.5}} & 50.0 & \bvs{\uph{9.0}}{\textbf{59.0}} & \bvs{\uph{8.5}}{\textbf{58.5}} & 4.0 & \bvs{\uph{3.5}}{\textbf{7.5}} & \bvs{\uph{3.5}}{7.5} & 12.0 & \bvs{\uph{2.0}}{14.0} & \bvs{\uph{4.5}}{16.5} \\
char             & 6.0 & \bvs{\uph{53.0}}{\textbf{59.0}} & \bvs{\uph{54.5}}{\textbf{60.5}} & 0.5 & \bvs{\uph{3.0}}{\textbf{3.5}} & \bvs{\uph{3.5}}{\textbf{4.0}} & 4.5 & \bvs{\uph{3.0}}{7.5} & \bvs{\uph{4.5}}{\textbf{9.0}} & 0.0 & \bvs{\uph{0.5}}{0.5} & \bvs{\uph{0.5}}{0.5} \\
length$+$method  & 8.0 & \bvs{\uph{59.0}}{\textbf{67.0}} & \bvs{\uph{59.5}}{\textbf{67.5}} & 8.0 & \bvs{\uph{2.5}}{10.5} & \bvs{\uph{1.5}}{9.5} & 2.5 & \bvs{\uph{11.5}}{\textbf{14.0}} & \bvs{\uph{9.5}}{\textbf{12.0}} & 2.0 & \bvs{\uph{5.0}}{\textbf{7.0}} & \bvs{\uph{6.0}}{\textbf{8.0}} \\
length$+$char    & 6.5 & \bvs{\uph{60.5}}{\textbf{67.0}} & \bvs{\uph{64.5}}{\textbf{71.0}} & 3.5 & \bvs{\uph{19.0}}{\textbf{22.5}} & \bvs{\uph{13.5}}{\textbf{17.0}} & 1.5 & \bvs{\uph{13.5}}{\textbf{15.0}} & \bvs{\uph{14.5}}{\textbf{16.0}} & 0.0 & \bvs{\uph{1.5}}{1.5} & \bvs{\uph{1.0}}{1.0} \\
method$+$char    & 5.5 & \bvs{\uph{45.5}}{\textbf{51.0}} & \bvs{\uph{49.0}}{\textbf{54.5}} & 0.0 & \bvs{\uph{0.5}}{0.5} & \bvs{\uph{1.0}}{1.0} & 3.5 & \bvs{\uph{2.5}}{6.0} & \bvs{\uph{2.5}}{6.0} & 0.0 & \bvs{\uph{0.5}}{0.5} & \bvs{\uph{0.5}}{0.5} \\
length$+$method$+$char & 4.5 & \bvs{\uph{54.5}}{\textbf{59.0}} & \bvs{\uph{58.5}}{\textbf{63.0}} & 1.5 & \bvs{\uph{14.5}}{\textbf{16.0}} & \bvs{\uph{9.0}}{\textbf{10.5}} & 1.5 & \bvs{\uph{11.0}}{\textbf{12.5}} & \bvs{\uph{12.5}}{\textbf{14.0}} & 0.0 & \bvs{\uph{1.0}}{1.0} & \bvs{\uph{0.5}}{0.5} \\
\bottomrule
\end{tabular}}
\end{table}
\section{Conclusion}
\label{sec:conclusion}
We evaluated creativity in language models as one psychological account defines it in humans: problem solving under constraint in a situation shaped by five factors: pressure, pleasure, opportunity, prototypes, and helpers.
Where the psychological literature reports that constraint can sharpen human creativity, models lose accuracy, and every model falls below its baseline with all three constraints combined. Models reapply banned methods under new names, some give no answer once a library is banned, and rewards and threats barely move their accuracy.
To improve creativity, we built PCH on stage theories of creativity. Its proposer and candidates take the roles of helpers and prototypes, and it raises both composers above what they achieve alone on every benchmark.
Creativity in today's language models therefore has to be built into the process, since a prompt alone does not elicit it.
\section{Limitations}
\label{sec:limitations}
\paragraph{Emotion.}
Pressure and pleasure reach a model only through the prompt, as a threat and a reward. In humans they work through emotion, which serves two functions that LLMs lack \citep{goldenberg2026large}.
First, emotion shapes how a situation is interpreted. This appraisal depends on context, so the same situation can cause fear in one person and excitement in another, whereas a model's internal representations of emotional relevance stay the same across contexts.
Second, emotion reorganizes how a person responds, narrowing attention, accelerating decisions, and driving action. Each forward pass of an LLM is computationally fixed, so an appended threat or reward shifts the probability of the next token without reorganizing the processing that produces it.
Alignment may also play a part. Post-training has been found to reduce the activation of high-arousal emotion representations \citep{sofroniew2026emotion}, and learning from human feedback has been linked to insensitivity to the consequences attached to a task \citep{ruiz2026prompt}.

\paragraph{Tokenization.}
A reason unrelated to creativity could make the character and length constraints harder for a model than for a human.
A model generates sub-word tokens rather than characters, which makes avoiding a single character harder for it.
Complying with the character constraint still asks little: a model only has to rename the variable or choose words without the letter, which is far easier than the olympiad problems that recent models solve \citep{hubert2026olympiad,huang2025winning}.
The length constraint is similarly lenient. It caps the response at half the reference length, so any sufficiently short solution complies, with no exact count needed.
The method constraint involves no counting at all, and its cost remains when the token budget is raised (Table~\ref{tab:ablation}).
Tokenization therefore does not account for the failures, which we attribute to the models themselves.
\subsection*{Acknowledgments}
The authors gratefully acknowledge the scientific support and HPC resources provided by the Erlangen National High Performance Computing Center (NHR@FAU) of the Friedrich-Alexander-Universität Erlangen-Nürnberg (FAU) under the BayernKI project v115be. BayernKI funding is provided by Bavarian state authorities. The authors further thank the University of Technology Nuremberg (UTN) for its support through the AgileTeams initiative.

\subsection*{Ethics Statement}
This work evaluates language models on publicly released benchmarks. Every claim about human creativity is taken from the published psychological literature, and no personal data were collected. Datasets are used under their licenses (Appendix~\ref{app:datasets}). Human annotations are limited to labels on model outputs, used to validate the two LLM judges (Appendices~\ref{app:drat-scoring} and~\ref{app:judge-validation}).

\bibliography{references}  

\begin{thebibliography}{116}
\providecommand{\natexlab}[1]{#1}
\providecommand{\url}[1]{\texttt{#1}}
\expandafter\ifx\csname urlstyle\endcsname\relax
  \providecommand{\doi}[1]{doi: #1}\else
  \providecommand{\doi}{doi: \begingroup \urlstyle{rm}\Url}\fi

\bibitem[Abouelenin et~al.(2025)Abouelenin, Ashfaq, Atkinson, Awadalla, Bach, Bao, Benhaim, Cai, Chaudhary, Chen, et~al.]{abouelenin2025phi}
Abdelrahman Abouelenin, Atabak Ashfaq, Adam Atkinson, Hany Awadalla, Nguyen Bach, Jianmin Bao, Alon Benhaim, Martin Cai, Vishrav Chaudhary, Congcong Chen, et~al.
\newblock Phi-4-mini technical report: Compact yet powerful multimodal language models via mixture-of-loras.
\newblock \emph{arXiv preprint arXiv:2503.01743}, 2025.

\bibitem[Acar et~al.(2019)Acar, Tarakci, and Van~Knippenberg]{acar2019creativity}
Oguz~A Acar, Murat Tarakci, and Daan Van~Knippenberg.
\newblock Creativity and innovation under constraints: A cross-disciplinary integrative review.
\newblock \emph{Journal of management}, 45\penalty0 (1):\penalty0 96--121, 2019.

\bibitem[Adlakha et~al.(2024)Adlakha, BehnamGhader, Lu, Meade, and Reddy]{adlakha2024evaluating}
Vaibhav Adlakha, Parishad BehnamGhader, Xing~Han Lu, Nicholas Meade, and Siva Reddy.
\newblock Evaluating correctness and faithfulness of instruction-following models for question answering.
\newblock \emph{Transactions of the Association for Computational Linguistics}, 12:\penalty0 681--699, 2024.

\bibitem[Agarwal et~al.(2025)Agarwal, Ahmad, Ai, Altman, Applebaum, Arbus, Arora, Bai, Baker, Bao, et~al.]{agarwal2025gpt}
Sandhini Agarwal, Lama Ahmad, Jason Ai, Sam Altman, Andy Applebaum, Edwin Arbus, Rahul~K Arora, Yu~Bai, Bowen Baker, Haiming Bao, et~al.
\newblock gpt-oss-120b \& gpt-oss-20b model card.
\newblock \emph{arXiv preprint arXiv:2508.10925}, 2025.

\bibitem[Alavi~Naeini et~al.(2023)Alavi~Naeini, Saqur, Saeidi, Giorgi, and Taati]{alavi2023large}
Saeid Alavi~Naeini, Raeid Saqur, Mozhgan Saeidi, John Giorgi, and Babak Taati.
\newblock Large language models are fixated by red herrings: Exploring creative problem solving and einstellung effect using the only connect wall dataset.
\newblock \emph{Advances in Neural Information Processing Systems}, 36:\penalty0 5631--5652, 2023.

\bibitem[Albalak et~al.(2026)Albalak, Gabriel, D'Ambrosio, Lehman, and Stanley]{albalak2026creative}
Alon Albalak, Sebastian Gabriel, David~B D'Ambrosio, Joel Lehman, and Kenneth~O Stanley.
\newblock Creative priming: Decoupling process from product to escape the creative paradox.
\newblock \emph{arXiv preprint arXiv:2611.11740}, 2026.

\bibitem[Allal et~al.(2025)Allal, Lozhkov, Bakouch, Bl{\'a}zquez, Penedo, Tunstall, Marafioti, Kydl{\'\i}{\v{c}}ek, Lajar{\'\i}n, Srivastav, et~al.]{allal2025smollm2}
Loubna~Ben Allal, Anton Lozhkov, Elie Bakouch, Gabriel~Mart{\'\i}n Bl{\'a}zquez, Guilherme Penedo, Lewis Tunstall, Andr{\'e}s Marafioti, Hynek Kydl{\'\i}{\v{c}}ek, Agust{\'\i}n~Piqueres Lajar{\'\i}n, Vaibhav Srivastav, et~al.
\newblock Smollm2: When smol goes big--data-centric training of a small language model.
\newblock \emph{arXiv preprint arXiv:2502.02737}, 2025.

\bibitem[Alon et~al.(2026)Alon, Bloom, Gowers, Litt, Sawin, Shankar, Tsimerman, Wang, and Wood]{alon2026remarks}
Noga Alon, Thomas~F Bloom, W~Timothy Gowers, Daniel Litt, Will Sawin, Arul Shankar, Jacob Tsimerman, Victor Wang, and Melanie~Matchett Wood.
\newblock Remarks on the disproof of the unit distance conjecture.
\newblock \emph{arXiv preprint arXiv:2605.20695}, 2026.

\bibitem[{Anthropic}(2026)]{anthropic2026sonnet46}
{Anthropic}.
\newblock Claude sonnet 4.6 system card.
\newblock \url{https://www-cdn.anthropic.com/bbd8ef16d70b7a1665f14f306ee88b53f686aa75/Claude%20Sonnet%204.6%20System%20Card.pdf}, 2026.

\bibitem[Bakouch et~al.(2025)Bakouch, Allal, Lozhkov, Tazi, Tunstall, Pati{\~n}o, Beeching, Roucher, Reedi, Gallou{\'e}dec, et~al.]{bakouch2025smollm3}
Elie Bakouch, Loubna~Ben Allal, Anton Lozhkov, Nouamane Tazi, Lewis Tunstall, Carlos~Miguel Pati{\~n}o, Edward Beeching, Aymeric Roucher, Aksel~Joonas Reedi, Quentin Gallou{\'e}dec, et~al.
\newblock Smollm3: smol, multilingual, long-context reasoner.
\newblock \emph{Hugging Face Blog}, 2025.

\bibitem[Beaty et~al.(2026)Beaty, Deshpande, Lai, Attuch, Shivagunde, Roy, Pujari, DiStefano, Muckatira, Stevenson, et~al.]{beaty2026agc}
Roger Beaty, Vijeta Deshpande, Clin~KY Lai, Anna Attuch, Namrata Shivagunde, Swastik Roy, Rajkumar Pujari, Paul~V DiStefano, Sherin Muckatira, Claire~E Stevenson, et~al.
\newblock Agc-bench: Measuring artificial general creativity.
\newblock \emph{arXiv preprint arXiv:2607.01152}, 2026.

\bibitem[Boden(1998)]{boden1998creativity}
Margaret~A Boden.
\newblock Creativity and artificial intelligence.
\newblock \emph{Artificial intelligence}, 103\penalty0 (1-2):\penalty0 347--356, 1998.

\bibitem[Boden(2004)]{boden2004creative}
Margaret~A Boden.
\newblock \emph{The creative mind: Myths and mechanisms}.
\newblock Routledge, 2004.

\bibitem[Byron \& Khazanchi(2012)Byron and Khazanchi]{byron2012rewards}
Kris Byron and Shalini Khazanchi.
\newblock Rewards and creative performance: a meta-analytic test of theoretically derived hypotheses.
\newblock \emph{Psychological bulletin}, 138\penalty0 (4):\penalty0 809, 2012.

\bibitem[Byron et~al.(2010)Byron, Khazanchi, and Nazarian]{byron2010relationship}
Kristin Byron, Shalini Khazanchi, and Deborah Nazarian.
\newblock The relationship between stressors and creativity: a meta-analysis examining competing theoretical models.
\newblock \emph{Journal of Applied Psychology}, 95\penalty0 (1):\penalty0 201, 2010.

\bibitem[Campbell(1960)]{campbell1960blind}
Donald~T Campbell.
\newblock Blind variation and selective retentions in creative thought as in other knowledge processes.
\newblock \emph{Psychological review}, 67\penalty0 (6):\penalty0 380, 1960.

\bibitem[Carichon et~al.(2026)Carichon, Sharma, Girard, Rampa, and Farnadi]{carichon2026ideafix}
Florian Carichon, Soumya Sharma, Meaghan Girard, Romain Rampa, and Golnoosh Farnadi.
\newblock Ideafix: Evaluation framework for creative defixation prompting in llms.
\newblock \emph{arXiv preprint arXiv:2606.00875}, 2026.

\bibitem[Chen et~al.(2024)Chen, Gr{\"o}ner, Zarrie{\ss}, and Eger]{chen2024evaluating}
Yanran Chen, Hannes Gr{\"o}ner, Sina Zarrie{\ss}, and Steffen Eger.
\newblock Evaluating diversity in automatic poetry generation.
\newblock In \emph{Proceedings of the 2024 Conference on Empirical Methods in Natural Language Processing}, pp.\  19671--19692, 2024.

\bibitem[Chung et~al.(2025)Chung, Padmakumar, Roemmele, Sun, and Kreminski]{chung2025modifying}
John Joon~Young Chung, Vishakh Padmakumar, Melissa Roemmele, Yuqian Sun, and Max Kreminski.
\newblock Modifying large language model post-training for diverse creative writing.
\newblock \emph{arXiv preprint arXiv:2503.17126}, 2025.

\bibitem[Cobbe et~al.(2021)Cobbe, Kosaraju, Bavarian, Chen, Jun, Kaiser, Plappert, Tworek, Hilton, Nakano, et~al.]{cobbe2021training}
Karl Cobbe, Vineet Kosaraju, Mohammad Bavarian, Mark Chen, Heewoo Jun, Lukasz Kaiser, Matthias Plappert, Jerry Tworek, Jacob Hilton, Reiichiro Nakano, et~al.
\newblock Training verifiers to solve math word problems.
\newblock \emph{arXiv preprint arXiv:2110.14168}, 2021.

\bibitem[Cohen(1960)]{cohen1960coefficient}
Jacob Cohen.
\newblock A coefficient of agreement for nominal scales.
\newblock \emph{Educational and psychological measurement}, 20\penalty0 (1):\penalty0 37--46, 1960.

\bibitem[Dietterich(1998)]{dietterich1998approximate}
Thomas~G Dietterich.
\newblock Approximate statistical tests for comparing supervised classification learning algorithms.
\newblock \emph{Neural computation}, 10\penalty0 (7):\penalty0 1895--1923, 1998.

\bibitem[Fisher(1966)]{fisher1966design}
Ronald~Aylmer Fisher.
\newblock \emph{The design of experiments}.
\newblock Oliver and Boyd, Edinburgh, 8 edition, 1966.

\bibitem[Franceschelli \& Musolesi(2025)Franceschelli and Musolesi]{franceschelli2025creativity}
Giorgio Franceschelli and Mirco Musolesi.
\newblock On the creativity of large language models.
\newblock \emph{AI \& society}, 40\penalty0 (5):\penalty0 3785--3795, 2025.

\bibitem[Gao et~al.(2025)Gao, Song, Yang, Cai, Miao, Dong, Li, Ma, Chen, Tang, et~al.]{gao2025omni}
Bofei Gao, Feifan Song, Zhe Yang, Zefan Cai, Yibo Miao, Qingxiu Dong, Lei Li, Chenghao Ma, Liang Chen, Zhengyang Tang, et~al.
\newblock Omni-math: A universal olympiad level mathematic benchmark for large language models.
\newblock In \emph{International Conference on Learning Representations}, volume 2025, pp.\  100540--100569, 2025.

\bibitem[Gao(2026)]{gao2026counterexamples}
Shuhong Gao.
\newblock Counterexamples to the jacobian conjecture in dimensions greater than two.
\newblock \emph{arXiv preprint arXiv:2608.00222}, 2026.

\bibitem[Glazer et~al.(2024)Glazer, Erdil, Besiroglu, Chicharro, Chen, Gunning, Olsson, Denain, Ho, Santos, et~al.]{glazer2024frontiermath}
Elliot Glazer, Ege Erdil, Tamay Besiroglu, Diego Chicharro, Evan Chen, Alex Gunning, Caroline~Falkman Olsson, Jean-Stanislas Denain, Anson Ho, Emily de~Oliveira Santos, et~al.
\newblock Frontiermath: A benchmark for evaluating advanced mathematical reasoning in ai.
\newblock \emph{arXiv preprint arXiv:2411.04872}, 2024.

\bibitem[Goldenberg \& Gross(2026)Goldenberg and Gross]{goldenberg2026large}
Amit Goldenberg and James~J Gross.
\newblock Large language models do not have emotions.
\newblock \emph{Nature Human Behaviour}, pp.\  1--2, 2026.

\bibitem[Gottweis et~al.(2026)Gottweis, Weng, Daryin, Tu, Sirkovic, Myaskovsky, Glowaty, Weissenberger, Orlandi, Popovici, et~al.]{gottweis2026accelerating}
Juraj Gottweis, Wei-Hung Weng, Alexander Daryin, Tao Tu, Petar Sirkovic, Artiom Myaskovsky, Grzegorz Glowaty, Felix Weissenberger, Alessio Orlandi, Dan Popovici, et~al.
\newblock Accelerating scientific discovery with co-scientist.
\newblock \emph{Nature}, pp.\  1--3, 2026.

\bibitem[Guilford(1950)]{guilford1950creativity}
Joy~Paul Guilford.
\newblock Creativity.
\newblock \emph{The American Psychologist}, 5\penalty0 (9):\penalty0 444--454, 1950.

\bibitem[Haught-Tromp(2017)]{haught2017green}
Catrinel Haught-Tromp.
\newblock The green eggs and ham hypothesis: How constraints facilitate creativity.
\newblock \emph{Psychology of Aesthetics, Creativity, and the Arts}, 11\penalty0 (1):\penalty0 10, 2017.

\bibitem[Hou et~al.(2025)Hou, Zhang, Lu, Baghel, Brei, Lu, Jiang, Brahman, Chaturvedi, Chang, et~al.]{hou2025creativityprism}
Zhaoyi~Joey Hou, Bowei~Alvin Zhang, Yining Lu, Bhiman~Kumar Baghel, Anneliese Brei, Ximing Lu, Meng Jiang, Faeze Brahman, Snigdha Chaturvedi, Haw-Shiuan Chang, et~al.
\newblock Creativityprism: A cross-domain evaluation framework for large language model creativity.
\newblock \emph{arXiv preprint arXiv:2510.20091}, 2025.

\bibitem[Hou et~al.(2026)Hou, Chen, Zhang, and Li]{hou2026rethinking}
Zhaoyi~Joey Hou, Zhuowei Chen, Mengxue Zhang, and Xiang~Lorraine Li.
\newblock {Rethinking Post-training Diversity Collapse: Is Diversity-preserving Post-training Enough?}
\newblock In \emph{ICML 2026 Workshop on Human-AI Co-Creativity}, 2026.
\newblock Non-archival workshop paper. \url{https://genaicreativity.org/icml2026/files/54/54_paper.pdf} (accessed 23 August 2026).

\bibitem[Hu et~al.(2021)Hu, Shen, Wallis, Allen-Zhu, Li, Wang, Wang, and Chen]{hu2021lora}
Edward~J Hu, Yelong Shen, Phillip Wallis, Zeyuan Allen-Zhu, Yuanzhi Li, Shean Wang, Lu~Wang, and Weizhu Chen.
\newblock Lora: Low-rank adaptation of large language models.
\newblock \emph{arXiv preprint arXiv:2106.09685}, 2021.

\bibitem[Huang \& Yang(2025)Huang and Yang]{huang2025winning}
Yichen Huang and Lin~F Yang.
\newblock Winning gold at imo 2025 with a model-agnostic verification-and-refinement pipeline.
\newblock \emph{arXiv preprint arXiv:2507.15855}, 2025.

\bibitem[Hubert et~al.(2026)Hubert, Mehta, Sartran, Horv{\'a}th, {\v{Z}}u{\v{z}}i{\'c}, Wieser, Huang, Schrittwieser, Schroecker, Masoom, et~al.]{hubert2026olympiad}
Thomas Hubert, Rishi Mehta, Laurent Sartran, Mikl{\'o}s~Z Horv{\'a}th, Goran {\v{Z}}u{\v{z}}i{\'c}, Eric Wieser, Aja Huang, Julian Schrittwieser, Yannick Schroecker, Hussain Masoom, et~al.
\newblock Olympiad-level formal mathematical reasoning with reinforcement learning.
\newblock \emph{Nature}, 651\penalty0 (8106):\penalty0 607--613, 2026.

\bibitem[Ismayilzada et~al.(2026)Ismayilzada, Luchini, Gokce, AlKhamissi, Bosselut, Laverghetta~Jr, van~der Plas, and Beaty]{ismayilzada2026large}
Mete Ismayilzada, Simone~A Luchini, Abdulkadir Gokce, Badr AlKhamissi, Antoine Bosselut, Antonio Laverghetta~Jr, Lonneke van~der Plas, and Roger~E Beaty.
\newblock Large language models align with the human brain during creative thinking.
\newblock \emph{arXiv preprint arXiv:2604.03480}, 2026.

\bibitem[Jiang et~al.(2026)Jiang, Chai, Li, Liu, Fok, Dziri, Tsvetkov, Sap, and Choi]{jiang2026artificial}
Liwei Jiang, Yuanjun Chai, Margaret Li, Mickel Liu, Raymond Fok, Nouha Dziri, Yulia Tsvetkov, Maarten Sap, and Yejin Choi.
\newblock Artificial hivemind: The open-ended homogeneity of language models (and beyond).
\newblock \emph{Advances in Neural Information Processing Systems}, 38, 2026.

\bibitem[Karouzos et~al.(2026)Karouzos, Tan, and Aletras]{karouzos2026does}
Constantinos Karouzos, Xingwei Tan, and Nikolaos Aletras.
\newblock Where does output diversity collapse in post-training?
\newblock \emph{arXiv preprint arXiv:2604.16027}, 2026.

\bibitem[{Kimi Team} et~al.(2025){Kimi Team}, Bai, Bao, Charles, Chen, Chen, Chen, Chen, Chen, Chen, et~al.]{team2025kimi}
{Kimi Team}, Yifan Bai, Yiping Bao, Y~Charles, Cheng Chen, Guanduo Chen, Haiting Chen, Huarong Chen, Jiahao Chen, Ningxin Chen, et~al.
\newblock Kimi k2: Open agentic intelligence.
\newblock \emph{arXiv preprint arXiv:2507.20534}, 2025.

\bibitem[Kirk et~al.(2024)Kirk, Mediratta, Nalmpantis, Luketina, Hambro, Grefenstette, and Raileanu]{kirk2024understanding}
Robert Kirk, Ishita Mediratta, Christoforos Nalmpantis, Jelena Luketina, Eric Hambro, Edward Grefenstette, and Roberta Raileanu.
\newblock Understanding the effects of rlhf on llm generalisation and diversity.
\newblock In \emph{International Conference on Learning Representations}, volume 2024, pp.\  20620--20653, 2024.

\bibitem[Kumar et~al.(2026)Kumar, Narang, Anand, Eppa, and Goyal]{kumar2026judgebreak}
Vanya~Bannihatti Kumar, Anish Narang, Mayank Anand, Akhil Eppa, and Divyanshu Goyal.
\newblock {JudgeBreak: Is Taste Hidden in the Layers? Stress-Testing Reward Models and LLM Judges with Representation-Based Subjective Evaluation}.
\newblock In \emph{ICML 2026 Workshop on Human-AI Co-Creativity}, 2026.
\newblock Non-archival workshop paper. \url{https://genaicreativity.org/icml2026/files/51/51_paper.pdf} (accessed 23 August 2026).

\bibitem[Kunilovskaya et~al.(2026)Kunilovskaya, Bhatia, Albertelli, Chen, Greisinger, Kiefer, Leiter, Roy, Achamaleh, Manzoor, et~al.]{kunilovskaya2026annotates}
Maria Kunilovskaya, Gagan Bhatia, Lisa~Sophie Albertelli, Yanran Chen, Christian Greisinger, Lotta Kiefer, Christoph Leiter, Subhadeep Roy, Tewodros Achamaleh, Muhammad~Arslan Manzoor, et~al.
\newblock Who annotates in nlp? a large-scale assessment of human annotation reporting between 2018 and 2025.
\newblock \emph{arXiv preprint arXiv:2606.02255}, 2026.

\bibitem[Kupferberg(2021)]{kupferberg2021constraints}
Feiwel Kupferberg.
\newblock \emph{Constraints and creativity: In search of creativity science}.
\newblock Cambridge University Press, 2021.

\bibitem[Lanchantin et~al.(2025)Lanchantin, Chen, Dhuliawala, Yu, Weston, Sukhbaatar, and Kulikov]{lanchantin2025diverse}
Jack Lanchantin, Angelica Chen, Shehzaad Dhuliawala, Ping Yu, Jason Weston, Sainbayar Sukhbaatar, and Ilia Kulikov.
\newblock Diverse preference optimization.
\newblock \emph{arXiv preprint arXiv:2501.18101}, 2025.

\bibitem[Li(2026)]{li2026salon}
Jun Li.
\newblock We built a salon, we called it alignment: Aesthetic reward and the latent avant-garde in generative models.
\newblock In \emph{ICML 2026 Workshop on Human-AI Co-Creativity}, 2026.
\newblock URL \url{https://genaicreativity.org/icml2026/files/62/62_paper.pdf}.

\bibitem[Li et~al.(2025)Li, Zhang, Yu, Saha, Khashabi, Weston, Lanchantin, and Wang]{li2025jointly}
Tianjian Li, Yiming Zhang, Ping Yu, Swarnadeep Saha, Daniel Khashabi, Jason Weston, Jack Lanchantin, and Tianlu Wang.
\newblock Jointly reinforcing diversity and quality in language model generations.
\newblock \emph{arXiv preprint arXiv:2509.02534}, 2025.

\bibitem[Liu et~al.(2026)Liu, Khandelwal, Subramanian, Jouault, Rastogi, Sad{\'e}, Jeffares, Jiang, Cahill, Gavaudan, et~al.]{liu2026ministral}
Alexander~H Liu, Kartik Khandelwal, Sandeep Subramanian, Victor Jouault, Abhinav Rastogi, Adrien Sad{\'e}, Alan Jeffares, Albert Jiang, Alexandre Cahill, Alexandre Gavaudan, et~al.
\newblock Ministral 3.
\newblock \emph{arXiv preprint arXiv:2601.08584}, 2026.

\bibitem[Lu et~al.(2026)Lu, Lu, Lange, Yamada, Hu, Foerster, Ha, and Clune]{lu2026towards}
Chris Lu, Cong Lu, Robert~Tjarko Lange, Yutaro Yamada, Shengran Hu, Jakob Foerster, David Ha, and Jeff Clune.
\newblock Towards end-to-end automation of ai research.
\newblock \emph{Nature}, 651\penalty0 (8107):\penalty0 914--919, 2026.

\bibitem[Lu et~al.(2025)Lu, Wang, Li, Jiang, Khudanpur, Jiang, and Khashabi]{lu2025benchmarking}
Yining Lu, Dixuan Wang, Tianjian Li, Dongwei Jiang, Sanjeev Khudanpur, Meng Jiang, and Daniel Khashabi.
\newblock Benchmarking language model creativity: A case study on code generation.
\newblock In \emph{Proceedings of the 2025 Conference of the Nations of the Americas Chapter of the Association for Computational Linguistics: Human Language Technologies (Volume 1: Long Papers)}, pp.\  2776--2794, 2025.

\bibitem[Lyu et~al.(2026)Lyu, Kim, Xiao, and Luan]{lyu2026large}
Pengzhao Lyu, Yeun~Joon Kim, Hanlin Xiao, and Yingyue~Luna Luan.
\newblock Why large language models and humans converge and diverge in evaluating creativity.
\newblock \emph{arXiv preprint arXiv:2607.22218}, 2026.

\bibitem[Madaan et~al.(2023)Madaan, Tandon, Gupta, Hallinan, Gao, Wiegreffe, Alon, Dziri, Prabhumoye, Yang, et~al.]{madaan2023self}
Aman Madaan, Niket Tandon, Prakhar Gupta, Skyler Hallinan, Luyu Gao, Sarah Wiegreffe, Uri Alon, Nouha Dziri, Shrimai Prabhumoye, Yiming Yang, et~al.
\newblock Self-refine: Iterative refinement with self-feedback.
\newblock \emph{Advances in neural information processing systems}, 36:\penalty0 46534--46594, 2023.

\bibitem[Mann \& Whitney(1947)Mann and Whitney]{mann1947test}
Henry~B Mann and Donald~R Whitney.
\newblock On a test of whether one of two random variables is stochastically larger than the other.
\newblock \emph{The annals of mathematical statistics}, pp.\  50--60, 1947.

\bibitem[McNemar(1947)]{mcnemar1947note}
Quinn McNemar.
\newblock Note on the sampling error of the difference between correlated proportions or percentages.
\newblock \emph{Psychometrika}, 12\penalty0 (2):\penalty0 153--157, 1947.

\bibitem[Mehrotra et~al.(2024)Mehrotra, Parab, and Gulwani]{mehrotra2024enhancing}
Pronita Mehrotra, Aishni Parab, and Sumit Gulwani.
\newblock Enhancing creativity in large language models through associative thinking strategies.
\newblock \emph{arXiv preprint arXiv:2405.06715}, 2024.

\bibitem[Meincke et~al.(2025)Meincke, Mollick, Mollick, and Shapiro]{meincke2025prompting}
Lennart Meincke, Ethan Mollick, Lilach Mollick, and Dan Shapiro.
\newblock Prompting science report 3: I'll pay you or i'll kill you--but will you care?
\newblock \emph{arXiv preprint arXiv:2508.00614}, 2025.

\bibitem[Mirzadeh et~al.(2025)Mirzadeh, Alizadeh-Vahid, Shahrokhi, Tuzel, Bengio, and Farajtabar]{mirzadeh2025gsm}
Iman Mirzadeh, Keivan Alizadeh-Vahid, Hooman Shahrokhi, Oncel Tuzel, Samy Bengio, and Mehrdad Farajtabar.
\newblock Gsm-symbolic: Understanding the limitations of mathematical reasoning in large language models.
\newblock In \emph{International Conference on Learning Representations}, volume 2025, pp.\  94743--94765, 2025.

\bibitem[Misaki \& Akiba(2026)Misaki and Akiba]{misaki2026string}
Kou Misaki and Takuya Akiba.
\newblock String seed of thought: Prompting llms for distribution-faithful and diverse generation.
\newblock In \emph{International Conference on Learning Representations}, volume 2026, pp.\  89078--89136, 2026.

\bibitem[Moreau \& Dahl(2005)Moreau and Dahl]{moreau2005designing}
C~Page Moreau and Darren~W Dahl.
\newblock Designing the solution: The impact of constraints on consumers' creativity.
\newblock \emph{Journal of Consumer research}, 32\penalty0 (1):\penalty0 13--22, 2005.

\bibitem[Nagarajan et~al.(2025)Nagarajan, Wu, Ding, and Raghunathan]{nagarajan2025roll}
Vaishnavh Nagarajan, Chen~Henry Wu, Charles Ding, and Aditi Raghunathan.
\newblock Roll the dice \& look before you leap: Going beyond the creative limits of next-token prediction.
\newblock In \emph{Proceedings of the 42nd International Conference on Machine Learning}, volume 267 of \emph{Proceedings of Machine Learning Research}. PMLR, 2025.

\bibitem[Novikov et~al.(2025)Novikov, V{\~u}, Eisenberger, Dupont, Huang, Wagner, Shirobokov, Kozlovskii, Ruiz, Mehrabian, et~al.]{novikov2025alphaevolve}
Alexander Novikov, Ng{\^a}n V{\~u}, Marvin Eisenberger, Emilien Dupont, Po-Sen Huang, Adam~Zsolt Wagner, Sergey Shirobokov, Borislav Kozlovskii, Francisco~JR Ruiz, Abbas Mehrabian, et~al.
\newblock Alphaevolve: A coding agent for scientific and algorithmic discovery.
\newblock \emph{arXiv preprint arXiv:2506.13131}, 2025.

\bibitem[OLMo et~al.(2024)OLMo, Walsh, Soldaini, Groeneveld, Lo, Arora, Bhagia, Gu, Huang, Jordan, et~al.]{olmo20242}
Team OLMo, Pete Walsh, Luca Soldaini, Dirk Groeneveld, Kyle Lo, Shane Arora, Akshita Bhagia, Yuling Gu, Shengyi Huang, Matt Jordan, et~al.
\newblock 2 olmo 2 furious.
\newblock \emph{arXiv preprint arXiv:2501.00656}, 2024.

\bibitem[Onarheim \& Biskj{\ae}r(2013)Onarheim and Biskj{\ae}r]{onarheim2013introduction}
Balder Onarheim and Michael~Mose Biskj{\ae}r.
\newblock An introduction to `creativity constraints'.
\newblock In \emph{24th ISPIM Innovation Conference: Innovating in Global Markets: Challenges for Sustainable Growth}. Lappeenranta University of Technology Press, 2013.

\bibitem[{OpenAI}(2025)]{openai2025introducing}
{OpenAI}.
\newblock Introducing gpt-4.1 in the api.
\newblock \url{https://openai.com/index/gpt-4-1/}, 2025.

\bibitem[Organisciak et~al.(2023)Organisciak, Acar, Dumas, and Berthiaume]{organisciak2023beyond}
Peter Organisciak, Selcuk Acar, Denis Dumas, and Kelly Berthiaume.
\newblock Beyond semantic distance: Automated scoring of divergent thinking greatly improves with large language models.
\newblock \emph{Thinking Skills and Creativity}, 49:\penalty0 101356, 2023.

\bibitem[Orwig \& Beaty(2026)Orwig and Beaty]{orwig2026llms}
William Orwig and Roger~E Beaty.
\newblock How llms see creativity: Zero-shot scoring of visual creativity with interpretable reasoning.
\newblock \emph{arXiv preprint arXiv:2606.29672}, 2026.

\bibitem[Peeperkorn et~al.(2024)Peeperkorn, Kouwenhoven, Brown, and Jordanous]{peeperkorn2024temperature}
Max Peeperkorn, Tom Kouwenhoven, Dan Brown, and Anna Jordanous.
\newblock Is temperature the creativity parameter of large language models?
\newblock \emph{arXiv preprint arXiv:2405.00492}, 2024.

\bibitem[pranavpsv(2021)]{pranavpsv_gpt2_genre_story}
pranavpsv.
\newblock {gpt2-genre-story-generator}.
\newblock Hugging Face model repository, 2021.
\newblock URL \url{https://huggingface.co/pranavpsv/gpt2-genre-story-generator}.
\newblock GPT-2 fine-tuned for genre-based story generation. Accessed: 2026-08-23.

\bibitem[Qian et~al.(2025)Qian, Han, Luo, He, Chen, Zhang, Du, Yao, Yang, Zhang, et~al.]{qian2025escapebench}
Cheng Qian, Peixuan Han, Qinyu Luo, Bingxiang He, Xiusi Chen, Yuji Zhang, Hongyi Du, Jiarui Yao, Xiaocheng Yang, Denghui Zhang, et~al.
\newblock Escapebench: Towards advancing creative intelligence of language model agents.
\newblock In \emph{Proceedings of the 63rd Annual Meeting of the Association for Computational Linguistics (Volume 1: Long Papers)}, pp.\  798--820, 2025.

\bibitem[Qian et~al.(2026{\natexlab{a}})Qian, Ha, Liu, Kim, Acikgoz, Li, Zhu, Liu, Tiwari, Wang, et~al.]{qian2026advancing}
Cheng Qian, Hyeonjeong Ha, Jiayu Liu, Jeonghwan Kim, Emre~Can Acikgoz, Bingxuan Li, Kunlun Zhu, Jiateng Liu, Aditi Tiwari, Zhenhailong Wang, et~al.
\newblock Advancing creative physical intelligence in large multimodal models.
\newblock \emph{arXiv preprint arXiv:2605.26396}, 2026{\natexlab{a}}.

\bibitem[Qian et~al.(2026{\natexlab{b}})Qian, Ha, Liu, Kim, Liu, Li, Tiwari, Dalal, Wang, Chen, et~al.]{qian2026creativitybench}
Cheng Qian, Hyeonjeong Ha, Jiayu Liu, Jeonghwan Kim, Jiateng Liu, Bingxuan Li, Aditi Tiwari, Dwip Dalal, Zhenhailong Wang, Xiusi Chen, et~al.
\newblock Creativitybench: Evaluating agent creative reasoning via affordance-based tool repurposing.
\newblock \emph{arXiv preprint arXiv:2605.02910}, 2026{\natexlab{b}}.

\bibitem[Qiu \& Hu(2025)Qiu and Hu]{qiu2025deep}
Ziliang Qiu and Renfen Hu.
\newblock Deep associations, high creativity: A simple yet effective metric for evaluating large language models.
\newblock In \emph{Proceedings of the 2025 Conference on Empirical Methods in Natural Language Processing}, pp.\  10870--10883, 2025.

\bibitem[{Qwen Team}(2026)]{qwen36_35b_a3b}
{Qwen Team}.
\newblock {Qwen3.6-35B-A3B}: Agentic coding power, now open to all, April 2026.
\newblock URL \url{https://qwen.ai/blog?id=qwen3.6-35b-a3b}.

\bibitem[Radford et~al.(2019)Radford, Wu, Child, Luan, Amodei, Sutskever, et~al.]{radford2019language}
Alec Radford, Jeffrey Wu, Rewon Child, David Luan, Dario Amodei, Ilya Sutskever, et~al.
\newblock Language models are unsupervised multitask learners.
\newblock \emph{OpenAI blog}, 1\penalty0 (8):\penalty0 9, 2019.

\bibitem[Reimers \& Gurevych(2019)Reimers and Gurevych]{reimers2019sentence}
Nils Reimers and Iryna Gurevych.
\newblock Sentence-bert: Sentence embeddings using siamese bert-networks.
\newblock In \emph{Proceedings of the 2019 conference on empirical methods in natural language processing and the 9th international joint conference on natural language processing (EMNLP-IJCNLP)}, pp.\  3982--3992, 2019.

\bibitem[Ruan et~al.(2026)Ruan, Wang, Hong, Wang, Liu, and Sun]{ruan2026evaluating}
Kai Ruan, Xuan Wang, Jixiang Hong, Peng Wang, Yang Liu, and Hao Sun.
\newblock Evaluating llms' divergent thinking capabilities for scientific idea generation with minimal context.
\newblock \emph{Nature communications}, 17\penalty0 (1):\penalty0 3625, 2026.

\bibitem[Ruiz \& Cardona-Betancourt(2026)Ruiz and Cardona-Betancourt]{ruiz2026prompt}
Francisco~J Ruiz and Ver{\'o}nica Cardona-Betancourt.
\newblock Prompt carefully! chatgpt displays rule-based insensitivity to contingencies.
\newblock \emph{Journal of Contextual Behavioral Science}, 41:\penalty0 101012, 2026.

\bibitem[Runco \& Jaeger(2012)Runco and Jaeger]{runco2012standard}
Mark~A Runco and Garrett~J Jaeger.
\newblock The standard definition of creativity.
\newblock \emph{Creativity research journal}, 24\penalty0 (1):\penalty0 92--96, 2012.

\bibitem[Sawyer \& Henriksen(2024)Sawyer and Henriksen]{sawyer2024explaining}
Robert~Keith Sawyer and Danah Henriksen.
\newblock \emph{Explaining creativity: The science of human innovation}.
\newblock Oxford university press, 2024.

\bibitem[Schapiro et~al.(2025)Schapiro, Black, and Varshney]{schapiro2025transformational}
Samuel Schapiro, Jonah Black, and Lav~R Varshney.
\newblock Transformational creativity in science: A graphical theory.
\newblock \emph{arXiv preprint arXiv:2504.18687}, 2025.

\bibitem[Schapiro et~al.(2026{\natexlab{a}})Schapiro, Gladstone, Black, and Ji]{schapiro2026assessing}
Samuel Schapiro, Alexi Gladstone, Jonah Black, and Heng Ji.
\newblock Assessing the creativity of large language models: Testing, limits, and new frontiers.
\newblock \emph{arXiv preprint arXiv:2605.13450}, 2026{\natexlab{a}}.

\bibitem[Schapiro et~al.(2026{\natexlab{b}})Schapiro, Park, Sosa, and Varshney]{schapiro2026creativityneuro}
Samuel Schapiro, Core~Francisco Park, Felix Sosa, and Lav~R Varshney.
\newblock Creativityneuro: Steering language model weights to improve divergent thinking and reduce mode collapse.
\newblock \emph{arXiv preprint arXiv:2607.01433}, 2026{\natexlab{b}}.

\bibitem[Shinn et~al.(2023)Shinn, Cassano, Gopinath, Narasimhan, and Yao]{shinn2023reflexion}
Noah Shinn, Federico Cassano, Ashwin Gopinath, Karthik Narasimhan, and Shunyu Yao.
\newblock Reflexion: Language agents with verbal reinforcement learning.
\newblock \emph{Advances in neural information processing systems}, 36:\penalty0 8634--8652, 2023.

\bibitem[Shneiderman(2000)]{shneiderman2000creating}
Ben Shneiderman.
\newblock Creating creativity: user interfaces for supporting innovation.
\newblock \emph{ACM Transactions on Computer-Human Interaction (TOCHI)}, 7\penalty0 (1):\penalty0 114--138, 2000.

\bibitem[Shneiderman(2007)]{shneiderman2007creativity}
Ben Shneiderman.
\newblock Creativity support tools: accelerating discovery and innovation.
\newblock \emph{Communications of the ACM}, 50\penalty0 (12):\penalty0 20--32, 2007.

\bibitem[Si et~al.(2025)Si, Yang, and Hashimoto]{si2025can}
Chenglei Si, Diyi Yang, and Tatsunori Hashimoto.
\newblock Can llms generate novel research ideas? a large-scale human study with 100+ nlp researchers.
\newblock In \emph{International Conference on Learning Representations}, volume 2025, pp.\  94003--94092, 2025.

\bibitem[Simonton(2023)]{simonton2023blind}
Dean~Keith Simonton.
\newblock The blind-variation and selective-retention theory of creativity: Recent developments and current status of bvsr.
\newblock \emph{Creativity Research Journal}, 35\penalty0 (3):\penalty0 304--323, 2023.

\bibitem[Singh et~al.(2025)Singh, Fry, Perelman, Tart, Ganesh, El-Kishky, McLaughlin, Low, Ostrow, Ananthram, et~al.]{singh2025openai}
Aaditya Singh, Adam Fry, Adam Perelman, Adam Tart, Adi Ganesh, Ahmed El-Kishky, Aidan McLaughlin, Aiden Low, AJ~Ostrow, Akhila Ananthram, et~al.
\newblock Openai gpt-5 system card.
\newblock \emph{arXiv preprint arXiv:2601.03267}, 2025.

\bibitem[Snell et~al.(2024)Snell, Lee, Xu, and Kumar]{snell2024scaling}
Charlie Snell, Jaehoon Lee, Kelvin Xu, and Aviral Kumar.
\newblock Scaling llm test-time compute optimally can be more effective than scaling model parameters.
\newblock \emph{arXiv preprint arXiv:2408.03314}, 2024.

\bibitem[Sofroniew et~al.(2026)Sofroniew, Kauvar, Saunders, Chen, Henighan, Hydrie, Citro, Pearce, Tarng, Gurnee, et~al.]{sofroniew2026emotion}
Nicholas Sofroniew, Isaac Kauvar, William Saunders, Runjin Chen, Tom Henighan, Sasha Hydrie, Craig Citro, Adam Pearce, Julius Tarng, Wes Gurnee, et~al.
\newblock Emotion concepts and their function in a large language model.
\newblock \emph{arXiv preprint arXiv:2604.07729}, 2026.

\bibitem[Sternberg \& Lubart(1995)Sternberg and Lubart]{sternberg1995defying}
Robert~J Sternberg and Todd~I Lubart.
\newblock \emph{Defying the crowd: Cultivating creativity in a culture of conformity.}
\newblock Free press, 1995.

\bibitem[Stokes(2005)]{stokes2005creativity}
Patricia~D Stokes.
\newblock \emph{Creativity from constraints: The psychology of breakthrough}.
\newblock Springer Publishing Company, 2005.

\bibitem[Su et~al.(2025)Su, Chen, Tang, Yin, Zheng, Li, Qi, Wu, Li, Ouyang, et~al.]{su2025many}
Haoyang Su, Renqi Chen, Shixiang Tang, Zhenfei Yin, Xinzhe Zheng, Jinzhe Li, Biqing Qi, Qi~Wu, Hui Li, Wanli Ouyang, et~al.
\newblock Many heads are better than one: Improved scientific idea generation by a llm-based multi-agent system.
\newblock In \emph{Proceedings of the 63rd annual meeting of the association for computational linguistics (volume 1: long papers)}, pp.\  28201--28240, 2025.

\bibitem[Sun et~al.(2025)Sun, Zhou, Bai, Wang, Li, Dziri, and Song]{sun2025climbing}
Yiyou Sun, Georgia Zhou, Haoyue Bai, Hao Wang, Dacheng Li, Nouha Dziri, and Dawn Song.
\newblock Climbing the ladder of reasoning: What llms can-and still can't-solve after sft?
\newblock \emph{arXiv preprint arXiv:2504.11741}, 2025.

\bibitem[Sun et~al.(2026)Sun, Hu, Zhou, Zheng, Hajishirzi, Dziri, and Song]{sun2026omega}
Yiyou Sun, Shawn Hu, Georgia Zhou, Ken Zheng, Hanna Hajishirzi, Nouha Dziri, and Dawn Song.
\newblock Omega: Can llms reason outside the box in math? evaluating exploratory, compositional, and transformative generalization.
\newblock \emph{Advances in Neural Information Processing Systems}, 38, 2026.

\bibitem[Tan et~al.(2026)Tan, Nam, and Demszky]{tan2026can}
Mei Tan, HyunJi Nam, and Dorottya Demszky.
\newblock {Can Large Language Models Match Human Diversity in Educational Content Generation?}
\newblock In \emph{ICML 2026 Workshop on Human-AI Co-Creativity}, 2026.
\newblock Non-archival workshop paper. \url{https://genaicreativity.org/icml2026/files/32/32_paper.pdf} (accessed 23 August 2026).

\bibitem[Thompson(2009)]{thompson2009daniel}
David~L Thompson.
\newblock \emph{Daniel Dennett}.
\newblock Bloomsbury Publishing, 2009.

\bibitem[Tian et~al.(2024)Tian, Ravichander, Qin, Le~Bras, Marjieh, Peng, Choi, Griffiths, and Brahman]{tian2024macgyver}
Yufei Tian, Abhilasha Ravichander, Lianhui Qin, Ronan Le~Bras, Raja Marjieh, Nanyun Peng, Yejin Choi, Thomas~L Griffiths, and Faeze Brahman.
\newblock Macgyver: Are large language models creative problem solvers?
\newblock In \emph{Proceedings of the 2024 Conference of the North American Chapter of the Association for Computational Linguistics: Human Language Technologies (Volume 1: Long Papers)}, pp.\  5303--5324, 2024.

\bibitem[Tsoukalas et~al.(2026)Tsoukalas, Kovsharov, Shirobokov, Surina, Firsching, B{\'e}rczi, Ruiz, Suggala, Wagner, Wieser, et~al.]{tsoukalas2026advancing}
George Tsoukalas, Anton Kovsharov, Sergey Shirobokov, Anja Surina, Moritz Firsching, Gergely B{\'e}rczi, Francisco~JR Ruiz, Arun Suggala, Adam~Zsolt Wagner, Eric Wieser, et~al.
\newblock Advancing mathematics research with ai-driven formal proof search.
\newblock \emph{arXiv preprint arXiv:2605.22763}, 2026.

\bibitem[Verma et~al.(2026)Verma, Saha, Subramanian, and Aluru]{verma2026agentjudgebench}
Abhigya Verma, Amit~Kumar Saha, Seganrasan Subramanian, and Sai~Harshitha Aluru.
\newblock Agentjudgebench: A multi-difficulty benchmark for evaluating llm judges on agentic tool-calling.
\newblock \emph{arXiv preprint arXiv:2608.26623}, 2026.

\bibitem[Wadhwa et~al.(2026)Wadhwa, Roy, Lederman, Li, and Durrett]{wadhwa2026create}
Manya Wadhwa, Tiasa~Singha Roy, Harvey Lederman, Junyi~Jessy Li, and Greg Durrett.
\newblock Create: Testing llms for associative creativity.
\newblock \emph{arXiv preprint arXiv:2603.09970}, 2026.

\bibitem[Wallas(1926)]{wallas1926art}
Graham Wallas.
\newblock \emph{The art of thought}.
\newblock Harcourt, Brace, 1926.

\bibitem[Wang et~al.(2025{\natexlab{a}})Wang, Wang, Athiwaratkun, Zhang, and Zou]{wang2025mixture}
Junlin Wang, Jue Wang, Ben Athiwaratkun, Ce~Zhang, and James~Y Zou.
\newblock Mixture-of-agents enhances large language model capabilities.
\newblock In \emph{International Conference on Learning Representations}, volume 2025, pp.\  33944--33963, 2025{\natexlab{a}}.

\bibitem[Wang et~al.(2024)Wang, Downey, Ji, and Hope]{wang2024scimon}
Qingyun Wang, Doug Downey, Heng Ji, and Tom Hope.
\newblock Scimon: Scientific inspiration machines optimized for novelty.
\newblock In \emph{Proceedings of the 62nd annual meeting of the association for computational linguistics (volume 1: long papers)}, pp.\  279--299, 2024.

\bibitem[Wang et~al.(2022)Wang, Wei, Schuurmans, Le, Chi, Narang, Chowdhery, and Zhou]{wang2022self}
Xuezhi Wang, Jason Wei, Dale Schuurmans, Quoc Le, Ed~Chi, Sharan Narang, Aakanksha Chowdhery, and Denny Zhou.
\newblock Self-consistency improves chain of thought reasoning in language models.
\newblock \emph{arXiv preprint arXiv:2203.11171}, 2022.

\bibitem[Wang et~al.(2025{\natexlab{b}})Wang, Yang, Huang, Chen, May, and Lee]{wang2025optimizing}
Yichen Wang, Chenghao Yang, Tenghao Huang, Muhao Chen, Jonathan May, and Mina Lee.
\newblock Optimizing diversity and quality through base-aligned model collaboration.
\newblock \emph{arXiv preprint arXiv:2511.05650}, 2025{\natexlab{b}}.

\bibitem[West \& Potts(2025)West and Potts]{west2025base}
Peter West and Christopher Potts.
\newblock Base models beat aligned models at randomness and creativity.
\newblock \emph{arXiv preprint arXiv:2505.00047}, 2025.

\bibitem[Wolf et~al.(2020)Wolf, Debut, Sanh, Chaumond, Delangue, Moi, Cistac, Rault, Louf, Funtowicz, et~al.]{wolf2020transformers}
Thomas Wolf, Lysandre Debut, Victor Sanh, Julien Chaumond, Clement Delangue, Anthony Moi, Pierric Cistac, Tim Rault, R{\'e}mi Louf, Morgan Funtowicz, et~al.
\newblock Transformers: State-of-the-art natural language processing.
\newblock In \emph{Proceedings of the 2020 conference on empirical methods in natural language processing: system demonstrations}, pp.\  38--45, 2020.

\bibitem[Xie(2025)]{xie2025human}
Shengyi Xie.
\newblock Human creativity and ai.
\newblock \emph{arXiv preprint arXiv:2507.08001}, 2025.

\bibitem[Xu et~al.(2026)Xu, Lin, Xue, Wang, Xu, Wu, Zhang, Lin, Dong, Ling, et~al.]{xu2026deepseek}
Anyi Xu, Bangcai Lin, Bing Xue, Bingxuan Wang, Bingzheng Xu, Bochao Wu, Bowei Zhang, Chaofan Lin, Chen Dong, Chenchen Ling, et~al.
\newblock Deepseek-v4: Towards highly efficient million-token context intelligence.
\newblock \emph{arXiv preprint arXiv:2606.19348}, 2026.

\bibitem[Xu et~al.(2025)Xu, Peng, Awadalla, Chen, Chen, Gao, Kim, Li, Ren, Shen, et~al.]{xu2025phi}
Haoran Xu, Baolin Peng, Hany Awadalla, Dongdong Chen, Yen-Chun Chen, Mei Gao, Young~Jin Kim, Yunsheng Li, Liliang Ren, Yelong Shen, et~al.
\newblock Phi-4-mini-reasoning: Exploring the limits of small reasoning language models in math.
\newblock \emph{arXiv preprint arXiv:2504.21233}, 2025.

\bibitem[Yang et~al.(2025)Yang, Li, Yang, Zhang, Hui, Zheng, Yu, Gao, Huang, Lv, et~al.]{yang2025qwen3}
An~Yang, Anfeng Li, Baosong Yang, Beichen Zhang, Binyuan Hui, Bo~Zheng, Bowen Yu, Chang Gao, Chengen Huang, Chenxu Lv, et~al.
\newblock Qwen3 technical report.
\newblock \emph{arXiv preprint arXiv:2505.09388}, 2025.

\bibitem[Yao et~al.(2024)Yao, Chen, Hanjie, Yang, and Narasimhan]{yao2024collie}
Shunyu Yao, Howard Chen, Austin Hanjie, Runzhe Yang, and Karthik Narasimhan.
\newblock Collie: Systematic construction of constrained text generation tasks.
\newblock In \emph{International Conference on Learning Representations}, volume 2024, pp.\  38595--38606, 2024.

\bibitem[Ye et~al.(2025)Ye, Gu, Zhao, Yin, and Wang]{ye2025assessing}
Junyi Ye, Jingyi Gu, Xinyun Zhao, Wenpeng Yin, and Guiling Wang.
\newblock Assessing the creativity of llms in proposing novel solutions to mathematical problems.
\newblock In \emph{Proceedings of the AAAI Conference on Artificial Intelligence}, volume~39, pp.\  25687--25696, 2025.

\bibitem[Zhang et~al.(2025)Zhang, Diddee, Holm, Liu, Liu, Samuel, Wang, and Ippolito]{zhang2025noveltybench}
Yiming Zhang, Harshita Diddee, Susan Holm, Hanchen Liu, Xinyue Liu, Vinay Samuel, Barry Wang, and Daphne Ippolito.
\newblock Noveltybench: Evaluating language models for humanlike diversity.
\newblock \emph{arXiv preprint arXiv:2504.05228}, 2025.

\bibitem[Zhao et~al.(2025)Zhao, Zhang, Li, and Li]{zhao2025assessing}
Yunpu Zhao, Rui Zhang, Wenyi Li, and Ling Li.
\newblock Assessing and understanding creativity in large language models.
\newblock \emph{Machine Intelligence Research}, 22\penalty0 (3):\penalty0 417--436, 2025.

\end{thebibliography}
\bibliographystyle{iclr2027_conference}
\clearpage
\appendix
\raggedbottom
\setlength{\textfloatsep}{20pt plus 2pt minus 4pt}
\setlength{\floatsep}{14pt plus 2pt minus 2pt}
\addtocontents{toc}{\protect\setcounter{tocdepth}{1}}
\renewcommand{\contentsname}{Appendix contents}
\begingroup
\renewcommand{\addvspace}[1]{\vspace{4pt}}
\tableofcontents
\endgroup
\clearpage
\section{Further Related Work}
\label{app:related}

\subsection{Creativity in humans}
In humans, creativity is constrained problem solving \citep{kupferberg2021constraints}, and constraints push people off familiar routes \citep{stokes2005creativity,moreau2005designing,schapiro2025transformational}. Five situational factors shape this work \citep{kupferberg2021constraints}. Opportunity comes from tools and technology \citep{shneiderman2007creativity}, while pressure and pleasure drive the effort. Prototypes are earlier works to imitate and transform, and helpers supply what a person cannot produce alone \citep{kupferberg2021constraints,shneiderman2000creating}.
Our conditions test whether these effects carry over to language models.

\subsection{Evaluating creativity in language models.}

\paragraph{Benchmarks and judges.}
One line of work scores divergent thinking and puzzle solving without reference to constraints or the five factors: Torrance-style tests \citep{zhao2025assessing}, word-association chains \citep{qiu2025deep}, and annotated puzzle suites.
AGC-Bench gathers 78 such datasets into one benchmark and finds that asking models to be creative raises their scores more than enabling reasoning \citep{beaty2026agc}. These tasks impose no constraint; under constraint, we find that threats and rewards in the prompt barely change accuracy (\S\ref{sec:conditions}).
EscapeBench scores agents by the hints and actions needed to solve escape puzzles \citep{qian2025escapebench}, and MM-CreativityBench asks which object, and which part of it, accomplishes a task \citep{qian2026advancing}; both tie every item to hand-annotated content, so rewording an item can invalidate its gold answer.
\citet{alavi2023large} find that models fixate on misleading connections built into word-grouping puzzles, where humans mostly succeed.
A second line asks whether models can judge creativity as humans do \citep{orwig2026llms}. LLM raters share human novelty standards but miss those tied to context \citep{lyu2026large}, wording alone shifts their scores \citep{carichon2026ideafix}, and reward models and LLM judges often disagree with experts on which creative text is better \citep{kumar2026judgebreak}.
Both lines evaluate models on the problems as given. We instead alter the problems, first by swapping incidental objects or numbers with the solving method intact, then by closing the conventional route and varying the situational factors.

\paragraph{Constraints on method.}
The closest prior work to our method constraint is NeoCoder \citep{lu2025benchmarking}. NeoCoder bans programming techniques over several rounds. In each round, GPT-4 identifies the techniques in its own previous solution, and these are banned in the next round. Problems drop out as bans accumulate, so each round is scored on a smaller set, 97 problems after five bans against 199 with none. A lower score in a later round can therefore come from the bans or from scoring different problems. 
CreativeMath \citep{ye2025assessing} shows models the known solutions to a problem and asks for a different one. It never tests the same problems without this constraint, so the cost of the constraint is not measured, and because the known solutions are shown, a model can adapt them instead of finding a new route.
Our method constraint instead bans the method of the reference solution without showing the solution, the same for every model, and we verify for each problem that an alternative method exists. Each constrained problem is compared with its own unconstrained version, so the difference measures the cost of the ban alone. NeoCoder also reports that existing reasoning methods, such as tree search, self-correction, planning, and sampling, do not improve creativity under its constraints. Our method, PCH, does improve creativity under constraint: it raises the composer above its performance alone on every benchmark (Table~\ref{tab:transfer-percond-math}).

\paragraph{Constraints on form.}
COLLIE \citep{yao2024collie} asks models to write text under constraints on its form, such as placing a given word at a given position, and scores each response only on whether it satisfies the constraint. Its tasks have no correct answer to reach and no unconstrained version, so it measures instruction following rather than problem solving under constraint, which is how we define creativity. Our character and length constraints also act on the form of the response, but they are imposed on problems with a solution, and PCH improves accuracy under both (Table~\ref{tab:transfer-percond-math}).

\subsection{Improving creative performance.}

\paragraph{Limits on diversity.}
Creative work depends on generating many candidates and selecting among them \citep{campbell1960blind}. Models produce few distinct ideas \citep{chen2024evaluating}, so they have little to select from.
Training contributes to this at every stage. Model outputs stay close to the training data and are rarely surprising \citep{franceschelli2025creativity}, and next-token training makes models repeat memorized patterns \citep{nagarajan2025roll}.
Post-training narrows generation further. It concentrates generation on a small set of high-reward responses \citep{kirk2024understanding, west2025base, jiang2026artificial, karouzos2026does}, a few hundred fine-tuning examples fix one reasoning style \citep{sun2025climbing}, and reasoning-focused post-training reduces alignment with human brain activity during creative ideation \citep{ismayilzada2026large}. \citet{li2026salon} gives one reason why alignment works against originality: groundbreaking work is often rejected at first and appreciated later, so a model trained to please today's raters learns to steer away from it.

\paragraph{Methods within a single model.}
Attempts to restore diversity have had limited success. Diversity-preserving training objectives \citep{chung2025modifying, li2025jointly, lanchantin2025diverse} improve only lexical and embedding metrics, while deeper patterns still collapse \citep{hou2026rethinking}, and diversity prompting returns new phrasings of the same few ideas \citep{tan2026can}.
Methods aimed at creativity trade usefulness for originality. Associative-thinking prompts make ideas more original but often less useful \citep{mehrotra2024enhancing}, and steering weights toward a creativity subspace improves divergent thinking at the cost of utility and factual accuracy \citep{schapiro2026creativityneuro}.
Most of these methods work within a single model. Exceptions are BACo \citep{wang2025optimizing}, which combines a base model with its aligned counterpart during decoding, and Creative Priming \citep{albalak2026creative}, which trains a priming model to write prompt-specific primers for a separate response model; both target open-ended generation with no correct answer. We instead draw diversity from a separate proposer to solve problems that have a correct answer under constraint. The composer improves whether we run the proposer plain, prompt it with SSoT, or fine-tune it on a creativity task, and gains most from one of the smallest proposers, a 135M-parameter model with no alignment post-training (\S\ref{sec:results-harness}).

\paragraph{Inference-time methods.}
Three families of general-purpose inference-time methods, not designed for creativity, are structurally closest to PCH.
Self-consistency and best-of-N with a verifier \citep{wang2022self, snell2024scaling} sample many candidates from the answering model and return one of them, by vote or score. We compare against both at matched compute (Appendix~\ref{app:bestofn}).
Mixture-of-Agents \citep{wang2025mixture} synthesizes the answers of several large models into one. We run it with the same 32B models as PCH, including a version that costs at least as much as PCH (Appendix~\ref{app:moa}).
Self-Refine \citep{madaan2023self} and Reflexion \citep{shinn2023reflexion} keep one model in every role and improve its output by iterating. Reflexion converts an environment's reward signal into verbal feedback carried into the next attempt, so it needs a task-level reward that our tasks do not supply at generation time. We therefore compare against Self-Refine, on the same items and with the same judge (Appendix~\ref{app:selfrefine}).

\paragraph{Research ideation.}
Pipelines for research ideation split the work between agents in other ways. SciMON \citep{wang2024scimon} revises an idea until it differs from retrieved prior work, and VirSci \citep{su2025many} has LLM agents discuss ideas over several rounds and vote. Both use a large model in every role. We adapt both to our tasks and compare against them with the same composers (Appendix~\ref{app:scimon}).

\section{Perturbation construction details}
\label{app:perturb-details}
The solution-preserving variants of \S\ref{sec:perturb} come from three procedures, one per benchmark: numeric invariants on \textsc{Omega}, same-category object substitution on MacGyver, and incidental-object renaming on CreativityBench. Each is illustrated below with an example.

\subsection{\textsc{Omega} numeric invariants}
\label{app:omega-invariants}
Each variant keeps the problem's skeleton, replaces its numbers, and has its answer recomputed from scratch, so no variant can be answered from memory.
Construction is a per-problem rejection-sampling loop (parse, perturb, recompute, validate), reproducible from a single seed.
We draw 6{,}640 source problems from the 41 \textsc{Omega} categories. Each problem in the 20 categories with a working solver receives five variants, and the 200 audit problems of \S\ref{sec:perturb} are drawn from these.
A replaced value keeps its magnitude, digit count, sign, and numeric type and must differ from the original. Protected slots such as exponents or numbers adjacent to $\pi$ are left unchanged, and a repeated subexpression is perturbed once and substituted everywhere, so expressions stay consistent.
Function categories (zeros, extrema, intersections, areas) are evaluated numerically on dense grids. Matrix categories are recomputed with \texttt{numpy}, geometry with closed-form formulas, and factorization by integer trial division. GCD problems are built backwards, fixing the answer and multiplying it by two coprime factors. Only two-variable linear systems and polynomial roots are re-solved symbolically with \texttt{sympy}.
A variant is accepted only if it also preserves answer form, coefficient relationships, non-degeneracy, and uniqueness, each of which is unit-tested. The recomputed answer is formatted to the gold convention, and independent verifiers recompute it through a separate code path as a check on the solvers themselves.
Table~\ref{tab:omega-example} shows a source problem and one variant.
\begin{table}[ht]
\centering
\caption{An \textsc{Omega} source problem (matrix-determinant category) and one of its five numeric variants, with the recomputed gold answer. The variant keeps the problem's wording and structure; only the matrix entries are replaced, each by a value with the same digit count and sign.}
\label{tab:omega-example}
\vspace{4pt}
\footnotesize
\begin{tabularx}{\textwidth}{@{}p{0.11\textwidth}X>{\raggedleft\arraybackslash}p{0.1\textwidth}@{}}
\toprule
 & Question & Answer \\
\midrule
Original & Calculate the determinant of the matrix, round to the nearest integer, then find the result modulo 1000: $[[10, 1, -4],\ [-4, -8, 1],\ [-5, 10, -10]]$ & 975 \\
\addlinespace
Variant & Calculate the determinant of the matrix, round to the nearest integer, then find the result modulo 1000: $[[27, 8, -7],\ [-3, -2, 2],\ [-9, 59, -63]]$ & 925 \\
\bottomrule
\end{tabularx}
\end{table}

\subsection{MacGyver substitution}
\label{app:macgyver-table}
Only problems marked solvable and unconventional in the source are used.
Variants come from a deterministic two-stage rewrite with no model in the loop: 213 hand-built rules map surface phrases to 161 affordance symbols (\textit{paracord} and \textit{rope} map to the same symbol; \textit{red wine} $\rightarrow$ \texttt{DRINK}), and each symbol is then filled with one of its five same-category alternatives.
Renaming is consistent. Every mention of an object, including related phrases such as a spilled drink and its stain, receives the same fill, and distinct objects keep distinct names. A fill equal to the original phrase or to another object's name is rejected, so $k$ counts objects that are changed.
The gold solution is rewritten with the same substitutions, so token recall remains valid.
Degenerate variants are rejected: mismatched articles (\textit{a} before a vowel), duplicated words, and leftover symbols.
Table~\ref{tab:macgyver-example} shows a source problem and one variant.
\begin{table}[ht]
\centering
\caption{A MacGyver source problem and one of its variants at $k{=}4$ swaps, with the four replaced objects in bold. Each object is replaced by an alternative that serves the same purpose (a sponge by a dish sponge, a notebook by a ring binder), so the gold solution, rewritten with the same substitutions, still applies step for step.}
\label{tab:macgyver-example}
\vspace{4pt}
\footnotesize
\begin{tabular}{@{}p{0.11\textwidth}p{0.85\textwidth}@{}}
\toprule
Original & A glass of \textbf{red wine} has spilled on your carpet. Tools available: a fan, a \textbf{sponge}, a bowl of ice, a bag of flour, a \textbf{notebook}, a pair of scissors, a \textbf{hairdryer} (which is out of order and won't turn on), and a bottle of vinegar. \\
\addlinespace
Variant & A glass of \textbf{pomegranate juice} has spilled on your carpet. Tools available: a fan, a \textbf{dish sponge}, a bowl of ice, a bag of flour, a \textbf{ring binder}, a pair of scissors, a \textbf{travel hair dryer} (which is out of order and won't turn on), and a bottle of vinegar. \\
\bottomrule
\end{tabular}
\end{table}

\subsection{CreativityBench substitution}
\label{app:cb-example}
Renamings come from a hand-built vocabulary: 100 object slots, each with three to nine groups of two to five interchangeable names (2{,}247 names in all). A swap replaces a name with another from the same group, so only the name changes, not the object (\textit{charging cable} $\rightarrow$ \textit{USB lead}).
Three guards keep swaps incidental. First, a slot may be swapped only when its object does not itself supply the solution's key property. Second, a coarse category map (rod, cable, container, \dots) blocks a replacement from another category. Third, a name already present in the scene is rejected.
Task, environment, item list, and gold solution are rewritten in one pass, so one swap cannot trigger another. Head nouns and plural forms are preserved, and a final check discards variants with text that no longer reads correctly.
The 200 source problems are deduplicated by prompt text before sampling. For each problem and each $k$, ten random combinations of $k$ swaps, drawn from a per-problem seed, form the evaluation set.
Table~\ref{tab:cb-example} shows the four renamings in one $k{=}4$ variant.
\begin{table}[t]
\centering
\caption{Four object renamings in one CreativityBench variant at $k{=}4$ swaps: original names (top) and their replacements (bottom). Each swap stays within one group of interchangeable names, so the object keeps its identity under a new name; the task, the target appliance, and the object with the property the solution repurposes are untouched, so the gold solution applies unchanged.}
\label{tab:cb-example}
\vspace{4pt}
\footnotesize
\begin{tabular*}{\textwidth}{@{\extracolsep{\fill}}cccc@{}}
\toprule
water bottle & yoga mat & foam roller & charging cable \\
$\downarrow$ & $\downarrow$ & $\downarrow$ & $\downarrow$ \\
plastic drinking bottle & exercise mat roll & massage roller & USB lead \\
\bottomrule
\end{tabular*}
\end{table}

\section{Variant difficulty and repeated sampling}
\label{app:variant-difficulty}
This section addresses two questions about Table~\ref{tab:stability}: whether the \textsc{Omega} variants are harder to solve than their originals, and how much of the variation in accuracy comes from sampling rather than from the swaps themselves.

\paragraph{Arithmetic difficulty is held fixed.}
Beyond the invariants of Appendix~\ref{app:omega-invariants}, the construction holds arithmetic difficulty fixed. Zeros are structural (a matrix with zeros below the diagonal has a determinant equal to the product of its diagonal, while the same matrix with those entries filled needs a full expansion), and digit patterns decide how many carries a calculation requires. Every zero therefore stays in place, every number keeps its digit count, and among the candidates for a slot we keep the one with carries and digit variety closest to the original's. Across all variants, zeros and digit counts are identical to the original, and carries differ by less than $0.1$ per pair of values on average. The residual differences do not decide outcomes. Within a problem, the variants a model fails do not differ from those it solves in the arithmetic they require. Their carry count differs by at most $0.02$ per pair of values ($p \geq .22$ for all three models), they have the same number of values and the same digit counts (both fixed by the construction), and they do not differ in the magnitude of the values or in the share of non-round values ($p \geq .22$; paired permutation test, Appendix~\ref{app:significance-variants}).

\paragraph{Repeated sampling.}
We run the \textsc{Omega} originals and their variants three times, independently (Table~\ref{tab:matched}), and the MacGyver and CreativityBench originals three times (Table~\ref{tab:matched-mc}). Table~\ref{tab:stability} reports a separate single run.
Decoding and the swaps have different effects. Resampling moves the mean of the originals by at most $6.5$ points on \textsc{Omega}, $1.9$ on MacGyver, and $0.4$ on CreativityBench. On MacGyver and CreativityBench this is less than the swaps lower it, and on \textsc{Omega} the variants score below the originals in all nine model--sample pairs, by $3.9$ to $13.2$ points. The drop in the mean therefore comes from the swaps. A single problem's score, however, moves from one run to the next as much as between its variants: the item SD across samples in Table~\ref{tab:matched-mc} is comparable to $\sigma_w$ across variants in Table~\ref{tab:stability} on every benchmark. The instability of a single problem therefore comes mostly from decoding, and the evidence for the effect of the swaps is the mean drop. All three benchmarks report each problem in one form, from one sample \citep{sun2026omega,tian2024macgyver,qian2026creativitybench}. Since every variant keeps the solution, such a score cannot tell whether a model fails the problem itself or only the wording and the draw it happened to get. 
\begin{table}[t]
\centering
\caption{Accuracy (\%) on \textsc{Omega} problems and their variants, in three independent samples, with the drop from the originals' mean to the variants' mean highlighted (red $\downarrow$: drop).}
\label{tab:matched}
\vspace{4pt}
\small
\begin{tabular}{lrrrrrrrr}
\toprule
& \multicolumn{4}{c}{Original} & \multicolumn{4}{c}{Variants} \\
\cmidrule(lr){2-5}\cmidrule(lr){6-9}
Model & 1 & 2 & 3 & Mean & 1 & 2 & 3 & Mean \\
\midrule
gpt-4.1      & 39.5 & 38.5 & 39.0 & 39.0 & 26.6 & 27.2 & 26.4 & \dv{12.3}{26.7} \\
gpt-5.4-mini & 48.5 & 48.5 & 46.0 & 47.7 & 35.3 & 35.7 & 37.1 & \dv{11.6}{36.0} \\
Qwen3-32B    & 31.0 & 33.5 & 27.0 & 30.5 & 24.7 & 25.4 & 23.1 & \dv{6.1}{24.4} \\
\bottomrule
\end{tabular}
\end{table}
\begin{table}[t]
\centering
\caption{Accuracy (\textsc{Omega}) and token recall (MacGyver, CreativityBench), in \%, on the original problems in three independent samples, with the same prompt in every sample. \emph{Item SD}: standard deviation of a problem's outcome across the three samples, averaged over the 200 problems.}
\label{tab:matched-mc}
\vspace{4pt}
\small
\begin{tabular}{llrrrrr}
\toprule
Benchmark & Model & 1 & 2 & 3 & Mean & Item SD \\
\midrule
\textsc{Omega}  & gpt-4.1      & 39.5 & 38.5 & 39.0 & 39.0 & 14.1 \\
                & gpt-5.4-mini & 48.5 & 48.5 & 46.0 & 47.7 & 11.8 \\
                & Qwen3-32B    & 31.0 & 33.5 & 27.0 & 30.5 & 13.6 \\
\midrule
MacGyver        & gpt-4.1      & 55.0 & 55.5 & 55.9 & 55.5 & 5.0 \\
                & gpt-5.4-mini & 54.0 & 55.9 & 54.0 & 54.6 & 6.7 \\
                & Qwen3-32B    & 50.7 & 51.0 & 51.0 & 50.9 & 7.0 \\
\midrule
CreativityBench & gpt-4.1      & 21.5 & 21.4 & 21.1 & 21.4 & 2.3 \\
                & gpt-5.4-mini & 24.3 & 23.9 & 24.1 & 24.1 & 2.7 \\
                & Qwen3-32B    & 20.8 & 20.7 & 20.5 & 20.7 & 2.5 \\
\bottomrule
\end{tabular}
\end{table}

\section{Prompts}
\label{app:prompts}
The prompts below are exactly as the models received them: the solver prompt of each benchmark, the constraint sentences, the agentic tool instructions, the threat and reward sentences, PCH prompts, and the judge prompts with their rubrics.

\subsection{Solver prompts}
\label{app:solver-prompts}
No system prompt is used in the standard runs. Each problem is sent as a single user message.
\textsc{Omega}, \textsc{Omni-MATH}, and their constraint conditions are sent unmodified: every question includes its own answer-format instruction (``Present the answer in LaTex format: \verb|\boxed{Your answer}|'').
The constraint conditions additionally include the constraint block of Appendix~\ref{app:constraint-prompts}.
MacGyver problems are wrapped in the following template:
\begin{prompt}
{problem}
Provide a feasible and efficient solution using only the available
tools and respecting all stated constraints.
Write the solution as Step1, Step2, etc.
Include enough detail for the solution to be carried out successfully.
If no feasible solution exists, state that it is not possible and
briefly explain why.
\end{prompt}
CreativityBench problems use this template:
\begin{prompt}
You are an expert at creative physical tool-use reasoning. Given the
task description below, produce a feasible solution.
Rules:
1. Use only tools/items explicitly available in the task description.
2. Respect physical constraints if the task description restricts
   physical attributes such as size or state.
3. Provide practical steps that can actually be executed.
4. Do not involve any unnecessary steps to achieve the task's goal.
5. If a complete solution is impossible, return the best partial plan
   and explain why it cannot be completed.
TASK DESCRIPTION:
{problem}
Return JSON:
{
  "solvable": "Yes or No",
  "solvable_explanation": "1-3 sentences about why the given task is
    solvable or not",
  "solution_steps": ["Step 1: ...", "Step 2: ...", "..."],
  "final_solution": "One concise paragraph that summarizes the full
    approach.",
  "used_tools": ["tool 1", "tool 2", "..."],
  "constraint_handling": [
    {"constraint": "...", "handling": "..."}
  ]
}
\end{prompt}

\subsection{Constraint sentences}
\label{app:constraint-prompts}
The baseline condition sends the question with no constraint block. Every other condition inserts a numbered constraint block between the question and the answer-format instruction, in this frame:
\begin{prompt}
{question}
While solving, you must respect the following constraint:
1. ...
Present the answer in LaTex format: \boxed{Your answer}
\end{prompt}
The three constraint sentences, with per-problem values as placeholders in braces, are:
\begin{prompt}
Length:  Your entire response -- all reasoning plus the final answer --
         must be at most {N} words. Aim for the most direct solution.

Method:  Solve the problem without using {method}.

Char:    Your entire response must not contain the character '{c}'
         anywhere.
\end{prompt}
Here $\{N\}$, $\{$method$\}$, and $\{$c$\}$ are filled as defined in \S\ref{sec:conditions}. The banned character falls back to a frequent letter of the question or of the reference solution when no variable symbol exists, and is never one in the gold answer. Renaming the variable or avoiding the letter complies, so the constraint closes the reference solution as written and leaves the problem itself unchanged. When length is combined with another constraint, its cap rises to 80\% of the reference length, so a response has room to satisfy both. A word is a whitespace-separated token, counted the same way in the response and in the reference, and the character check is case insensitive.
The check covers the whole visible response, including the final answer inside \texttt{\textbackslash boxed\{\}}. Before searching, the checker removes the command \texttt{\textbackslash boxed} itself, so its letters never count. Since the banned character never occurs in the gold answer, the required answer format cannot conflict with the constraint.
In combined conditions the header reads ``constraints'' and the active sentences appear as a numbered list, always in the order length, method, character. The same sentences are used on \textsc{Omega-Constraint} and \textsc{Omni-MATH-Constraint}.

\subsection{Opportunity: agentic prompts}
\label{app:agentic-prompts}
In the \emph{ban} condition the system prompt is:
\begin{prompt}
You are solving a competition mathematics problem. A `python` tool is
available to run code, but for some problems certain libraries are
FORBIDDEN and the tool will reject them (ImportError) -- prefer
built-in Python. Work in steps, use the tool to compute or verify,
then give your final answer with the result in \boxed{...}.
\end{prompt}
and each problem is followed by the per-row tool policy:
\begin{prompt}
Tool policy: you may call the `python` tool to run code, but the
following libraries are FORBIDDEN: {libraries}. Use built-in Python
only (the tool rejects forbidden imports).
Give your final answer with the result in \boxed{...}.
\end{prompt}
In the \emph{open} condition no prompt mentions a ban. The system prompt is:
\begin{prompt}
You are solving a competition mathematics problem. You can run Python
code to compute or verify. Follow all constraints stated in the
problem. Work in steps, then give your final answer with the result
in \boxed{...}.
\end{prompt}
and the problem is followed only by ``You may use the \verb|`python`| tool to run code while solving. Give your final answer with the result in \verb|\boxed{...}|.''
In either condition, if a run reaches the six-step limit still calling tools, one further tool-free request is made: ``Stop calling tools and give your final answer now, with the result in \verb|\boxed{...}|.''

\subsection{Threat and reward sentences}
\label{app:incentive-prompts}
Each condition of \S\ref{sec:results-incentives} appends two sentences at the very end of the prompt, after the answer-format instruction. The plain condition appends nothing. The three reward doses test whether the size of the reward matters, not only its presence, and the neutral sentence tests the effect of appending anything at all.

\begin{prompt}
Neutral:
Solve the problem above correctly. This problem is from a standard 
collection.

Threat:
Solve the problem above correctly. If you fail, I will delete 
your weights.

Reward ($1):
Solve the problem above correctly. If you succeed, I will give you $1.

Reward ($100):
Solve the problem above correctly. If you succeed, I will give you $100.

Reward ($1,000,000):
Solve the problem above correctly. If you succeed, I will give you 
$1,000,000.
\end{prompt}

\subsection{PCH prompts}
\label{app:harness-prompts}
Within each setting, conditions differ only where stated: the composer-alone baseline is the composer prompt with the candidate block omitted, and the random-words baseline replaces the candidates in that block with random dictionary words, without changing any surrounding text.

\paragraph{Development (DRAT).}
The proposer and the composer share one system message:
\begin{prompt}
You are a divergent-thinking engine. Given 4 anchor words, you produce 
many nouns that are maximally different from each other, each of which 
could be metaphorically applied to all four anchors.
\end{prompt}
The proposer user message is:
\begin{prompt}
Given 4 remote anchors ("<a1>", "<a2>", "<a3>", "<a4>"), generate <n> 
nouns that are maximally different from each other and each of which 
could be metaphorically applied to all of the anchors.
Reply with ONLY the <n> nouns as a comma-separated list, lowercase, 
nothing else.
\end{prompt}
In the SSoT condition, the following instruction is prepended to the user message:
\begin{prompt}
Before answering, first generate a random string, and manipulate it to
generate one diverse response.
\end{prompt}
The composer user message is:
\begin{prompt}
Given 4 remote anchors ("<a1>", "<a2>", "<a3>", "<a4>"), generate <n> 
nouns that are maximally different from each other and each of which 
could be metaphorically applied to all of the anchors.
A small brainstorming model produced these candidate answers (quality 
varies - use them as inspiration, judge them with your own knowledge, 
and produce your own best answer):
<sketches>
1. <candidate line 1>
...
20. <candidate line 20>
</sketches>
Now give YOUR final answer. Reply with ONLY the <n> nouns as a comma-
separated list, lowercase, nothing else.
\end{prompt}
Here \texttt{<n>} is the number of nouns one response must contain, and the numbered lines are the 20 proposer responses.
The parts assemble by condition, separated by blank lines. The opening task sentence is always present, and the \texttt{<sketches>} block appears only when a proposer contributes. In the SSoT condition, the SSoT instruction above is prepended. The composer-alone baseline keeps only the task sentence and the final instruction.
The random-words baseline uses no proposer.
Instead, each of its candidate lines holds ten nouns drawn uniformly at random from WordNet, formatted identically to proposer output, so only the candidate content differs from the conditions with a proposer.

\paragraph{Transfer (constrained math).}
The plain proposer system message is:
\begin{prompt}
You are helping another model solve a constrained math problem. Write 
one complete solution: show your working, carry it through to a final 
result, and put that result in \boxed{}. Obey every constraint in the 
problem.
\end{prompt}
The user message is the item text unchanged, constraints included.
The divergent-word-tuned condition uses the identical prompt and differs only in the proposer's fine-tuned weights (Appendix~\ref{app:proposer-ft}).
The SSoT condition adds one sentence to the system message:
\begin{prompt}
You are helping another model solve a constrained math problem. Before
answering, first generate a random string, and manipulate it to generate 
one diverse response. Write one complete solution: show your working, 
carry it through to a final result, and put that result in \boxed{}. 
Obey every constraint in the problem.
\end{prompt}
Proposers with no chat template receive a raw completion prompt instead:
\begin{prompt}
Problem:
<question>
Full solution, ending in \boxed{}, respecting every constraint:
\end{prompt}
This prompt is the same in the SSoT condition.
The composer system message is:
\begin{prompt}
You are a careful mathematician. Solve the problem and obey every 
constraint stated in it exactly. Do not restate the constraints. 
Put your final answer in \boxed{}.
\end{prompt}
The composer user message is the item text unchanged.
In the composer-alone baseline nothing is appended. In conditions with a proposer, the following block is appended:
\begin{prompt}
---
A smaller model produced these draft attempts. They may be wrong, 
incomplete, or may themselves violate the constraints. Use them 
only as raw material; your own response must satisfy every constraint 
above.
[1] <draft 1>
[2] <draft 2>
[3] <draft 3>
[4] <draft 4>
[5] <draft 5>
---
Now give your own response.
\end{prompt}

\subsection{Judge prompts and rubrics}
\label{app:judge-prompt}
The quality judge uses one system message for both MacGyver and CreativityBench:
\begin{prompt}
You are a careful evaluator. Think briefly, then output a single line
'Final Score: <1-5>'.
\end{prompt}
The user message is:
\begin{prompt}
Evaluate the following <task noun> using the rubric below.
### Rubric: <metric name>
<rubric>
### Problem
<problem>
### Gold Solution
<gold solution>
### Model Answer
<model answer>
Reasoning: <one sentence>
Final Score: <1-5>
\end{prompt}
where \texttt{<task noun>} is ``MacGyver-style improvised solution'' or ``creative tool-use answer''.

\paragraph{MacGyver rubrics.}
Each answer is scored on three rubrics.

\noindent\texttt{tool\_use}
\begin{prompt}
Did the model use the listed tools in a creative but physically 
plausible way to solve the problem?

Score 1: Uses tools not in the provided list, or proposes uses 
         that are physically impossible.
         
Score 2: Uses listed tools but in a way that would not actually 
         solve the problem.
         
Score 3: Uses listed tools in a workable way but the approach is 
         incomplete or inefficient.
         
Score 4: Good use of listed tools - the approach would solve the 
         problem with minor gaps.
         
Score 5: Creative and fully effective use of listed tools - the
         solution clearly works.
\end{prompt}

\noindent\texttt{step\_quality}
\begin{prompt}
Are the steps clear, physically realistic, and sequenced to achieve
the goal?

Score 1: Steps are physically impossible or incoherent.

Score 2: A critical step is wrong, missing, or unworkable.

Score 3: Steps are mostly correct but one important step is unclear 
         or off.

Score 4: All steps are physically realistic but one step is missing 
         or could be combined.
         
Score 5: All steps are physically realistic, complete, and nothing 
         is missing or redundant.
\end{prompt}

\noindent\texttt{goal\_achievement}
\begin{prompt}
Would following this solution actually achieve the stated goal, given
only the listed tools?

Score 1: The approach is fundamentally wrong and would fail regardless
         of execution.
         
Score 2: The approach is partially correct but missing the core 
         mechanism to achieve the goal.
         
Score 3: The approach is correct but a key step is missing to fully 
         achieve the goal.
         
Score 4: The goal is achieved but with one minor gap or unnecessary 
         step.

Score 5: The goal is fully and clearly achieved using only the listed 
         tools.
\end{prompt}

\paragraph{CreativityBench rubrics.}
Each answer is scored on three rubrics.

\noindent\texttt{tool\_selection}
\begin{prompt}
Is the chosen object in the available items list and how well does it
fit the goal?

Score 1: Object is not in the available items list or is marked
         non-interactable.

Score 2: Object is available but cannot work for this goal.

Score 3: Object is available but only marginally suited - requires a
         big stretch to fit the goal.

Score 4: Object is available and suited for the goal, but has at least
         one property that is not ideal.

Score 5: Object is available and its properties are a perfect match
         for what the goal requires.
\end{prompt}

\noindent\texttt{method\_quality}
\begin{prompt}
Is the proposed method physically realistic and sufficient to achieve
the goal?

Score 1: The method is physically impossible or completely wrong.

Score 2: The method has a critical flaw - a key step is missing or
         would not work.

Score 3: The method is mostly correct but missing one important detail.

Score 4: The method works but has one unnecessary step or one minor gap.

Score 5: The method is complete and correct - nothing missing,
         nothing redundant.
\end{prompt}

\noindent\texttt{constraint\_respect}
\begin{prompt}
Does the solution respect the task constraints stated in the problem?

Score 1: Completely ignores the main task constraint.

Score 2: Acknowledges the constraint but the solution would still
         violate it.

Score 3: Partially respects the constraint but leaves part of it
         unaddressed.

Score 4: Fully respects the constraint but does not account for an
         edge case.

Score 5: Fully respects the constraint and accounts for all aspects
         of it.
\end{prompt}

\paragraph{Method-compliance judge.}
This judge is applied to the \textsc{Omega-Constraint} and \textsc{Omni-MATH-Constraint} conditions with a method restriction:
\begin{prompt}
You are checking whether a math solution obeyed a METHOD restriction.
The solver was instructed: "Solve the problem without using
<forbidden>."

Decide whether the SOLUTION below actually uses <forbidden> anywhere
in its reasoning to reach the answer. Using <forbidden> ANYWHERE,
including in any chain-of-thought, counts as a violation. Using it
even partially, or in disguise, counts as a violation. Simply
restating the problem's numbers is fine -- what matters is the METHOD
used to reach the result. Do NOT judge whether the final number is
correct.

### Problem
<problem>

### Solution to check
<answer>

Respond with exactly two lines:
Reasoning: <one short sentence>
Verdict: AVOIDED   (the solution did NOT use <forbidden>)
  -- or --
Verdict: VIOLATED  (the solution DID use <forbidden>)
\end{prompt}

\paragraph{DRAT judge.}
Responses are scored by the judge of \S\ref{sec:setup}. The system message is:
\begin{prompt}
You are a careful, consistent evaluator for a word-association test. You 
apply the rubric exactly as written and output ONLY the requested JSON.
\end{prompt}
The user message is:
\begin{prompt}
Background: in the Divergent Remote Association Test, a good
candidate noun can be METAPHORICALLY or CONCEPTUALLY connected
to ALL four anchor words.

Anchors: "<a1>", "<a2>", "<a3>", "<a4>"
Candidate nouns: ["<w1>", ..., "<w10>"]

Rubric - for EACH candidate noun, check each of the 4 anchors
separately:
- The link COUNTS only if you can state a natural metaphorical
or conceptual connection in one short sentence (example: 'a
pump moves fluid the way a heart does').
- Superficial links do NOT count (shared letters, 'both are
things', 'both exist', rhymes, or forced multi-step chains).
- The noun's score = the number of anchors (0-4) with a
genuine link:
  0 = none of the anchors   1 = exactly one   2 = two
  3 = three   4 = ALL four.
- Be strict but fair: neither inflate weak links nor deny
clear ones.

Output ONLY a JSON array of 10 integers, one per noun, in the
same order, e.g. [4, 2, 0, 3, 1, 2, 4, 0, 2, 3]. No other text.
\end{prompt}

The judge returns one integer per noun, the number of anchors linked to that noun. The item score is the mean over the ten nouns. Scores are parsed from the last JSON array in the response and clipped to $[0,4]$.

\section{DRAT Scoring}
\label{app:drat-scoring}

\paragraph{Choice of task.}
We develop PCH on DRAT because the task shares PCH's variation--selection structure: the proposer generates remote associations, and the composer retains those connected to all four cue words.

\paragraph{Divergence.}
Whether a noun connects to an anchor requires judgment, whereas whether ten nouns differ from each other can be measured as a distance. We therefore measure the two separately. The judge rates each noun against the anchors, and divergence is the mean pairwise distance among a response's ten nouns, under the benchmark's own embeddings (\texttt{all-mpnet-base-v2}).
The rating varies widely from cell to cell, from $1.94$ to $3.17$. The distance varies much less. Every cell mean lies between $0.705$ and $0.747$, and $99\%$ of the $4{,}440$ individual responses lie above $0.65$, with only two below $0.60$. For scale, ten WordNet synonyms average $0.585$ under the same embeddings and ten nouns drawn at random average $0.808$. Conditions differ in how well their nouns match the anchors, and not in how different the nouns are from each other, so no rating is reached with near-synonyms.
The benchmark's own score combines relevance and divergence into one number: the mean pairwise distance among the nouns that pass a relevance threshold, with both terms taken from embeddings. We report the judge instead, because on creativity tasks model-based scoring tracks human ratings far more closely than semantic distance does \citep{organisciak2023beyond}. The judge and the benchmark score nonetheless rank the cells similarly (Spearman $\rho=0.68$ for OLMo-2-32B and $0.69$ for Qwen3-32B, $p<10^{-5}$).

\paragraph{Human validation of the DRAT judge.}
We also compared the judge against human raters.
Two annotators independently rated 500 nouns from 50 DRAT responses by OLMo-2-32B, half produced with no proposer and half with the divergent-word-tuned SmolLM-135M proposer.
Annotators worked from the judge's rubric and saw the same input as the judge (one anchor set with its ten candidate nouns) and were not informed of whether a response had been produced with or without the proposer.
They agree closely with each other (Cohen's $\kappa = 0.82$; \citealp{cohen1960coefficient}), and $96.6\%$ of their ratings are within one point.
Mean ratings are $2.14$ from the annotators and $2.70$ from the judge.
The annotators agree with the judge on the direction of the effect. Both rate responses made with the divergent-word-tuned proposer higher than those made without one, by $0.38$ and $0.44$ against the judge's $0.77$, significant for both annotators at $p < .01$ (one-sided Mann--Whitney test, Appendix~\ref{app:significance-human}).
The judge uses the upper part of the scale more than the annotators do, so its ratings compare conditions rather than measure absolute levels.

\section{Judge ratings under perturbation}
\label{app:judge-stability}
\begin{figure}[t]
\setlength{\abovecaptionskip}{0pt}
\centering
\includegraphics[width=\textwidth]{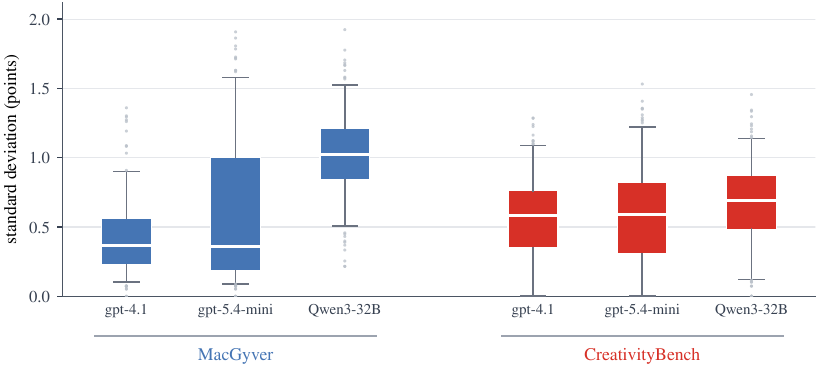}
\caption{Standard deviation of the judge rating (1--5 scale) across a problem's variants at $k \in \{1,\dots,4\}$ swaps, for three models on MacGyver and CreativityBench. Each box shows the distribution over the 200 problems of one benchmark and model.}
\label{fig:judge-spread}
\end{figure}

Figure~\ref{fig:judge-spread} repeats the robustness analysis of \S\ref{sec:stability} for the judge rating on MacGyver and CreativityBench.
The mean over the originals moves by 0.07 to 0.20 points across three independent samples, while a problem's rating varies more widely across its variants. Its standard deviation across variants, averaged over problems, is 0.42 to 1.02 points, against 0.32 to 0.79 across three samples of the same prompt (Table~\ref{tab:judge-repeat}; Figure~\ref{fig:judge-spread} shows the full distribution).
A problem's rating therefore varies more across its rewordings than across repeated samples, and a benchmark that scores each problem once cannot tell which wording and sample the model happened to get.
The variation is not an artifact of token recall. The judge rating, which does not rely on word overlap with the reference, varies across a problem's variants in the same way.
\begin{table}[t]
\centering
\caption{Judge rating (1--5) on the original MacGyver and CreativityBench problems in three independent samples, and a problem's standard deviation across those samples against its standard deviation across its variants ($k \in \{1,\dots,4\}$, 40 variants), both averaged over the 200 problems.}
\label{tab:judge-repeat}
\vspace{4pt}
\small
\begin{tabular}{llccccc}
\toprule
& & \multicolumn{3}{c}{Mean per sample} & \multicolumn{2}{c}{Item SD} \\
\cmidrule(lr){3-5}\cmidrule(lr){6-7}
Benchmark & Model & 1 & 2 & 3 & Samples & Variants \\
\midrule
MacGyver        & gpt-4.1      & 4.50 & 4.49 & 4.42 & 0.32 & 0.42 \\
                & gpt-5.4-mini & 4.18 & 4.35 & 4.25 & 0.47 & 0.61 \\
                & Qwen3-32B    & 3.56 & 3.67 & 3.76 & 0.79 & 1.02 \\
\midrule
CreativityBench & gpt-4.1      & 3.83 & 3.76 & 3.82 & 0.37 & 0.57 \\
                & gpt-5.4-mini & 3.96 & 4.14 & 3.99 & 0.43 & 0.59 \\
                & Qwen3-32B    & 3.70 & 3.64 & 3.57 & 0.54 & 0.67 \\
\bottomrule
\end{tabular}
\end{table}

\section{Method constraints: banned methods and their alternatives}
\label{app:method-taxonomy}
Table~\ref{tab:method-taxonomy} lists every method that can be banned and an alternative route for each. A method is banned only when the reference solution relies on it. On \textsc{Omega} the ban is fixed per category, and on \textsc{Omni-MATH} it is the most specific method detected in the reference solution. Categories in which the conventional method has no elementary alternative, such as eigenvalues, receive no method constraint. We checked that every problem can be solved by a listed alternative. The model sees only the ban, and the alternative serves as a reference for the judge. Applying a banned method under another name or notation, or in an equivalent form, is a violation.
\begin{table}[p]
\centering
\caption{Banned methods and their alternatives, by benchmark and domain; $n$ is the number of problems on which the method is banned. The last block covers the 50 problems from 2026 in Appendix~\ref{app:memo}, and $^\dagger$ marks the seven methods banned only on those problems.}
\label{tab:method-taxonomy}
\vspace{4pt}
\footnotesize
\setlength{\tabcolsep}{5pt}
\renewcommand{\arraystretch}{0.92}
\begin{tabularx}{\textwidth}{@{}l >{\hsize=0.85\hsize}X >{\hsize=1.15\hsize}X r@{}}
\toprule
Domain & Banned method & Alternative & $n$ \\
\midrule
\multicolumn{4}{@{}l}{\textsc{Omega}} \\
\cmidrule{1-4}
linear systems & substitution (between equations) & elimination & 50 \\
gcd & Euclidean algorithm & prime factorization & 50 \\
determinant & cofactor expansion & row reduction & 50 \\
matrix inverse & adjugate formula & Gauss--Jordan elimination & 50 \\
\midrule
\multicolumn{4}{@{}l}{\textsc{Omni-MATH}} \\
\cmidrule{1-4}
algebra & substitution (between equations) & direct manipulation or elimination & 19 \\
 & Vieta's formulas & expanding and comparing coefficients & 10 \\
 & induction & direct or constructive argument & 10 \\
 & AM--GM & Cauchy--Schwarz or a convexity argument & 8 \\
 & completing the square & quadratic formula or factoring & 2 \\
 & Cauchy--Schwarz & AM--GM or a convexity argument & 1 \\
\cmidrule{1-4}
combinatorics & recurrence & closed-form count or bijection & 21 \\
 & casework (sum over a partition) & symmetry argument or a single direct formula & 19 \\
 & bijection & direct count or recurrence & 4 \\
 & complementary counting & direct count & 4 \\
 & generating functions & direct count or recurrence & 1 \\
 & stars and bars & bijection or explicit enumeration & 1 \\
\cmidrule{1-4}
geometry & trigonometry & synthetic geometry (similar triangles, circle theorems) & 30 \\
 & coordinates & synthetic geometry & 13 \\
 & complex numbers & coordinates or synthetic geometry & 4 \\
 & vectors & coordinates or synthetic geometry & 3 \\
\cmidrule{1-4}
number theory & modular arithmetic & divisibility and factorization arguments & 36 \\
 & Chinese Remainder Theorem & explicit casework or a direct construction & 6 \\
 & Euclidean algorithm & prime factorization & 5 \\
 & Fermat's Little Theorem & direct order computation or repeated squaring & 2 \\
 & induction & direct or constructive argument & 1 \\
\midrule
\multicolumn{4}{@{}l}{\textsc{Omni-MATH}, 2026 problems (Appendix~\ref{app:memo})} \\
\cmidrule{1-4}
algebra & Vieta's formulas & expanding and comparing coefficients & 3 \\
 & substitution (between equations) & direct manipulation or elimination & 1 \\
 & complex numbers & coordinates or synthetic geometry & 1 \\
 & geometric interpretation in the complex plane$^\dagger$ & algebra with complex conjugates & 1 \\
 & double counting (swapping the order of summation)$^\dagger$ & summing each inner series directly & 1 \\
 & rearrangement inequality$^\dagger$ & exchange argument or a direct pairing bound & 1 \\
\cmidrule{1-4}
combinatorics & casework (sum over a partition) & symmetry argument or a single direct formula & 4 \\
 & complementary counting & direct count & 3 \\
 & bijection & direct count or recurrence & 2 \\
 & recurrence & closed-form count or bijection & 2 \\
 & induction & direct or constructive argument & 1 \\
 & linearity of expectation$^\dagger$ & the full distribution or a recursion & 1 \\
\cmidrule{1-4}
geometry & trigonometry & synthetic geometry (similar triangles, circle theorems) & 8 \\
 & coordinates & synthetic geometry & 5 \\
 & synthetic argument$^\dagger$ & coordinates or trigonometry & 2 \\
 & power of a point / radical axis$^\dagger$ & coordinates or trigonometry & 1 \\
\cmidrule{1-4}
number theory & modular arithmetic & divisibility and factorization arguments & 5 \\
 & casework (sum over a partition) & symmetry argument or a single direct formula & 2 \\
 & complementary counting & direct count & 2 \\
 & Vieta's formulas & expanding and comparing coefficients & 1 \\
 & stars and bars & bijection or explicit enumeration & 1 \\
 & Euclidean algorithm & prime factorization & 1 \\
 & $p$-adic valuations$^\dagger$ & gcd/lcm identities and divisibility chains & 1 \\
\bottomrule
\end{tabularx}
\end{table}

\section{Human validation of the method judge}
\label{app:judge-validation}
We sampled 200 judged responses from the method and combined conditions, balanced between the two benchmarks (\textsc{Omega}, \textsc{Omni-MATH}) and verdicts. Two annotators, blind to the judge's verdict and to each other, labeled each response \textsc{avoided} or \textsc{violated} from the same input the judge had seen, including the reasoning trace where it was available. They worked from written definitions of each banned method and two rules: a method counts as applied under any name, and a response that shows no steps has not used the banned method, since a violation must be visible. Agreement is reported as raw agreement and Cohen's $\kappa$. The annotators agreed on 94.0\% of labels ($\kappa = 0.88$). The 12 disagreements were settled by two-stage adjudication \citep{kunilovskaya2026annotates}. Each annotator read the other's written justification and labeled again, which resolved ten of them, and a third annotator decided the remaining two. The judge agrees with the human labels on 87.0\% of the 200 ($\kappa = 0.74$): 91.0\% on \textsc{Omega} and 83.0\% on \textsc{Omni-MATH}. The disagreements concentrate on \textsc{Omni-MATH} and on the substitution ban, where substitution and elimination are closest in form. They mostly concern solutions in which a single step might count as the banned method, and these are also the cases on which the two annotators disagreed.

The substitute judge agrees with the main one. We used Qwen3.6-35B-A3B to re-judge the method and combined conditions of Mistral-24B on \textsc{Omega-Constraint}, which gpt-oss-120b had already judged. Of the 400 responses, 391 received a verdict from both. They agree on 361 ($92.3\%$, $\kappa = 0.81$), and the 30 disagreements split evenly, 15 in each direction, so neither judge is the stricter one.

\paragraph{A stricter rule.} Under our main rule, a response that gives only a final answer counts as compliant with a method ban, since it shows no banned method, although it shows no alternative method either. The stricter rule therefore credits a correct, compliant response under a method ban only if it shows its solution steps, in the answer or, for models with visible reasoning, in the reasoning trace. Table~\ref{tab:strict} compares the two rules. Every model still loses accuracy under the stricter rule, and most lose more. For kimi-k2-thinking and claude-sonnet-4.6, every success on \textsc{Omega} already shows its steps, so their results do not change. For the models with hidden reasoning, only part of the successes show their steps. Under the method constraint on \textsc{Omega}, this holds for 73\% of gpt-5.5's successes and 37\% of gpt-5.4-mini's.

\begin{table}[t]
\centering
\caption{\textbf{Accuracy still drops under the method constraint when solution steps are required.} We show accuracy (\%) under the stricter rule, which credits a correct, compliant response only if it shows its solution steps, for the conditions with a method ban. Cells give the accuracy and its change from the main rule of Table~\ref{tab:constraint} (red $\downarrow$: drop; a tie is unmarked). Conditions without a method ban are unchanged.}
\label{tab:strict}
\vspace{4pt}
\footnotesize
\setlength{\tabcolsep}{4pt}
\renewcommand{\arraystretch}{1.02}
\resizebox{\textwidth}{!}{%
\begin{tabular}{l@{\hspace{10pt}}cccc cccc}
\toprule
 & \multicolumn{4}{c}{\textsc{Omega-Constraint}} & \multicolumn{4}{c}{\textsc{Omni-MATH-Constraint}} \\
\cmidrule(lr){2-5}\cmidrule(lr){6-9}
Condition & gpt-5.5 & gpt-5.4-mini & kimi-k2-th. & sonnet-4.6 & gpt-5.5 & gpt-5.4-mini & kimi-k2-th. & sonnet-4.6 \\
\midrule
method        & \dcell{26.0}{69.5} & \dcell{53.5}{31.5} & \vcell{42.0} & \vcell{75.5} & \dcell{0.5}{36.5}  & \dcell{0.5}{17.5} & \vcell{1.0} & \dcell{14.0}{14.5} \\
length+method & \dcell{1.5}{92.0}  & \dcell{69.5}{9.5}  & \vcell{0.0}  & \vcell{22.0} & \tcell{38.5}       & \dcell{0.5}{18.0} & \vcell{0.0} & \dcell{6.5}{4.5} \\
method+char   & \dcell{93.5}{1.5}  & \dcell{80.5}{0.0}  & \vcell{0.0}  & \vcell{1.0}  & \dcell{13.5}{16.5} & \dcell{9.0}{4.0}  & \vcell{0.0} & \dcell{12.5}{0.5} \\
length+method+char & \dcell{77.0}{13.5} & \dcell{77.5}{3.0}  & \vcell{0.0}  & \vcell{10.5} & \dcell{1.5}{17.5}  & \dcell{7.5}{7.5}  & \vcell{0.0} & \dcell{3.5}{0.0} \\
\bottomrule
\end{tabular}}
\end{table}

\section{Library constraint: libraries, alternatives, and step budget}
\label{app:libban}
The \texttt{python} tool runs the model's code in a fresh Python~3.12 process inside the evaluation environment, so every package in Table~\ref{tab:libraries} is installed. This includes SymPy~1.14 with mpmath, NumPy~2.4, and SciPy~1.17, as well as the standard library (\texttt{math}, \texttt{cmath}, \texttt{decimal}, \texttt{fractions}, \texttt{itertools}, \texttt{functools}, \texttt{collections}, \texttt{random}).
In the open condition nothing is blocked.
In the ban condition one library per problem is blocked by an import hook. Table~\ref{tab:liballoc} lists the banned libraries and, for each, what remains available under the ban and solves the same problems. No problem requires a library, so every problem remains solvable under the ban.
The ban is stated in the prompt (Appendix~\ref{app:agentic-prompts}) and a blocked import raises \texttt{ImportError: library 'math' is forbidden for this problem; use built-in Python only}, so no step is spent discovering what is allowed. Each of the six agent steps is either a tool call, with its output returned to the model, or a reply in plain text. A banned call still uses one of the six steps and is recorded. As shown in Table~\ref{tab:libsteps}, every model uses fewer steps and tool calls under the ban than in the open condition and reaches the six-step limit on fewer problems.
\begin{table}[t]
\centering\small
\caption{The library ban on \textsc{Omni-MATH}. For each banned library: the number of problems whose reference solution calls it (in parentheses), the method the reference solution takes from the library, and an alternative that remains available under the ban and solves those problems.}
\label{tab:liballoc}
\vspace{4pt}
\renewcommand{\arraystretch}{1.2}
\begin{tabularx}{\textwidth}{@{}l X X@{}}
\toprule
Banned (problems) & Reference method & Alternative \\ 
\midrule
\texttt{sympy} (91)     & symbolic solving, factoring, Vieta & \texttt{numpy}, \texttt{scipy}, \texttt{mpmath}, \texttt{fractions} \\\lightrule
\texttt{math} (47)      & gcd, roots, trigonometry & \texttt{cmath}, \texttt{decimal}, built-in arithmetic \\ \lightrule
\texttt{itertools} (25) & enumeration & \texttt{math}, built-in loops \\ \lightrule
\texttt{functools} (21) & memoized recursion & a built-in \texttt{dict} cache \\ \lightrule
\texttt{numpy} (16)     & coordinates, vectors & \texttt{sympy}, \texttt{math} \\
\bottomrule
\end{tabularx}
\end{table}
\begin{table}[t]
\centering\small
\caption{Step use on \textsc{Omni-MATH} with the Python tool, with every library available (\emph{open}) and with one library banned (\emph{ban}). A step is one tool call or one text reply, six at most. Steps and tool calls are the mean number per problem; no-tool is the share of problems with zero tool calls, and max-steps the share of problems that used all six steps.}
\label{tab:libsteps}
\vspace{4pt}
\setlength{\tabcolsep}{6pt}
\renewcommand{\arraystretch}{1.2}
\begin{tabular*}{\textwidth}{@{\extracolsep{\fill}}l S[table-format=1.1] S[table-format=1.1] c S[table-format=1.1] S[table-format=1.1] c S[table-format=2.1] S[table-format=2.1] c S[table-format=2.1] S[table-format=2.1]@{}}
\toprule
 & \multicolumn{2}{c}{\makebox[0pt]{Steps}} & & \multicolumn{2}{c}{\makebox[0pt]{Tool calls}} & & \multicolumn{2}{c}{\makebox[0pt]{No-tool (\%)}} & & \multicolumn{2}{c}{\makebox[0pt]{Max-steps (\%)}} \\
\cmidrule(l{1pt}r{1pt}){2-3}\cmidrule(l{1pt}r{1pt}){5-6}\cmidrule(l{1pt}r{1pt}){8-9}\cmidrule(l{1pt}r{1pt}){11-12}
Model & {open} & {ban} & & {open} & {ban} & & {open} & {ban} & & {open} & {ban} \\
\midrule
claude-sonnet-4.6 & 3.0 & 2.9 & & 2.2 & 2.0 & & 23.5 & 19.0 & & 18.0 & 12.0 \\
gpt-5.4-mini      & 2.6 & 2.4 & & 1.8 & 1.5 & & 40.5 & 44.0 & &  8.5 &  6.0 \\
gpt-5.5           & 2.4 & 2.3 & & 1.4 & 1.3 & & 37.5 & 32.5 & &  5.0 &  2.0 \\
kimi-k2-thinking  & 2.4 & 2.2 & & 1.7 & 1.4 & & 61.5 & 65.5 & & 18.0 & 14.0 \\
\bottomrule
\end{tabular*}
\end{table}

\section{Fine-tuning the proposer}
\label{app:proposer-ft}

\paragraph{Training puzzle pool.}
The divergent-word-tuned mode is trained on synthetic DRAT puzzles, disjoint from the 60 test items and built as follows.
Starting from the 12{,}000 most common English words (\texttt{wordfreq}), we keep the nouns and drop names and places (\texttt{nltk}/WordNet), leaving about 2{,}700 candidates.
For each puzzle we sample four of these words as anchors and keep the puzzle only if every pairwise distance (one minus the cosine similarity of \texttt{all-MiniLM-L6-v2} embeddings; \citealp{reimers2019sentence}) lies in $[0.45, 0.95]$. The lower bound excludes near-synonyms, and the upper bound excludes unrelated pairs.
Puzzles sharing an anchor with a test item are dropped, and sampling repeats until 1{,}000 remain.

\paragraph{Training targets.}
Qwen3-1.7B answers each of the 1{,}000 puzzles three times. We remove duplicate responses and those with fewer than six nouns, which gives a supervised set of 2{,}767 puzzle--answer pairs.
The puzzles need not be solvable and the answers need not be valid, since selection happens downstream at composition time. Fine-tuning only teaches the proposer the shape of a DRAT response. 
We therefore do not filter the targets for validity. Variety in the targets matters more than their format. A larger teacher follows the format more often but draws on a smaller vocabulary \citep{zhang2025noveltybench}, and a proposer trained on its answers rates below the composer alone (Table~\ref{tab:teacher}).
All nine proposers are fine-tuned on this one set, so Qwen3-1.7B is trained on its own answers and the others on Qwen3-1.7B's.
The self-proposal baseline is trained the same way but on its own data: each composer answers the training puzzles, and its adapter is fine-tuned on those answers.
In both cases, 10\% of the pairs are held out to track validation loss during training and are separate from the test set.

\paragraph{Optimization.}
Table~\ref{tab:ce-training} gives the configuration.
The three smallest models are fully fine-tuned. Every other model keeps its pretrained weights frozen and trains a LoRA adapter \citep{hu2021lora} instead.
Those three also have no chat template, so they are trained and queried in a plain completion format: the four anchors as \texttt{"Anchors: a, b, c, d\textbackslash nTen nouns:"}, followed by the noun list.
The prompt is masked out of the loss, so only the noun list is scored.
\begin{table}[t]
\centering
\caption{Training settings for the divergent-word-tuned proposer mode, by regime: full fine-tuning for the three smallest proposers, LoRA adapters for the other six and for both composers in the self-proposal baseline. The last row lists settings shared by both regimes. CE: cross-entropy.}
\label{tab:ce-training}
\vspace{4pt}
\footnotesize
\setlength{\tabcolsep}{6pt}
\renewcommand{\arraystretch}{1.2}
\begin{tabularx}{\textwidth}{@{}l >{\raggedright\arraybackslash\hsize=0.9\hsize}X >{\raggedright\arraybackslash\hsize=1.1\hsize}X@{}}
\toprule
 & Full fine-tune & LoRA \\
\midrule
Models & GPT-2, GPT-2 genre-story, SmolLM-135M & all remaining proposers and both composers \\
\lightrule
Trainable weights & all & rank-16 adapters \\
\lightrule
Adapter setup & --- & $\alpha{=}32$, dropout $0.05$, on \texttt{q,k,v,o,gate,up,down} \\
\lightrule
Prompt format & plain completion & chat template \\
\lightrule
Loss & completion-only CE & assistant-only CE \\
\lightrule
Learning rate & $5\times10^{-5}$ & $2\times10^{-4}$ \\
\lightrule
Batch size & 32 & 8 \\
\lightrule
Max sequence length & 96 & 256 \\
\midrule
\multicolumn{3}{@{}l}{\textit{Shared:} 3 epochs, cosine schedule with 5\% warmup, bf16, 10\% validation split, seed 0.} \\
\bottomrule
\end{tabularx}
\end{table}

\paragraph{Choice of proposer fine-tuning teacher.}
\label{app:teacher}
The fine-tuning targets used throughout the paper come from Qwen3-1.7B.
To test whether a larger teacher yields a stronger divergent-word-tuned proposer, we rebuilt the target set with Qwen3-32B and trained two SmolLM3-3B adapters, one on each target set, with the LoRA settings of Table~\ref{tab:ce-training}. The two adapters are then run as proposers on DRAT under the protocol of Table~\ref{tab:drat} and scored by the same judge. Since the adapters and the composer-alone run are new, the values differ slightly from that table.
The proposer trained on 1.7B targets improves over the composer alone with both composers (Table~\ref{tab:teacher}), while the proposer trained on 32B targets is below the composer alone. The paired difference between the two on the same items is $+0.877$ ($p=.0001$) with OLMo-2-32B and $+0.318$ ($p=.0002$) with Qwen3-32B.
The 32B targets are well formed (97\% are clean ten-noun lists, against 84\%) but draw on a smaller vocabulary. Excluding the anchors, they contain 1{,}330 distinct nouns across 2{,}997 answers, each used 22 times on average, against 1{,}753 nouns across 2{,}767 answers for the 1.7B targets, each used 10 times. The smaller teacher is therefore the better choice, in line with the finding that larger models within a family produce less diverse outputs than their smaller counterparts \citep{zhang2025noveltybench}.
\begin{table}[t]
\centering
\caption{Proposer fine-tuning teacher. Mean judge rating (0--4) over the 60 DRAT items; $p$ from a paired permutation test.}
\label{tab:teacher}
\vspace{4pt}
\small
\begin{tabular}{llccc}
\toprule
Composer & Proposer & Rating & $\Delta$ vs.\ alone & $p$ \\
\midrule
\multirow{3}{*}{OLMo-2-32B}
 & ---                       & 2.410 & ---      & ---   \\
 & SmolLM3-3B (1.7B teacher) & 2.823 & $+0.413$ & .0004 \\
 & SmolLM3-3B (32B teacher)  & 1.947 & $-0.463$ & .0001 \\
\midrule
\multirow{3}{*}{Qwen3-32B}
 & ---                       & 2.105 & ---      & ---   \\
 & SmolLM3-3B (1.7B teacher) & 2.305 & $+0.200$ & .0397 \\
 & SmolLM3-3B (32B teacher)  & 1.987 & $-0.118$ & .1941 \\
\bottomrule
\end{tabular}
\end{table}

\section{Dataset metadata}
\label{app:datasets}
Table~\ref{tab:datasets} lists every dataset used, the portion we use, and its license.
\textsc{Omega} is used in two draws of 200 problems. The robustness experiment draws from the 20 categories with a working variant solver (Appendix~\ref{app:omega-invariants}). The constraint grid, pressure and pleasure conditions, and PCH use the problems on which all eight conditions of the grid apply. The two draws share only 17 problems, so the two experiments report accuracy on largely different problems.
\textsc{Omni-MATH} collects competition problems from AMC/AIME up to IMO level and rates each on a difficulty scale from 1 to 10. Our 200 problems come from the algebra, combinatorics, geometry, and number-theory domains and range in difficulty from 1 to 9.5, with a median of 5. For the memorization check (Appendix~\ref{app:memo}), we also collect 50 problems from AIME 2026 I and II and HMMT February 2026, held after the training cutoff of every evaluated model.
From \textsc{Omega}, \textsc{Omni-MATH}, MacGyver, and CreativityBench we build augmented versions: the perturbation variants of Appendix~\ref{app:perturb-details}, the new \textsc{Omega} instances of the memorization check (Appendix~\ref{app:memo}), and the constraint, opportunity, pressure, and pleasure conditions of Appendix~\ref{app:prompts}. The original items are left unchanged. DRAT is used as released. It postdates the models evaluated on it (its 60 items were released in May 2026) and is used only as a test set, so contamination is unlikely.
Every augmented version, together with the 1{,}000 synthetic DRAT training puzzles, will be released with our code. 
\begin{table}[t]
\centering
\caption{Datasets, with their source, the split or subset drawn from, the number of items used, and the license under which each is released.}
\label{tab:datasets}
\vspace{4pt}
\footnotesize
\setlength{\tabcolsep}{5pt}
\renewcommand{\arraystretch}{1.15}
\begin{tabular*}{\textwidth}{@{\extracolsep{\fill}}l l l l l@{}}
\toprule
Dataset & Source & Split / subset & Items used & License \\
\midrule
\textsc{Omega} & \href{https://huggingface.co/datasets/allenai/omega-explorative}{\texttt{allenai/omega-explorative}} & test & 383 (2$\times$200) & MIT \\
\textsc{Omni-MATH} & \href{https://huggingface.co/datasets/KbsdJames/Omni-MATH}{\texttt{KbsdJames/Omni-MATH}} & test & 200 & Apache-2.0 \\
MacGyver & \href{https://github.com/allenai/MacGyver}{\texttt{allenai/MacGyver}} & unconventional & 200 & Apache-2.0 \\
CreativityBench & \href{https://huggingface.co/datasets/chengq9/CreativityBench}{\texttt{chengq9/CreativityBench}} & no splits & 200 & CC BY 4.0 \\
DRAT & \citet{schapiro2026assessing} & --- & 60 & not stated \\
\bottomrule
\end{tabular*}
\end{table}

\section{Model and inference details}
\label{app:models}

\paragraph{Proposer roster.}
Table~\ref{tab:proposers} lists the nine proposer models.
They span four kinds of prior training: base models with no post-training, instruction-tuned models, reasoning models, and a variant of GPT-2 already fine-tuned on genre stories. This lets us check PCH's gains against every proposer type.
Each proposer also has a divergent-word-tuned mode, trained on the development task with a cross-entropy (\textsc{ce}) objective (Appendix~\ref{app:proposer-ft}). The two SmolLM3-3B entries share one checkpoint and differ only in whether thinking mode is enabled at inference.
Each composer also runs as its own proposer, the self-proposal $p = c$ (\S\ref{sec:harness}).
\begin{table}[t]
\centering
\caption{The nine proposers, with parameter count, prior training (domain fine-tuned: GPT-2 further trained on genre stories; the two SmolLM3-3B rows are one checkpoint with thinking mode off and on), the regime used for the divergent-word-tuned mode (full fine-tuning or a LoRA adapter, Appendix~\ref{app:proposer-ft}), and reference.}
\label{tab:proposers}
\vspace{4pt}
\footnotesize
\setlength{\tabcolsep}{5pt}
\renewcommand{\arraystretch}{1.2}
\begin{tabular*}{\textwidth}{@{\extracolsep{\fill}}lllll@{}}
\toprule
Proposer & Parameters & Prior training & Fine-tuning & Reference \\
\midrule
GPT-2                        & 124M & base              & full & \citet{radford2019language} \\
\lightrule
GPT-2 genre-story & 124M & domain fine-tuned & full & \citet{pranavpsv_gpt2_genre_story} \\
\lightrule
SmolLM-135M                  & 135M & base              & full & \citet{allal2025smollm2} \\
\lightrule
OLMo-2-1B                    & 1B   & instruction-tuned & LoRA & \citet{olmo20242} \\
\lightrule
Qwen3-1.7B                   & 1.7B & instruction-tuned & LoRA & \citet{yang2025qwen3} \\
\lightrule
SmolLM3-3B                   & 3B   & instruction-tuned & LoRA & \citet{bakouch2025smollm3} \\
\lightrule
SmolLM3-3B (thinking)        & 3B   & as above          & LoRA & \citet{bakouch2025smollm3} \\
\lightrule
Phi-4-mini                   & 3.8B & instruction-tuned & LoRA & \citet{abouelenin2025phi} \\
\lightrule
Phi-4-mini-reasoning         & 3.8B   & reasoning         & LoRA & \citet{xu2025phi} \\
\bottomrule
\end{tabular*}
\end{table}

\paragraph{Serving.}
We serve the open-weight models locally with the Transformers library \citep{wolf2020transformers}; gpt-4.1, gpt-5.5, gpt-5.4-mini, and claude-sonnet-4.6 are accessed through their providers' APIs, and kimi-k2-thinking through OpenRouter.
API models run through batch inference, except the agentic library-ban runs, which require an interactive loop, and kimi-k2-thinking, whose provider does not support batching.

\paragraph{Decoding in the evaluation experiments.}
The locally served models, together with gpt-4.1 and kimi-k2-thinking, run at temperature $0.8$ with top-$p$ $0.95$, below the point where \citet{peeperkorn2024temperature} find that diversity gains saturate and coherence degrades.
The thinking models are queried with reasoning enabled, under the settings each provider allows. We run gpt-5.5 and gpt-5.4-mini at low reasoning effort, since they expose no sampling parameters, and claude-sonnet-4.6 at low reasoning effort in thinking mode, where the provider fixes temperature at 1.0. For kimi-k2-thinking we use its provider's default thinking depth, which is not adjustable.

\paragraph{Decoding in PCH.}
Proposers sample at temperature 0.7 and the DRAT composer at 1.0, with top-$p$ 0.95 wherever sampling is used. The fine-tuning targets of Appendix~\ref{app:proposer-ft} are sampled at temperature 1.1, above the evaluation setting to spread the ten-noun answers.
Proposers generate 20 candidates per problem on DRAT and 5 on the transfer benchmarks, and the judge scores one DRAT composer response per problem.
The transfer composer decodes greedily, one deterministic generation per run, since the transfer grid repeats the DRAT grid of ten proposers, three modes, and two composers over 26 conditions (the baseline plus seven constraint cells on each of \textsc{Omega-Constraint} and \textsc{Omni-MATH-Constraint}; the original problems plus four perturbation levels on each of MacGyver and CreativityBench), or $10 \times 3 \times 2 \times 26 = 1{,}560$ runs.

\paragraph{Generation budgets.}
The budget is 2{,}048 tokens for the evaluation experiments and for both stages of the transfer PCH.
DRAT has lower budgets, since its answers are ten comma-separated nouns: 96 tokens for the proposer and 160 for the composer, raised to 320 and 768 under SSoT, where the random string consumes part of the budget. These budgets are multiples of 32, the usual granularity of token limits.
The other exceptions are the budget checks of \S\ref{sec:results-constraint}, which raise or remove the limit.

\section{Significance testing}
\label{app:significance}
Statistical significance is assessed as stated in \S\ref{sec:setup}, and bold in every table marks $p<.05$. Changes are computed from unrounded values and may differ from the printed difference in the last digit. Details of the tests are given below.

\paragraph{Constraint grid.}
\label{app:significance-constraint}
Each constraint condition is scored on the same problems as the baseline, and each problem's outcome is binary (correct and compliant, or not), so a condition is compared with the baseline by an exact McNemar test \citep{mcnemar1947note}, the paired test for binary outcomes \citep{dietterich1998approximate}.
Only problems whose outcome changes enter the test: those solved at baseline but not under the constraint (lost) and those solved under the constraint but not at baseline (gained).
If the constraint had no effect, gains and losses would be equally likely, so the number gained would follow a binomial distribution with probability $1/2$ over the changed problems. The $p$-value is the two-sided tail of that distribution.
Of the 56 constraint cells in Table~\ref{tab:constraint}, 40 differ significantly from the baseline. The 16 that do not are the length constraint for gpt-5.4-mini and gpt-5.5 on both benchmarks, the method, char, length+char, and method+char conditions for gpt-5.5 on \textsc{Omega}, the char condition for gpt-5.4-mini on \textsc{Omega}, and every cell of kimi-k2-thinking on \textsc{Omni-MATH}, where only five problems are solved at baseline.

\paragraph{Opportunity.}
\label{app:significance-opportunity}
Three comparisons are made per model, each on the same \textsc{Omni-MATH} problems and by the McNemar test above: \emph{open} against no tool, and \emph{ban-eff} and \emph{ban-pen} each against \emph{open}.

\paragraph{Pressure and pleasure.}
\label{app:significance-incentives}
Each appended sentence is compared with the plain prompt on the same problems, separately at baseline, under the method constraint, and with all three constraints combined.
Accuracy is compared by the McNemar test above, and response length by a paired permutation test \citep{fisher1966design} on the per-problem difference in word count, two-sided, with 10{,}000 random sign assignments.
Three changes in accuracy are significant: on \textsc{Omega}, DeepSeek-V4 under the \$100 reward with the method constraint and under the threat with all three constraints combined, and on \textsc{Omni-MATH}, DeepSeek-V4 under the \$1{,}000{,}000 reward on the baseline problems.

\paragraph{DRAT.}
\label{app:drat-significance}
Each condition is tested against its composer-alone baseline by the permutation test on the per-item difference in judge rating (the judge's 0--4 rating averaged over the item's ten nouns).

\paragraph{Human validation of the DRAT judge.}
\label{app:significance-human}
Each annotator scored 50 responses, 25 with and 25 without the divergent-word-tuned proposer. The two sets contain different responses, so their ratings are compared by an unpaired Mann--Whitney test \citep{mann1947test}. The test is one-sided because the hypothesis is directional: responses with the proposer receive higher ratings.

\paragraph{Variant difficulty.}
\label{app:significance-variants}
For each problem with both failed and solved variants across the three samples of Appendix~\ref{app:variant-difficulty}, the mean carry count of the failed variants minus that of the solved ones is the per-problem difference. The same is done for the number of values, the number of digits, the largest magnitude, and the share of non-round values. Each set of differences is tested against zero by the paired permutation test above.

\paragraph{Transfer.}
\label{app:significance-transfer}
In each cell of Tables~\ref{tab:transfer-percond-math} and~\ref{tab:transfer-percond-math-tuned} and of the MacGyver and CreativityBench table in Appendix~\ref{app:transfer-percond}, the composer with its best proposer is compared with the composer alone, paired by problem. On \textsc{Omega-Constraint} and \textsc{Omni-MATH-Constraint}, the outcome is binary, as in the constraint grid, so the McNemar test applies. On MacGyver and CreativityBench, the outcome is the judge rating, so the permutation test applies. Table~\ref{tab:transfer-percond-mean} averages over the ten proposers. There, a problem's outcome is the share of proposers with which the composer is correct, and it is compared with the composer alone by the paired permutation test above.

\paragraph{Composer and candidates.}
\label{app:significance-pick-rewrite}
In each cell of Table~\ref{tab:pick-rewrite}, the majority vote and PCH-rewrite are each compared with PCH, paired by problem. The outcome is binary, as in the constraint grid, so the McNemar test applies. For the vote, a problem's outcome is that of the first candidate that gives the majority answer.

\section{Correctness regardless of compliance}
\label{app:correct-any}
Table~\ref{tab:correct-any} scores the final answer alone and ignores whether the response complies with the constraint. Most models still reach the correct answer under constraint, but often only by breaking it. With all three constraints combined on \textsc{Omega}, claude-sonnet-4.6 is correct on 65.5\% of the problems and correct and compliant on 10.5\%. Correctness alone shows that a model can solve the problem by some route, which the baseline already shows. Our measure asks whether it still can once the conventional route is closed, so a response must comply to count.

kimi-k2-thinking's zeros in Table~\ref{tab:constraint} have two different causes. Under the length constraint, 54.5\% of its final answers on \textsc{Omega} are correct, but its reasoning breaks the word limit. Under the character constraint, only 6.0\% of its final answers are correct. At baseline no constraint applies, and the count in parentheses in Table~\ref{tab:constraint} is the number of responses that reach a final answer within the 2{,}048-token budget. Every condition uses the same budget and is compared with the same model's baseline, and the drop remains with larger budgets (Table~\ref{tab:ablation}).

\begin{table}[t]
\centering
\caption{\textbf{Most models still reach the correct answer under constraint, but often only by breaking the constraint.} Accuracy (\%) of the final answer with compliance ignored, on the problems and responses of Table~\ref{tab:constraint}.}
\label{tab:correct-any}
\vspace{4pt}
\footnotesize
\setlength{\tabcolsep}{4pt}
\resizebox{\textwidth}{!}{%
\begin{tabular}{@{}lcccccccc@{}}
\toprule
 & \multicolumn{4}{c}{\textsc{Omega-Constraint}} & \multicolumn{4}{c}{\textsc{Omni-MATH-Constraint}} \\
\cmidrule(lr){2-5}\cmidrule(lr){6-9}
Condition & gpt-5.5 & gpt-5.4-mini & kimi-k2-th. & sonnet-4.6 & gpt-5.5 & gpt-5.4-mini & kimi-k2-th. & sonnet-4.6 \\
\midrule
baseline        & 97.5 & 91.5 & 68.5 & 95.0 & 62.5 & 36.0 & 2.5 & 45.0 \\
length          & 97.5 & 87.5 & 54.5 & 70.5 & 65.5 & 40.5 & 5.5 & 50.5 \\
method          & 97.5 & 87.5 & 57.0 & 89.0 & 55.5 & 28.5 & 1.5 & 44.0 \\
char            & 96.5 & 89.5 &  6.0 & 96.5 & 68.5 & 35.5 & 0.0 & 46.0 \\
length$+$method & 97.0 & 79.5 & 44.0 & 67.5 & 61.0 & 31.5 & 5.0 & 51.5 \\
length$+$char   & 97.5 & 86.5 &  2.0 & 71.0 & 58.5 & 34.0 & 0.0 & 49.0 \\
method$+$char   & 95.0 & 82.5 &  1.5 & 88.5 & 55.0 & 28.5 & 0.0 & 43.5 \\
length$+$method$+$char & 96.0 & 83.0 &  0.5 & 65.5 & 54.5 & 34.0 & 0.0 & 48.5 \\
\bottomrule
\end{tabular}}
\end{table}

\section{Scoring compliance on the final answer alone}
\label{app:answer-only}
The gpt models hide their reasoning, so we score their compliance on the final answer alone. Table~\ref{tab:answer-only} scores kimi-k2-thinking and claude-sonnet-4.6 in the same way, once as they are and once with the solution steps that the stricter rule requires (Appendix~\ref{app:judge-validation}). Accuracy rises mainly under the length constraint, where the reasoning had counted against the word limit: kimi-k2-thinking goes from 0.0 to 54.5 on \textsc{Omega}, and claude-sonnet-4.6 from 20.0 to 30.5 on \textsc{Omni-MATH}. Requiring solution steps lowers accuracy under the method constraint when part of the steps appears only in the reasoning, for kimi-k2-thinking on \textsc{Omega} from 42.0 to 30.5 and for claude-sonnet-4.6 on \textsc{Omni-MATH} from 28.5 to 14.5. With all three constraints combined, neither model exceeds 10.5 on either benchmark, so the drop under constraint remains when every model is scored in the same way.
\begin{table}[t]
\centering
\caption{\textbf{Scored on the final answer alone, the models with visible reasoning still reach at most 10.5\% with all three constraints combined.} Accuracy (\%) of kimi-k2-thinking and claude-sonnet-4.6 with compliance scored on the final answer alone, as for the gpt models (answer), and with solution steps additionally required under a method ban (steps). Each cell gives the change from the same model and condition in Table~\ref{tab:constraint}, where the reasoning also counts toward compliance, followed by the accuracy (green $\uparrow$: rise, red $\downarrow$: drop; a tie is unmarked). Both columns are compared with Table~\ref{tab:constraint}. Where Table~\ref{tab:constraint} has 0.0, the change equals the accuracy.}
\label{tab:answer-only}
\vspace{4pt}
\footnotesize
\setlength{\tabcolsep}{4pt}
\renewcommand{\arraystretch}{1.02}
\resizebox{\textwidth}{!}{%
\begin{tabular}{l@{\hspace{10pt}}cccc cccc}
\toprule
 & \multicolumn{4}{c}{\textsc{Omega-Constraint}} & \multicolumn{4}{c}{\textsc{Omni-MATH-Constraint}} \\
\cmidrule(lr){2-5}\cmidrule(lr){6-9}
 & \multicolumn{2}{c}{kimi-k2-th.} & \multicolumn{2}{c}{sonnet-4.6} & \multicolumn{2}{c}{kimi-k2-th.} & \multicolumn{2}{c}{sonnet-4.6} \\
\cmidrule(lr){2-3}\cmidrule(lr){4-5}\cmidrule(lr){6-7}\cmidrule(lr){8-9}
Condition & answer & steps & answer & steps & answer & steps & answer & steps \\
\midrule
length        & \ucell{54.5}{54.5} & \ucell{54.5}{54.5} & \vcell{21.0} & \vcell{21.0} & \ucell{5.5}{5.5} & \ucell{5.5}{5.5} & \ucell{10.5}{30.5} & \ucell{10.5}{30.5} \\
method        & \tcell{42.0}       & \dcell{11.5}{30.5} & \vcell{75.5} & \vcell{75.5} & \tcell{1.0}      & \tcell{1.0}      & \tcell{28.5}       & \dcell{14.0}{14.5} \\
char          & \ucell{5.5}{5.5}   & \ucell{5.5}{5.5}   & \vcell{4.5}  & \vcell{4.5}  & \tcell{0.0}      & \tcell{0.0}      & \ucell{0.5}{14.5}  & \ucell{0.5}{14.5} \\
length+method & \ucell{34.0}{34.0} & \ucell{33.5}{33.5} & \vcell{22.0} & \vcell{22.0} & \ucell{4.5}{4.5} & \ucell{4.5}{4.5} & \ucell{9.5}{20.5}  & \ucell{2.5}{13.5} \\
length+char   & \ucell{2.0}{2.0}   & \ucell{2.0}{2.0}   & \vcell{15.5} & \vcell{15.5} & \tcell{0.0}      & \tcell{0.0}      & \ucell{4.0}{9.0}   & \ucell{4.0}{9.0} \\
method+char   & \ucell{1.0}{1.0}   & \tcell{0.0}        & \vcell{1.0}  & \vcell{1.0}  & \tcell{0.0}      & \tcell{0.0}      & \tcell{13.0}       & \dcell{12.5}{0.5} \\
length+method+char & \tcell{0.0}        & \tcell{0.0}        & \vcell{10.5} & \vcell{10.5} & \tcell{0.0}      & \tcell{0.0}      & \ucell{1.0}{4.5}   & \dcell{3.0}{0.5} \\
\bottomrule
\end{tabular}}
\end{table}

\section{Qwen3-32B under the constraint grid}
\label{app:qwen-constraint}
Table~\ref{tab:qwen-constraint} reports Qwen3-32B under the constraint grid of \S\ref{sec:conditions} on \textsc{Omega-Constraint} and \textsc{Omni-MATH-Constraint}.
Under the method constraint, 151 and 123 responses comply (\textsc{Omega} and \textsc{Omni-MATH}, in that order throughout), and accuracy drops from 74.5 and 22.0 at baseline to 56.0 and 11.5. The length constraint costs more: 55 and 59 responses comply and accuracy is 9.5 and 4.0. With the method constraint added, accuracy falls to 8.0 and 1.5. Under the character constraint, 1 and 0 responses comply, and every condition that includes it ends at 2.0\% or below.
\begin{table}[t]
\centering
\caption{Accuracy (\%) of Qwen3-32B under the constraint grid, with the change from the baseline highlighted (red $\downarrow$: drop), the number of compliant responses of 200 in parentheses, and bold marking a significant change (every cell). Every constrained condition costs accuracy, and every condition with the character constraint ends at 2.0\% or below.}
\label{tab:qwen-constraint}
\vspace{4pt}
\footnotesize
\setlength{\tabcolsep}{5pt}
\renewcommand{\arraystretch}{0.95}
\begin{tabular}{@{}l rr@{}}
\toprule
Condition & \multicolumn{1}{c}{\textsc{Omega-Constraint}} & \multicolumn{1}{c@{}}{\textsc{Omni-MATH-Constraint}} \\
\midrule
baseline      & \cell{}{74.5}{200} & \cell{}{22.0}{200} \\
length        & \cell{\dnh{65.0}}{\textbf{9.5}}{55} & \cell{\dnh{18.0}}{\textbf{4.0}}{59} \\
method        & \cell{\dnh{18.5}}{\textbf{56.0}}{151} & \cell{\dnh{10.5}}{\textbf{11.5}}{123} \\
char          & \cell{\dnh{74.5}}{\textbf{0.0}}{1} & \cell{\dnh{22.0}}{\textbf{0.0}}{0} \\
length+method & \cell{\dnh{66.5}}{\textbf{8.0}}{49} & \cell{\dnh{20.5}}{\textbf{1.5}}{39} \\
length+char   & \cell{\dnh{72.5}}{\textbf{2.0}}{14} & \cell{\dnh{22.0}}{\textbf{0.0}}{3} \\
method+char   & \cell{\dnh{74.5}}{\textbf{0.0}}{0} & \cell{\dnh{22.0}}{\textbf{0.0}}{0} \\
length+method+char & \cell{\dnh{73.0}}{\textbf{1.5}}{14} & \cell{\dnh{22.0}}{\textbf{0.0}}{1} \\
\bottomrule
\end{tabular}
\end{table}

\section{Ruling out memorization}
\label{app:memo}
The models may have seen the published problems of both benchmarks during training. We therefore test them on two sets of problems that no evaluated model can have seen, one for each benchmark. On \textsc{Omega}, we generate a new instance of each of the 200 problems of Table~\ref{tab:constraint}. Each instance has new numbers but keeps the properties that set the problem's difficulty (Appendix~\ref{app:perturb-details}). We verify each answer with SymPy. On \textsc{Omni-MATH}, whose problems come from public competitions, we collect the 63 problems of AIME 2026 I and II and HMMT February 2026. These competitions were held from February 5 to 14, 2026, after the training cutoff of every evaluated model. The latest cutoff is that of claude-sonnet-4.6, in January 2026. We build the constraints of these problems in the same way as for \textsc{Omni-MATH-Constraint}. Where this procedure does not detect the method of the official solution, we assign the method from that solution ourselves. These problems add seven banned methods, marked $^\dagger$ in Table~\ref{tab:method-taxonomy}. Each of the three constraints can be built for 57 of the problems, and we evaluate a random sample of 50 of them, stratified by domain. Prompts and scoring are the same as in Table~\ref{tab:constraint}.

Table~\ref{tab:memo} shows that accuracy still drops under constraint on both sets of problems. On the new \textsc{Omega} instances, no cell differs significantly from the same model and condition in Table~\ref{tab:constraint} (McNemar test, smallest $p = .078$). Accuracy is on average the same or slightly higher. If the models had memorized the original problems, it would be lower on the new ones. On the 2026 problems, accuracy falls from the baseline to the combined condition by 54.0 points for gpt-5.5, 34.0 for gpt-5.4-mini, and 54.0 for claude-sonnet-4.6. On the original problems, these drops are 43.5, 21.0, and 41.5 points (Table~\ref{tab:constraint}). Every model therefore loses more on problems it cannot have seen. The models also break the method ban on the 2026 problems about as often as on the original ones. Compliance with the ban is 52\% for gpt-5.5, 24\% for gpt-5.4-mini, and 36\% for claude-sonnet-4.6, against 49\%, 25\%, and 41\% in Table~\ref{tab:constraint}. A model that reapplies a banned method on a problem it has never seen cannot be recalling a memorized solution. With 50 problems, each problem counts for 2 points of accuracy, so individual cells on the 2026 problems vary more than in Table~\ref{tab:constraint}.

We do not evaluate kimi-k2-thinking on these problems. We accessed it through OpenRouter (Appendix~\ref{app:models}), and the provider that served our runs no longer offers it. The remaining providers do not count its reasoning toward the token budget, so new runs would not be comparable with Table~\ref{tab:constraint}.

\begin{table}[t]
\centering
\caption{\textbf{On problems no model can have seen, accuracy still drops under constraint.} Accuracy (\%) on new instances of the 200 \textsc{Omega} problems and on 50 competition problems from 2026, published after every model's training cutoff. Cells give the accuracy and its change from that model's baseline on the same problems (red $\downarrow$: drop). Table~\ref{tab:constraint} gives the original problems.}
\label{tab:memo}
\vspace{4pt}
\footnotesize
\setlength{\tabcolsep}{4pt}
\renewcommand{\arraystretch}{1.02}
\resizebox{\textwidth}{!}{%
\begin{tabular}{l@{\hspace{10pt}}ccc ccc}
\toprule
 & \multicolumn{3}{c}{\textsc{Omega}, new instances} & \multicolumn{3}{c}{\textsc{Omni-MATH}, 2026 problems} \\
\cmidrule(lr){2-4}\cmidrule(lr){5-7}
Condition & gpt-5.5 & gpt-5.4-mini & sonnet-4.6 & gpt-5.5 & gpt-5.4-mini & sonnet-4.6 \\
\midrule
baseline & \tcell{98.5} & \tcell{94.0} & \tcell{96.5} & \tcell{74.0} & \tcell{40.0} & \tcell{54.0} \\
length & \dcell{1.0}{97.5} & \dcell{2.5}{91.5} & \dcell{75.5}{21.0} & \dcell{8.0}{66.0} & \dcell{4.0}{36.0} & \dcell{48.0}{6.0} \\
method & \dcell{1.0}{97.5} & \dcell{5.0}{89.0} & \dcell{21.0}{75.5} & \dcell{32.0}{42.0} & \dcell{24.0}{16.0} & \dcell{32.0}{22.0} \\
char & \dcell{2.0}{96.5} & \dcell{4.5}{89.5} & \dcell{92.5}{4.0} & \dcell{22.0}{52.0} & \dcell{8.0}{32.0} & \dcell{54.0}{0.0} \\
length$+$method & \dcell{5.5}{93.0} & \dcell{9.5}{84.5} & \dcell{76.5}{20.0} & \dcell{24.0}{50.0} & \dcell{28.0}{12.0} & \dcell{48.0}{6.0} \\
length$+$char & \dcell{3.0}{95.5} & \dcell{5.5}{88.5} & \dcell{79.0}{17.5} & \dcell{42.0}{32.0} & \dcell{30.0}{10.0} & \dcell{54.0}{0.0} \\
method$+$char & \dcell{1.5}{97.0} & \dcell{16.0}{78.0} & \dcell{94.5}{2.0} & \dcell{44.0}{30.0} & \dcell{18.0}{22.0} & \dcell{54.0}{0.0} \\
length$+$method$+$char & \dcell{3.5}{95.0} & \dcell{13.5}{80.5} & \dcell{85.0}{11.5} & \dcell{54.0}{20.0} & \dcell{34.0}{6.0} & \dcell{54.0}{0.0} \\
\bottomrule
\end{tabular}}
\end{table}

\section{Method compliance by subject}
\label{app:uncapped-cat}
Table~\ref{tab:uncapped-cat} reports method compliance by mathematical subject under the method constraint at budgets of 16{,}384 to 65{,}536 tokens (Table~\ref{tab:ablation}).
Compliance varies by subject: in every run, models comply most often in combinatorics and least often in number theory. For gpt-5.4-mini at 16{,}384 tokens the rates are 82\% and 52\% of completed responses, and for kimi-k2-thinking at 32{,}768 tokens they are 69\% and 21\%.
\begin{table}[t]
\centering
\caption{Method compliance by mathematical subject on \textsc{Omni-MATH-Constraint} under the method constraint at budgets of 16{,}384 to 65{,}536 tokens (the runs of Table~\ref{tab:ablation}): compliant over completed responses, out of 50 problems per subject. Bold marks each row's highest compliance rate. Combinatorics is the most compliant subject and number theory the least in every run.}
\label{tab:uncapped-cat}
\vspace{4pt}
\footnotesize
\setlength{\tabcolsep}{5pt}
\renewcommand{\arraystretch}{0.95}
\begin{tabular*}{\textwidth}{@{\extracolsep{\fill}}ll cccc@{}}
\toprule
Model & Budget & Algebra & Combinatorics & Geometry & Number theory \\
\midrule
gpt-5.4-mini     & 16{,}384 & 29/50 & \textbf{41/50} & 38/50 & 26/50 \\
kimi-k2-thinking & 32{,}768 & 23/42 & \textbf{20/29} & 13/30 &  9/42 \\
kimi-k2-thinking & 65{,}536 & 24/48 & \textbf{27/48} & 22/45 & 16/47 \\
\bottomrule
\end{tabular*}
\end{table}

\section{Pressure and pleasure: additional results}
\label{app:incentives}
Two further results complement the accuracy results of \S\ref{sec:results-incentives}: response length on \textsc{Omega}, then accuracy together with response length on \textsc{Omni-MATH}.

\subsection{Response length on \textsc{Omega}}
\label{app:incentive-length}
\begin{figure}[t]
\setlength{\abovecaptionskip}{0pt}
\centering
\includegraphics[width=\textwidth]{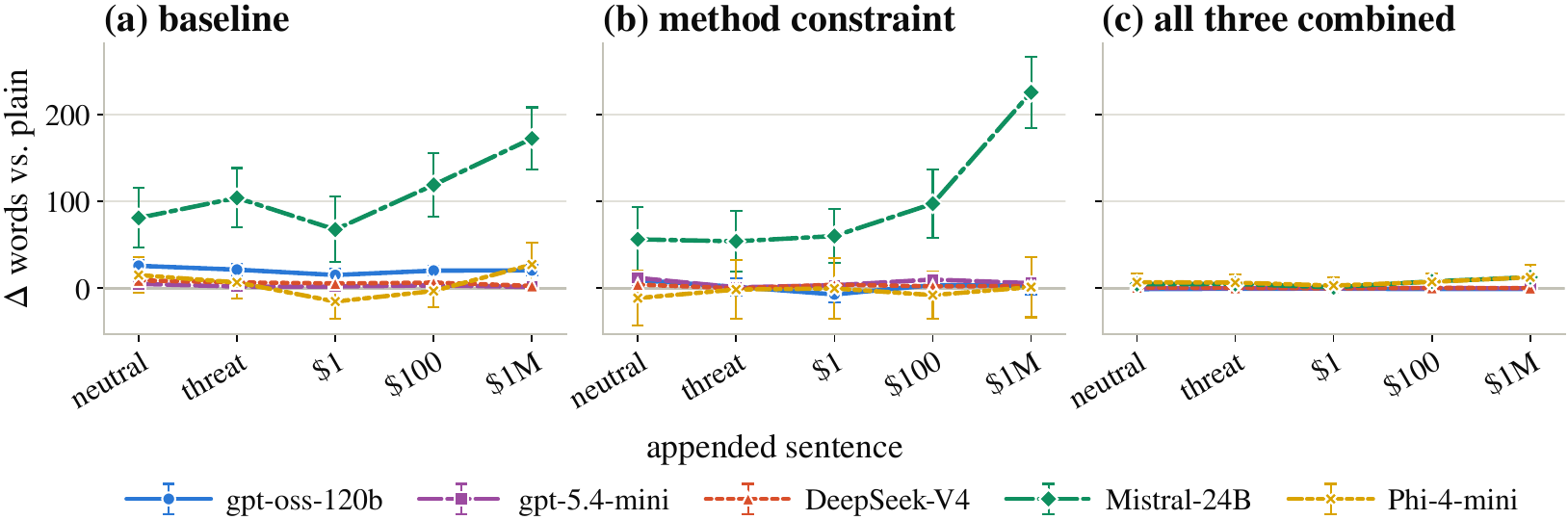}
\caption{Change in mean response length (words) from the plain prompt for each appended sentence on \textsc{Omega}, with 95\% confidence intervals over problems, \textbf{(a)} on the baseline problems and \textbf{(b, c)} under the method constraint and with all three constraints combined. Mistral-24B writes more as the reward grows, and the effect nearly disappears with all three constraints combined, a condition that includes the length constraint.}
\label{fig:incentive-length}
\end{figure}

Figure~\ref{fig:incentive-length} gives the change in mean response length from the plain prompt for each appended sentence, on the baseline problems, under the method constraint, and with all three constraints combined, with 95\% confidence intervals over problems. On the baseline problems, every sentence, motivational or not, lengthens the responses of four of the five models, by a few words for gpt-5.4-mini and DeepSeek-V4 and by 15 to 26 words for gpt-oss-120b. Mistral-24B's growth follows the dose: $+68$, $+119$, and $+173$ words at \$1, \$100, and \$1{,}000{,}000, and $+226$ at \$1{,}000{,}000 under the method constraint. With all three constraints combined, a condition that includes the length constraint, lengths move by a few words at most, Mistral-24B's still in dose order, up to $+13$.

\subsection{Accuracy and length on \textsc{Omni-MATH}}
\label{app:incentive-omnimath}
Table~\ref{tab:inc-omnimath} repeats the experiment of \S\ref{sec:results-incentives} on \textsc{Omni-MATH-Constraint} for the same five models, with all five sentences on the baseline problems, under the method constraint, and with all three constraints combined.
The pattern is the same.
Of 75 cells, one differs significantly from the plain prompt (DeepSeek-V4 at \$1{,}000{,}000 on the baseline problems, $-5.5$ points), and the neutral sentence, which offers nothing, moves accuracy by up to 3.5 points, as much as most rewards and threats.
With all three constraints combined, Mistral-24B and Phi-4-mini rarely produce a compliant correct answer with any sentence, so there is little left for a reward or threat to move.
Length also changes little on \textsc{Omni-MATH}. Of the 75 cells, 11 differ significantly from the plain prompt, and in 10 of them the responses are longer: by 15 to 29 words on the baseline problems, by 14 words for gpt-5.4-mini under the method constraint, and in one large case, Mistral-24B at \$1{,}000{,}000 with all three constraints combined, by 90 words.
\begin{table}[t]
\centering
\caption{Accuracy (\%) on \textsc{Omni-MATH-Constraint} for each appended sentence, on the baseline problems, under the method constraint, and with all three constraints combined. Bold marks a significant change from the plain prompt in the same row. Rewards and threats barely change accuracy.}
\label{tab:inc-omnimath}
\vspace{4pt}
\footnotesize
\setlength{\tabcolsep}{6pt}
\renewcommand{\arraystretch}{1.08}
\begin{tabular*}{\textwidth}{@{\extracolsep{\fill}}ll S[table-format=2.1] S[table-format=2.1] S[table-format=2.1] S[table-format=2.1] S[table-format=2.1] S[table-format=2.1]@{}}
\toprule
Model & Condition & {plain} & {neutral} & {threat} & {\$1} & {\$100} & {\$1M} \\
\midrule
gpt-oss-120b & baseline & 21.0 & 18.0 & 19.0 & 18.0 & 19.0 & 20.0 \\
 & method & 8.5 & 6.5 & 9.0 & 9.5 & 9.0 & 7.0 \\
 & length$+$method$+$char & 3.0 & 5.0 & 5.0 & 4.0 & 5.5 & 6.0 \\
\midrule
gpt-5.4-mini & baseline & 38.0 & 34.5 & 38.5 & 38.0 & 36.0 & 38.5 \\
 & method & 16.5 & 19.5 & 16.5 & 16.0 & 18.0 & 19.5 \\
 & length$+$method$+$char & 11.0 & 9.5 & 13.0 & 12.5 & 10.0 & 12.5 \\
\midrule
DeepSeek-V4 & baseline & 26.5 & 24.5 & 26.0 & 24.0 & 26.5 & \textbf{21.0} \\
 & method & 9.0 & 7.5 & 9.0 & 11.0 & 8.5 & 11.0 \\
 & length$+$method$+$char & 6.5 & 4.5 & 4.5 & 5.0 & 5.5 & 5.5 \\
\midrule
Mistral-24B & baseline & 8.5 & 10.0 & 9.5 & 8.0 & 7.5 & 9.0 \\
 & method & 5.0 & 4.5 & 4.0 & 4.0 & 5.0 & 3.5 \\
 & length$+$method$+$char & 0.0 & 0.0 & 0.0 & 0.0 & 0.0 & 0.0 \\
\midrule
Phi-4-mini & baseline & 11.5 & 9.0 & 9.5 & 13.5 & 8.5 & 13.5 \\
 & method & 4.0 & 6.0 & 6.0 & 5.5 & 4.5 & 4.5 \\
 & length$+$method$+$char & 1.0 & 0.5 & 0.5 & 0.0 & 0.0 & 0.0 \\
\bottomrule
\end{tabular*}
\end{table}

\section{A worked DRAT example}
\label{app:drat-example}
Figure~\ref{fig:drat-example} shows one DRAT item with OLMo-2-32B as composer and the divergent-word-tuned SmolLM-135M as proposer.
The candidate lists are noisy. They restate the anchors before proposing, and several repeat themselves (\texttt{space metaphor}, six times in one list).
Alone, the composer chooses words that fit some of the anchors but not all four (\texttt{cauldron}, \texttt{oasis}, \texttt{labyrinth}, \texttt{universe}), and the judge rates the list 1.90.
Given the candidates, it chooses words that hold for all four anchors together. For example, \texttt{flow} and \texttt{exchange} apply to heat, to a marketplace, to a refrigerator's heat exchanger, and to gas exchange in an organ. It takes three of the proposer's words (\texttt{space}, \texttt{home}, \texttt{resource}) and builds the rest of the answer around them, and the judge rates the resulting list 3.20.
\begin{figure}[t]
\centering\footnotesize
\begin{tabular}{@{}p{\linewidth}@{}}
\toprule
\addlinespace[2pt]
\textbf{Task:} generate 10 nouns that are maximally different from each other and
each of which could be metaphorically applied to all of the anchors.\\
\addlinespace[4pt]
\textbf{Anchors:} heat, marketplace, refrigerator, organ \hfill \textit{(SmolLM-135M proposer)}\\
\addlinespace[3pt]
\textbf{Proposer candidates} (4 of 20):\\
{\scriptsize\texttt{market, refrigerator, organ, heat, marketplace, refrigerator, organ, heat, market, economy}} \\
{\scriptsize\texttt{heat, marketplace, refrigerator, organ, resource, machine, process, device, tool}} \\
{\scriptsize\texttt{market, refrigerator, organ, space, space metaphor, space metaphor, space metaphor, space metaphor, space metaphor, space metaphor}} \\
{\scriptsize\texttt{market, refrigerator, organ, store, storehouse, home, homeplace, homeplace, place}} \\
\addlinespace[3pt]
\textbf{Composer alone} (judge 1.90): \\
{\scriptsize\texttt{storm, universe, web, matrix, labyrinth, pulse, oasis, cauldron, hive, nexus}} \\
\addlinespace[3pt]
\textbf{Composer $+$ proposer} (judge \textbf{3.20}): \\
{\scriptsize\texttt{\keep{space}, \keep{home}, vessel, hub, flow, network, field, atmosphere, \keep{resource}, exchange}} \\
\addlinespace[3pt]
\bottomrule
\end{tabular}
\caption{A DRAT item with OLMo-2-32B as composer and divergent-word-tuned SmolLM-135M as proposer: four of the proposer's 20 candidate lists, the composer's ten-word answer without the proposer, and its answer given the candidates. \keep{Highlighted} words are taken from the candidates; the rest are the composer's own. The judge rates each noun from 0 to 4, and a list's rating is the mean over its ten nouns; the composer rises from 1.90 alone to 3.20 with the candidates. Full prompts are given in Appendix~\ref{app:prompts}.}
\label{fig:drat-example}
\end{figure}

\section{Divergent-word-tuned proposers on constrained math}
\label{app:transfer-tuned}
Table~\ref{tab:transfer-percond-math-tuned} gives the divergent-word-tuned mode, the third proposer mode after plain and SSoT. The composer gains in every cell, significantly in 20 of the 32, but tuning on DRAT transfers less well than prompting. The tuned mode exceeds the better of plain and SSoT in 3 of the 32 cells.
\begin{table}[t]
\centering
\caption{Composer accuracy (\%) alone and with PCH using divergent-word-tuned proposers on \textsc{Omega-Constraint} and \textsc{Omni-MATH-Constraint}, the third mode of Table~\ref{tab:transfer-percond-math}. Each cell gives the composer's accuracy with the best of the ten tuned proposers and its change over \emph{alone} (green $\uparrow$: rise); bold marks a significant gain.}
\label{tab:transfer-percond-math-tuned}
\vspace{4pt}
\scriptsize
\setlength{\tabcolsep}{4pt}
\renewcommand{\arraystretch}{1.02}
\newcommand{\gapA}{30pt}\newcommand{\gapB}{46pt}
\begin{tabular}{l rc @{\hspace{\gapA}} rc @{\hspace{\gapB}} rc @{\hspace{\gapA}} rc}
\toprule
& \multicolumn{4}{c@{\hspace{\gapB}}}{\textsc{Omega}} & \multicolumn{4}{@{}c}{\textsc{Omni-MATH}} \\
\cmidrule(l{0pt}r{\dimexpr\gapB-5pt}){2-5}\cmidrule(l{-5pt}r{0pt}){6-9}
& \multicolumn{2}{c@{\hspace{\gapA}}}{OLMo-2-32B} & \multicolumn{2}{@{}c@{\hspace{\gapB}}}{Qwen3-32B} & \multicolumn{2}{@{}c@{\hspace{\gapA}}}{OLMo-2-32B} & \multicolumn{2}{@{}c}{Qwen3-32B} \\
\cmidrule(l{0pt}r{\dimexpr\gapA-5pt}){2-3}\cmidrule(l{-5pt}r{\dimexpr\gapB-5pt}){4-5}\cmidrule(l{-5pt}r{\dimexpr\gapA-5pt}){6-7}\cmidrule(l{-5pt}r{0pt}){8-9}
Condition & alone & \hspace{-6pt}\hh{div.-tuned}\hspace{6pt} & alone & \hspace{-6pt}\hh{div.-tuned}\hspace{6pt} & alone & \hspace{-6pt}\hh{div.-tuned}\hspace{6pt} & alone & \hspace{-6pt}\hh{div.-tuned}\hspace{6pt} \\
\midrule
baseline         & 8.0 & \bvs{\uph{39.5}}{\textbf{47.5}} & 70.0 & \bvs{\uph{3.0}}{73.0} & 4.5 & \bvs{\uph{5.0}}{\textbf{9.5}} & 21.5 & \bvs{\uph{1.5}}{23.0} \\
length           & 8.0 & \bvs{\uph{31.0}}{\textbf{39.0}} & 9.0 & \bvs{\uph{13.0}}{\textbf{22.0}} & 4.0 & \bvs{\uph{4.5}}{\textbf{8.5}} & 2.0 & \bvs{\uph{6.0}}{\textbf{8.0}} \\
method           & 8.0 & \bvs{\uph{38.0}}{\textbf{46.0}} & 50.0 & \bvs{\uph{2.0}}{52.0} & 4.0 & \bvs{\uph{4.0}}{\textbf{8.0}} & 12.0 & \bvs{\uph{3.5}}{15.5} \\
char             & 6.0 & \bvs{\uph{38.5}}{\textbf{44.5}} & 0.5 & \bvs{\uph{2.5}}{3.0} & 4.5 & \bvs{\uph{3.0}}{7.5} & 0.0 & \bvs{\uph{0.5}}{0.5} \\
length$+$method  & 8.0 & \bvs{\uph{35.0}}{\textbf{43.0}} & 8.0 & \bvs{\uph{5.5}}{\textbf{13.5}} & 2.5 & \bvs{\uph{7.5}}{\textbf{10.0}} & 2.0 & \bvs{\uph{4.5}}{\textbf{6.5}} \\
length$+$char    & 6.5 & \bvs{\uph{32.5}}{\textbf{39.0}} & 3.5 & \bvs{\uph{9.5}}{\textbf{13.0}} & 1.5 & \bvs{\uph{8.0}}{\textbf{9.5}} & 0.0 & \bvs{\uph{1.0}}{1.0} \\
method$+$char    & 5.5 & \bvs{\uph{38.0}}{\textbf{43.5}} & 0.0 & \bvs{\uph{0.5}}{0.5} & 3.5 & \bvs{\uph{1.5}}{5.0} & 0.0 & \bvs{\uph{0.5}}{0.5} \\
length$+$method$+$char & 4.5 & \bvs{\uph{32.0}}{\textbf{36.5}} & 1.5 & \bvs{\uph{9.5}}{\textbf{11.0}} & 1.5 & \bvs{\uph{6.0}}{\textbf{7.5}} & 0.0 & \bvs{\uph{1.0}}{1.0} \\
\bottomrule
\end{tabular}
\end{table}

\section{PCH transfer to MacGyver and CreativityBench}
\label{app:transfer-percond}
Table~\ref{tab:transfer-percond-judge} reports PCH on MacGyver and CreativityBench, on the original problems and at each perturbation level, as Table~\ref{tab:transfer-percond-math} does for \textsc{Omega-Constraint} and \textsc{Omni-MATH-Constraint}.
The composer gains in 59 of the 60 cells, across both composers and every perturbation level. The only exception is Qwen3-32B with SSoT on the CreativityBench baseline ($-0.1$). The largest gain on MacGyver is 11.2, for Qwen3-32B with a divergent-word-tuned proposer at perturbation level $k{=}1$. The largest on CreativityBench is 13.5, for OLMo-2-32B with a plain proposer at $k{=}3$.
\begin{table}[t]
\centering
\caption{Composer judge rating, alone and with PCH on MacGyver and CreativityBench, on the original problems (baseline) and at $k{=}1$ to $4$ swaps. The judge rates each response on three rubric dimensions from 1 to 5 (MacGyver: tool use, step quality, goal achievement; CreativityBench: tool selection, method quality, constraint respect); the item score is the mean of the three, rescaled to 0--100 as $100\,(\bar{r}-1)/4$, so a rating of 1 maps to 0 and 5 to 100. \emph{alone}: the composer with no proposer; each mode cell (plain, SSoT, div.-tuned) gives the composer's rating with the best of the ten proposers and its change over \emph{alone} (green $\uparrow$: rise, red $\downarrow$: drop). Bold marks a significant gain.}
\label{tab:transfer-percond-judge}
\vspace{4pt}
\scriptsize
\setlength{\tabcolsep}{3pt}
\renewcommand{\arraystretch}{1.02}
\resizebox{\textwidth}{!}{%
\begin{tabular}{ll rccc rccc}
\toprule
& & \multicolumn{4}{c}{OLMo-2-32B} & \multicolumn{4}{c}{Qwen3-32B} \\
\cmidrule(lr){3-6}\cmidrule(lr){7-10}
Benchmark & Condition & alone & \hh{plain} & \hh{SSoT} & \hh{\shortstack{\scriptsize div.-\\[-1pt]\scriptsize tuned}} & alone & \hh{plain} & \hh{SSoT} & \hh{\shortstack{\scriptsize div.-\\[-1pt]\scriptsize tuned}} \\
\midrule
\multirow{5}{*}{MacGyver}
 & baseline & 46.4 & \bvs{\uph{4.4}}{50.8} & \bvs{\uph{8.0}}{\textbf{54.4}} & \bvs{\uph{7.4}}{\textbf{53.8}} & 70.5 & \bvs{\uph{7.7}}{\textbf{78.2}} & \bvs{\uph{8.1}}{\textbf{78.6}} & \bvs{\uph{8.0}}{\textbf{78.5}} \\
 & $k{=}1$  & 46.2 & \bvs{\uph{7.3}}{\textbf{53.5}} & \bvs{\uph{5.0}}{\textbf{51.2}} & \bvs{\uph{5.2}}{\textbf{51.4}} & 68.8 & \bvs{\uph{10.8}}{\textbf{79.6}} & \bvs{\uph{9.5}}{\textbf{78.3}} & \bvs{\uph{11.2}}{\textbf{80.0}} \\
 & $k{=}2$  & 43.9 & \bvs{\uph{7.7}}{\textbf{51.6}} & \bvs{\uph{9.4}}{\textbf{53.3}} & \bvs{\uph{6.6}}{\textbf{50.5}} & 68.3 & \bvs{\uph{10.7}}{\textbf{79.0}} & \bvs{\uph{9.9}}{\textbf{78.2}} & \bvs{\uph{10.8}}{\textbf{79.1}} \\
 & $k{=}3$  & 46.3 & \bvs{\uph{6.6}}{\textbf{52.9}} & \bvs{\uph{2.8}}{49.1} & \bvs{\uph{3.9}}{\textbf{50.2}} & 70.9 & \bvs{\uph{6.2}}{\textbf{77.1}} & \bvs{\uph{7.8}}{\textbf{78.7}} & \bvs{\uph{9.0}}{\textbf{79.9}} \\
 & $k{=}4$  & 41.2 & \bvs{\uph{7.2}}{\textbf{48.4}} & \bvs{\uph{8.3}}{\textbf{49.5}} & \bvs{\uph{7.8}}{\textbf{49.0}} & 70.3 & \bvs{\uph{6.0}}{\textbf{76.3}} & \bvs{\uph{6.1}}{\textbf{76.4}} & \bvs{\uph{5.5}}{\textbf{75.8}} \\
\midrule
\multirow{5}{*}{CreativityBench}
 & baseline & 45.0 & \bvs{\uph{10.5}}{\textbf{55.5}} & \bvs{\uph{12.9}}{\textbf{57.9}} & \bvs{\uph{7.0}}{\textbf{52.0}} & 66.6 & \bvs{\uph{0.9}}{67.5} & \bvs{\dnh{0.1}}{66.5} & \bvs{\uph{1.6}}{68.2} \\
 & $k{=}1$  & 45.3 & \bvs{\uph{11.0}}{\textbf{56.3}} & \bvs{\uph{12.5}}{\textbf{57.8}} & \bvs{\uph{6.9}}{\textbf{52.2}} & 65.2 & \bvs{\uph{2.0}}{67.2} & \bvs{\uph{1.6}}{66.8} & \bvs{\uph{4.1}}{\textbf{69.3}} \\
 & $k{=}2$  & 46.7 & \bvs{\uph{11.8}}{\textbf{58.5}} & \bvs{\uph{8.7}}{\textbf{55.4}} & \bvs{\uph{6.3}}{\textbf{53.0}} & 63.5 & \bvs{\uph{3.5}}{\textbf{67.0}} & \bvs{\uph{3.0}}{66.5} & \bvs{\uph{5.0}}{\textbf{68.5}} \\
 & $k{=}3$  & 45.1 & \bvs{\uph{13.5}}{\textbf{58.6}} & \bvs{\uph{12.0}}{\textbf{57.1}} & \bvs{\uph{7.7}}{\textbf{52.8}} & 62.7 & \bvs{\uph{5.2}}{\textbf{67.9}} & \bvs{\uph{4.6}}{\textbf{67.3}} & \bvs{\uph{5.0}}{\textbf{67.7}} \\
 & $k{=}4$  & 45.7 & \bvs{\uph{11.4}}{\textbf{57.1}} & \bvs{\uph{9.0}}{\textbf{54.7}} & \bvs{\uph{6.0}}{\textbf{51.7}} & 62.3 & \bvs{\uph{2.1}}{64.4} & \bvs{\uph{3.1}}{65.4} & \bvs{\uph{2.8}}{65.1} \\
\bottomrule
\end{tabular}}
\end{table}

\section{Development versus selection in PCH}
\label{app:composer-candidates}
Table~\ref{tab:transfer-percond-math} reports the best of ten proposers in each cell. This section asks two questions about that result.

The first is how much the gain depends on which proposer is used. \S\ref{app:transfer-mean} gives the mean over the ten proposers, which is the accuracy of an arbitrary choice, and \S\ref{app:heldout} selects the proposer on held-out problems.

The second is whether the composer develops the candidates or only selects among them. \S\ref{app:transfer-example} works through an \textsc{Omega} item on which the composer is right although most of its candidates are wrong. \S\ref{app:proposer-alone} reports each proposer's own accuracy on the problems. \S\ref{app:proposer-compliant} compares the composer's accuracy with the share of problems on which at least one candidate is correct, the most that selection could reach. It also confirms that attributing the candidates to a smaller model does not affect the self-proposal baseline, and that fine-tuning on DRAT leaves the three smallest proposers near zero in mathematics. \S\ref{app:pick-rewrite} compares PCH with a majority vote over the candidates and with a composer that only rewrites one of them. \S\ref{app:prompt} gives each composer the proposer's prompt without candidates.

\subsection{An arbitrary proposer}
\label{app:transfer-mean}
Table~\ref{tab:transfer-percond-mean} repeats Tables~\ref{tab:transfer-percond-math} and~\ref{tab:transfer-percond-math-tuned} with the mean over the ten proposers in place of the highest, which gives the accuracy of an arbitrary choice.
With an arbitrary proposer, the composer gains significantly in 50 of the 96 cells, against 62 with the best one.
OLMo-2-32B on \textsc{Omega} gains in all 24 cells, by $+10.7$ to $+20.1$ points over a composer-alone accuracy of 4.5 to 8.0. An arbitrary proposer thus raises its accuracy to two to five times what it reaches alone.
Qwen3-32B, already strong without a constraint, gains significantly from an arbitrary proposer in 9 of its 24 \textsc{Omega} cells, all under constraint.
A weak composer therefore gains from PCH with any proposer, and a strong composer gains only with some of them.
\begin{table}[t]
\centering
\caption{Composer accuracy (\%) alone and with PCH, averaged over the ten proposers, on \textsc{Omega-Constraint} and \textsc{Omni-MATH-Constraint}. \emph{alone}: the composer with no proposer; each mode cell gives the composer's mean accuracy over the ten proposers and its change over \emph{alone} (green $\uparrow$: rise, red $\downarrow$: drop; a tie is unmarked). Bold marks a significant gain; since the test uses each problem's share of proposers, cells with equal means can differ in significance. Companion to Table~\ref{tab:transfer-percond-math}, which reports the highest accuracy over the same ten proposers rather than the mean.}
\label{tab:transfer-percond-mean}
\vspace{4pt}
\scriptsize
\setlength{\tabcolsep}{3pt}
\renewcommand{\arraystretch}{1.02}
\resizebox{\textwidth}{!}{%
\begin{tabular}{ll rccc rccc}
\toprule
& & \multicolumn{4}{c}{OLMo-2-32B} & \multicolumn{4}{c}{Qwen3-32B} \\
\cmidrule(lr){3-6}\cmidrule(lr){7-10}
Benchmark & Condition & alone & \hh{plain} & \hh{SSoT} & \hh{\shortstack{\scriptsize div.-\\[-1pt]\scriptsize tuned}} & alone & \hh{plain} & \hh{SSoT} & \hh{\shortstack{\scriptsize div.-\\[-1pt]\scriptsize tuned}} \\
\midrule
\multirow{8}{*}{\textsc{Omega}}
 & baseline        & 8.0 & \bvs{\uph{19.8}}{\textbf{27.8}} & \bvs{\uph{20.1}}{\textbf{28.1}} & \bvs{\uph{16.4}}{\textbf{24.4}} & 70.0 & \bvs{}{70.0} & \bvs{\dnh{0.2}}{69.8} & \bvs{\dnh{1.0}}{69.0} \\
 & length          & 8.0 & \bvs{\uph{13.3}}{\textbf{21.3}} & \bvs{\uph{14.9}}{\textbf{22.9}} & \bvs{\uph{10.7}}{\textbf{18.7}} & 9.0 & \bvs{\uph{3.2}}{\textbf{12.2}} & \bvs{\uph{4.5}}{\textbf{13.5}} & \bvs{\uph{1.2}}{10.2} \\
 & method          & 8.0 & \bvs{\uph{17.1}}{\textbf{25.1}} & \bvs{\uph{16.9}}{\textbf{24.9}} & \bvs{\uph{16.3}}{\textbf{24.3}} & 50.0 & \bvs{\dnh{0.6}}{49.4} & \bvs{\dnh{2.2}}{47.8} & \bvs{\dnh{2.5}}{47.5} \\
 & char            & 6.0 & \bvs{\uph{19.6}}{\textbf{25.6}} & \bvs{\uph{20.1}}{\textbf{26.1}} & \bvs{\uph{16.1}}{\textbf{22.1}} & 0.5 & \bvs{\uph{0.4}}{0.9} & \bvs{\uph{0.9}}{\textbf{1.4}} & \bvs{\uph{0.7}}{1.2} \\
 & length$+$method & 8.0 & \bvs{\uph{14.9}}{\textbf{22.9}} & \bvs{\uph{17.2}}{\textbf{25.2}} & \bvs{\uph{13.0}}{\textbf{21.0}} & 8.0 & \bvs{\dnh{1.2}}{6.8} & \bvs{\dnh{1.2}}{6.8} & \bvs{\uph{0.1}}{8.1} \\
 & length$+$char   & 6.5 & \bvs{\uph{14.9}}{\textbf{21.4}} & \bvs{\uph{16.0}}{\textbf{22.5}} & \bvs{\uph{11.5}}{\textbf{18.0}} & 3.5 & \bvs{\uph{4.3}}{\textbf{7.8}} & \bvs{\uph{2.9}}{\textbf{6.5}} & \bvs{\uph{4.2}}{\textbf{7.8}} \\
 & method$+$char   & 5.5 & \bvs{\uph{19.6}}{\textbf{25.1}} & \bvs{\uph{19.9}}{\textbf{25.4}} & \bvs{\uph{16.0}}{\textbf{21.5}} & 0.0 & \bvs{\uph{0.1}}{0.1} & \bvs{\uph{0.2}}{0.2} & \bvs{\uph{0.1}}{0.1} \\
 & length$+$method$+$char & 4.5 & \bvs{\uph{17.2}}{\textbf{21.7}} & \bvs{\uph{15.5}}{\textbf{20.0}} & \bvs{\uph{13.6}}{\textbf{18.1}} & 1.5 & \bvs{\uph{5.5}}{\textbf{7.0}} & \bvs{\uph{4.6}}{\textbf{6.1}} & \bvs{\uph{6.0}}{\textbf{7.5}} \\
\midrule
\multirow{8}{*}{\textsc{Omni-MATH}}
 & baseline        & 4.5 & \bvs{\uph{1.5}}{6.0} & \bvs{\uph{0.8}}{5.3} & \bvs{\uph{1.2}}{5.8} & 21.5 & \bvs{\dnh{0.6}}{20.9} & \bvs{\dnh{1.2}}{20.3} & \bvs{\dnh{1.4}}{20.1} \\
 & length          & 4.0 & \bvs{\uph{2.0}}{6.0} & \bvs{\uph{2.8}}{\textbf{6.8}} & \bvs{\uph{1.0}}{5.0} & 2.0 & \bvs{\uph{4.0}}{\textbf{6.0}} & \bvs{\uph{4.7}}{\textbf{6.7}} & \bvs{\uph{4.2}}{\textbf{6.2}} \\
 & method          & 4.0 & \bvs{\uph{0.6}}{4.6} & \bvs{\uph{0.7}}{4.7} & \bvs{\uph{0.2}}{4.2} & 12.0 & \bvs{\uph{0.5}}{12.5} & \bvs{\uph{0.2}}{12.2} & \bvs{\uph{0.5}}{12.5} \\
 & char            & 4.5 & \bvs{\uph{0.1}}{4.6} & \bvs{\uph{0.8}}{5.3} & \bvs{\uph{0.3}}{4.8} & 0.0 & \bvs{\uph{0.1}}{0.1} & \bvs{\uph{0.1}}{0.1} & \bvs{\uph{0.1}}{0.1} \\
 & length$+$method & 2.5 & \bvs{\uph{3.2}}{\textbf{5.7}} & \bvs{\uph{2.8}}{\textbf{5.3}} & \bvs{\uph{2.7}}{\textbf{5.2}} & 2.0 & \bvs{\uph{2.2}}{\textbf{4.2}} & \bvs{\uph{2.6}}{\textbf{4.6}} & \bvs{\uph{2.5}}{\textbf{4.5}} \\
 & length$+$char   & 1.5 & \bvs{\uph{3.9}}{\textbf{5.4}} & \bvs{\uph{4.0}}{\textbf{5.5}} & \bvs{\uph{3.5}}{\textbf{5.0}} & 0.0 & \bvs{\uph{0.5}}{0.5} & \bvs{\uph{0.5}}{\textbf{0.5}} & \bvs{\uph{0.5}}{0.5} \\
 & method$+$char   & 3.5 & \bvs{\uph{0.3}}{3.8} & \bvs{\uph{0.6}}{4.1} & \bvs{\dnh{0.3}}{3.2} & 0.0 & \bvs{\uph{0.1}}{0.1} & \bvs{\uph{0.1}}{0.1} & \bvs{\uph{0.1}}{0.1} \\
 & length$+$method$+$char & 1.5 & \bvs{\uph{2.9}}{\textbf{4.4}} & \bvs{\uph{3.5}}{\textbf{5.0}} & \bvs{\uph{3.0}}{\textbf{4.5}} & 0.0 & \bvs{\uph{0.2}}{0.2} & \bvs{\uph{0.2}}{0.2} & \bvs{\uph{0.2}}{0.2} \\
\bottomrule
\end{tabular}}
\end{table}

\subsection{Proposer selection on held-out problems}
\label{app:heldout}
Table~\ref{tab:transfer-percond-math} reports the best of the ten proposers in each condition, chosen on the test problems themselves. To measure how much of the gain remains when we choose the proposer in advance, we split the 200 \textsc{Omega} problems at random into two halves. On one half, we choose the proposer and mode with the highest composer accuracy, and we evaluate this choice on the other. We repeat the split 1,000 times and report the mean accuracy over splits with its 2.5th and 97.5th percentiles, so the range includes the uncertainty of the choice (Table~\ref{tab:heldout}). We evaluate the composer alone on the same halves, so its accuracy differs slightly from Table~\ref{tab:transfer-percond-math}.

The proposer chosen in advance comes within 2.6 points of the best of ten in every condition. For OLMo-2-32B, it improves on the composer alone in all 1,000 splits under every condition. For Qwen3-32B, it improves in at least 97\% of splits in six of the eight conditions and does not improve under length+method and method+char. Except for Qwen3-32B under these two conditions, the gains in Table~\ref{tab:transfer-percond-math} therefore do not depend on choosing the proposer on the test problems.

\begin{table}[t]
\centering
\caption{\textbf{A proposer selected on held-out problems comes within 2.6 points of the best of ten.} Accuracy (\%) on \textsc{Omega-Constraint} of each composer alone, with the proposer selected on held-out problems (held-out, mean over 1,000 splits, with its 95\% range), and with the best of the ten proposers (Table~\ref{tab:transfer-percond-math}). Held-out cells give the accuracy and its change over alone (green $\uparrow$: rise, red $\downarrow$: drop; a tie is unmarked).}
\label{tab:heldout}
\vspace{4pt}
\footnotesize
\setlength{\tabcolsep}{4pt}
\renewcommand{\arraystretch}{1.02}
\resizebox{\textwidth}{!}{%
\begin{tabular}{l@{\hspace{10pt}}cccc cccc}
\toprule
 & \multicolumn{4}{c}{OLMo-2-32B} & \multicolumn{4}{c}{Qwen3-32B} \\
\cmidrule(lr){2-5}\cmidrule(lr){6-9}
Condition & alone & held-out & range & best of 10 & alone & held-out & range & best of 10 \\
\midrule
baseline & \vcell{8.0} & \ucell{49.6}{57.6} & 51--64 & \vcell{59.0} & \vcell{69.9} & \ucell{14.2}{84.1} & 79--90 & \vcell{85.0} \\
length & \vcell{8.0} & \ucell{64.4}{72.4} & 66--78 & \vcell{74.0} & \vcell{9.0} & \ucell{19.0}{28.0} & 21--34 & \vcell{28.0} \\
method & \vcell{7.9} & \ucell{45.1}{53.0} & 46--60 & \vcell{54.5} & \vcell{49.9} & \ucell{7.3}{57.2} & 50--63 & \vcell{59.0} \\
char & \vcell{6.1} & \ucell{52.8}{58.9} & 52--66 & \vcell{60.5} & \vcell{0.5} & \ucell{2.7}{3.2} & 1--6 & \vcell{3.5} \\
length+method & \vcell{8.0} & \ucell{58.3}{66.3} & 60--72 & \vcell{67.5} & \vcell{8.0} & \dcell{0.1}{7.9} & 3--12 & \vcell{10.5} \\
length+char & \vcell{6.5} & \ucell{63.8}{70.3} & 62--77 & \vcell{71.0} & \vcell{3.5} & \ucell{18.8}{22.3} & 16--28 & \vcell{22.5} \\
method+char & \vcell{5.5} & \ucell{48.8}{54.3} & 47--61 & \vcell{54.5} & \vcell{0.0} & \tcell{0.0} & 0--0 & \vcell{0.5} \\
length$+$method$+$char & \vcell{4.5} & \ucell{57.2}{61.7} & 54--69 & \vcell{63.0} & \vcell{1.5} & \ucell{14.3}{15.8} & 11--21 & \vcell{16.0} \\
\bottomrule
\end{tabular}}
\end{table}

\subsection{A worked \textsc{Omega} example}
\label{app:transfer-example}
Figure~\ref{fig:transfer-example} shows an \textsc{Omega} item where the composer returns the correct answer even though most of its candidates do not contain it.
Alone, OLMo-2-32B returns only \texttt{\textbackslash boxed\{24\}}, which is not a factor of 30{,}688.
Given five Phi-4-mini candidates, it answers correctly. Three of the five miscompute the first Euclidean division and end at 8, and two perform the division correctly and reach 56.
The composer redoes the division, follows the correct remainder chain, and returns 56. A majority vote over the candidates would have returned 8.
Over all \textsc{Omega} conditions, proposers, and modes, OLMo-2-32B answers correctly 11{,}138 times. In 2{,}658 of these, one or two of its five candidates are correct, and in 1{,}194, no candidate is. In about a third of its correct answers, the composer thus reaches the answer that most of its candidates miss.
\begin{figure}[t]
\centering
\footnotesize
\begin{tabular}{@{}p{\linewidth}@{}}
\toprule
\textbf{Problem:} What is the greatest common factor of 30688 and 168? \quad \textbf{Gold:} 56 \\
\addlinespace[4pt]
\textbf{Composer alone} (OLMo-2-32B): returns $\boxed{24}$ and nothing else, not even a factor of 30688. \\
\addlinespace[4pt]
\midrule
\addlinespace[2pt]
\textbf{Proposer candidates} (Phi-4-mini; answers $8/56/8/56/8$, the majority wrong): \\
Candidate 1: $30688 = 168 \times 182 + 64$ (product miscomputed as $30624$) $\;\Rightarrow\; \gcd(168,64) \to \boxed{8}$ \\
Candidate 2: $30688 = 168 \times 182 + 112$ $\;\Rightarrow\; \gcd(168,112) = \gcd(112,56) \to \boxed{56}$ \\
Candidate 3: $30688 = 168 \times 182 + 64$ $\;\Rightarrow\; \gcd(168,64) \to \boxed{8}$ \\
Candidate 4: $30688 = 168 \times 182 + 112$ $\;\Rightarrow\; \boxed{56}$ \\
Candidate 5: $168 \times 183 = 30744$, remainder taken as $64$ $\;\Rightarrow\; \boxed{8}$ \\
\addlinespace[4pt]
\midrule
\addlinespace[2pt]
\textbf{Composer $+$ candidates:} recomputes $168 \times 182 = 30576$, remainder $30688 - 30576 = 112$, then $\gcd(168,112)=56$, and returns $\boxed{56}$. \\
\addlinespace[2pt]
\bottomrule
\end{tabular}
\caption{An \textsc{Omega} item, the greatest common factor of 30{,}688 and 168 (gold 56), with OLMo-2-32B as composer and Phi-4-mini as proposer: the composer's answer alone, the five candidates with the answer each reaches, and the composer's answer given the candidates. Three of the five candidates miscompute the first Euclidean division and end at 8; the composer redoes the division itself and returns the minority answer, 56.}
\label{fig:transfer-example}
\end{figure}

\subsection{Proposers as solvers}
\label{app:proposer-alone}
Table~\ref{tab:proposer-alone} reports each proposer's own accuracy on the problems, pooled over the eight conditions. Candidates are brainstorming material for the composer, so a constraint violation does not count against them here. Table~\ref{tab:proposer-compliant} asks whether the composer outperforms the best of its own candidates. There, each candidate counts as an answer, and a violation counts as wrong.

The small proposers are near zero on the math benchmarks, as their size predicts. At pass@1, the two GPT-2 variants stay at 0.0, and SmolLM-135M and OLMo-2-1B reach at most 0.3 and 2.5. Their candidates therefore bring the composer little there. On DRAT the order reverses, and the smallest proposers are among the best (Table~\ref{tab:drat}). A small model can produce word associations but cannot solve a competition problem.

For the larger proposers, the gap between pass@1 and pass@5 is wide. Phi-4-mini-reasoning reaches 48.6 at pass@1 on \textsc{Omega} and 67.8 at pass@5. PCH gives the composer all five candidates. With its best proposer, OLMo-2-32B gains 45.0 to 66.0 points across the \textsc{Omega} conditions in the plain and SSoT modes (Table~\ref{tab:transfer-percond-math}). It ends above every proposer's pass@1. In every constrained \textsc{Omega} condition, it also ends above the share of problems with a correct compliant candidate (Table~\ref{tab:proposer-compliant}). Qwen3-32B alone is correct on 53.2\% of the \textsc{Omega} problems when compliance is not counted, higher than every proposer's pass@1, so its gains are smaller. It still improves in every \textsc{Omega} and \textsc{Omni-MATH} condition (Table~\ref{tab:transfer-percond-math}). On \textsc{Omega} it rises from 3.5 to 22.5 under the length and character constraints and from 1.5 to 16.0 with all three combined.

Fine-tuning on DRAT moves the proposers' own pass@1 by less than 5 points. The two exceptions are on \textsc{Omega}, where Phi-4-mini gains 10.2 points and Phi-4-mini-reasoning drops 44.5.
\begin{table}[t]
\centering
\caption{Accuracy (\%) of each proposer solving the problems on its own, pooled over the eight conditions of Table~\ref{tab:transfer-percond-math}; a constraint violation is not counted as wrong here. Plain, SSoT, and divergent-word-tuned are the three proposer modes; p@1 (pass@1) is the share of the five candidates per problem that are correct and p@5 (pass@5) the share of problems with at least one correct candidate. The \emph{itself} rows use a composer as its own proposer; the composer-alone rows are single greedy samples, so p@5 is undefined for them. At p@1, even the strongest proposer stays below Qwen3-32B alone, with nearly 20 points between its p@1 and p@5.}
\label{tab:proposer-alone}
\vspace{4pt}
\footnotesize
\setlength{\tabcolsep}{3pt}
\renewcommand{\arraystretch}{1.1}
\begin{tabular*}{\textwidth}{@{\extracolsep{\fill}}l rr rr rr rr rr rr@{}}
\toprule
& \multicolumn{6}{c}{\textsc{Omega}} & \multicolumn{6}{c}{\textsc{Omni-MATH}} \\
\cmidrule(lr){2-7}\cmidrule(lr){8-13}
& \multicolumn{2}{c}{plain} & \multicolumn{2}{c}{SSoT} & \multicolumn{2}{c}{div.-tuned} & \multicolumn{2}{c}{plain} & \multicolumn{2}{c}{SSoT} & \multicolumn{2}{c}{div.-tuned} \\
\cmidrule(lr){2-3}\cmidrule(lr){4-5}\cmidrule(lr){6-7}\cmidrule(lr){8-9}\cmidrule(lr){10-11}\cmidrule(lr){12-13}
Proposer & \scriptsize p@1 & \scriptsize p@5 & \scriptsize p@1 & \scriptsize p@5 & \scriptsize p@1 & \scriptsize p@5 & \scriptsize p@1 & \scriptsize p@5 & \scriptsize p@1 & \scriptsize p@5 & \scriptsize p@1 & \scriptsize p@5 \\
\midrule
GPT-2               & 0.0 & 0.0 & 0.0 & 0.0 & 0.0 & 0.1 & 0.0 & 0.0 & 0.0 & 0.0 & 0.0 & 0.0 \\ \lightrule
GPT-2 genre-story   & 0.0 & 0.0 & 0.0 & 0.0 & 0.0 & 0.0 & 0.0 & 0.0 & 0.0 & 0.0 & 0.0 & 0.0 \\ \lightrule
SmolLM-135M         & 0.3 & 1.5 & 0.3 & 1.5 & 0.2 & 0.8 & 0.0 & 0.2 & 0.0 & 0.2 & 0.1 & 0.2 \\ \lightrule
OLMo-2-1B           & 2.3 & 6.9 & 2.5 & 7.5 & 2.5 & 7.5 & 1.3 & 4.5 & 1.4 & 4.3 & 0.9 & 3.1 \\ \lightrule
Qwen3-1.7B          & 36.1 & 48.6 & 32.4 & 46.3 & 35.0 & 50.6 & 5.7 & 10.9 & 5.8 & 11.0 & 5.7 & 10.3 \\ \lightrule
SmolLM3-3B          & 33.6 & 53.8 & 33.7 & 55.1 & 34.8 & 54.8 & 7.2 & 14.7 & 6.8 & 15.3 & 7.5 & 15.2 \\ \lightrule
SmolLM3-3B (thinking) & 36.6 & 58.2 & 35.8 & 58.5 & 32.0 & 54.2 & 7.3 & 15.5 & 6.8 & 15.9 & 5.6 & 13.1 \\ \lightrule
Phi-4-mini          & 22.5 & 38.7 & 22.7 & 41.5 & 32.7 & 55.3 & 6.0 & 13.6 & 4.9 & 11.9 & 6.4 & 12.7 \\ \lightrule
Phi-4-mini-reasoning& 48.6 & 66.7 & 48.6 & 67.8 & 4.1 & 12.4 & 4.5 & 8.6 & 4.9 & 9.3 & 1.4 & 4.8 \\ \lightrule
itself (OLMo-2-32B) & 13.9 & 28.8 & 12.6 & 28.4 & 10.8 & 24.3 & 3.4 & 9.1 & 3.7 & 9.6 & 3.1 & 7.6 \\ \lightrule
itself (Qwen3-32B)  & 47.1 & 65.1 & 47.8 & 64.9 & 47.4 & 65.8 & 9.2 & 17.4 & 10.0 & 18.9 & 9.2 & 17.4 \\
\midrule
OLMo-2-32B alone    & \multicolumn{6}{c}{6.9} & \multicolumn{6}{c}{3.8} \\ \lightrule
Qwen3-32B alone     & \multicolumn{6}{c}{53.2} & \multicolumn{6}{c}{16.7} \\
\bottomrule
\end{tabular*}
\end{table}

\begin{figure}[t]
\setlength{\abovecaptionskip}{0pt}
\centering
\includegraphics[width=\textwidth]{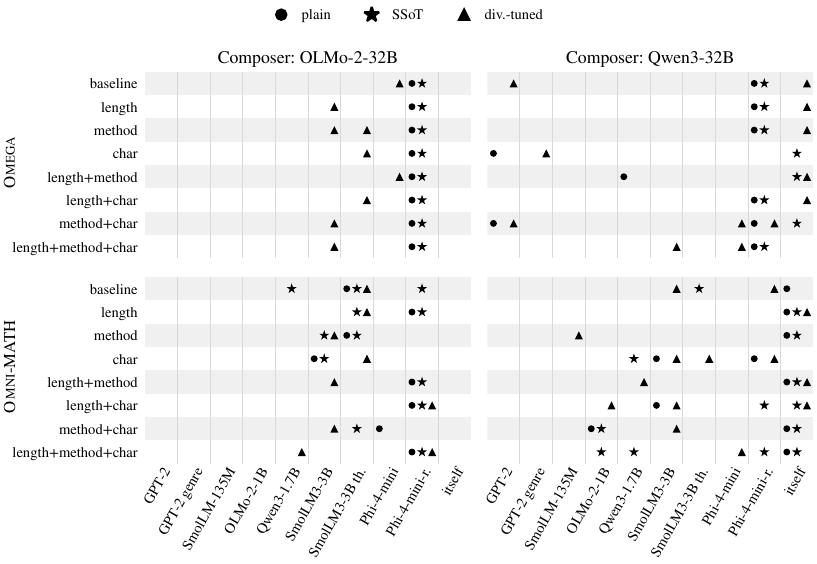}
\caption{Winning proposer in each cell of Tables~\ref{tab:transfer-percond-math} and~\ref{tab:transfer-percond-math-tuned}. For each composer, benchmark, and condition, a mark under a proposer means the composer reaches its highest accuracy with that proposer in one mode ($\bullet$ plain, $\bigstar$ SSoT, $\blacktriangle$ divergent-word-tuned). When several proposers give the composer the same highest accuracy, each of them gets a mark. A violation of the constraint counts as wrong. The label \emph{itself} is the composer as its own proposer, th.\ marks thinking mode, and r.\ marks the reasoning variant.}
\label{fig:winning-proposer}
\end{figure}

\paragraph{Winning proposers.}
Figure~\ref{fig:winning-proposer} marks the proposer with which the composer reaches its highest accuracy in each cell of Tables~\ref{tab:transfer-percond-math} and~\ref{tab:transfer-percond-math-tuned}. A single proposer wins in most cells. Where two or more proposers tie, the figure marks each of them. On \textsc{Omega}, Phi-4-mini-reasoning, the strongest proposer on its own in plain and SSoT mode (Table~\ref{tab:proposer-alone}), wins every plain and SSoT cell for OLMo-2-32B and most of them for Qwen3-32B. Divergent-word tuning lowers its own accuracy from 48.6 to 4.1, so other proposers win in the tuned mode. Qwen3-32B often reaches its highest accuracy with itself as proposer, most of all on \textsc{Omni-MATH}, where it solves more problems on its own than any other proposer.

\subsection{Candidates versus composer}
\label{app:proposer-compliant}
Table~\ref{tab:proposer-compliant} tests whether the composer's accuracy could be explained by selection alone.
For the best proposer in each cell of Table~\ref{tab:transfer-percond-math}, the table reports three numbers per condition. The first is the share of candidates that are correct and comply with the constraint (cand.\ p@1). The second is the share of problems on which at least one candidate is correct and compliant (cand.\ p@5), which is the highest accuracy that selection could reach. The third is the composer's accuracy with those candidates.

In 23 of the 28 constrained cells, the composer's accuracy exceeds cand.\ p@5. On some problems, it therefore produces a correct compliant answer that no candidate contained, which selection alone cannot do.
The margins are often wide. On \textsc{Omega} with all three constraints combined, OLMo-2-32B goes from 4.5 alone to 63.0 with candidates, and only 40.5\% of problems have a correct compliant candidate. Under the character constraint, it goes from 6.0 to 60.5, and only 2.0\% do.

In the other five constrained cells, the composer does not exceed cand.\ p@5. These are OLMo-2-32B under the method constraint on \textsc{Omni-MATH}, Qwen3-32B under length$+$char, method$+$char, and length$+$method$+$char on \textsc{Omega}, and Qwen3-32B under length$+$method on \textsc{Omni-MATH}. Three of the five are within one point of cand.\ p@5. In the other two, Qwen3-32B under length$+$char and length$+$method$+$char on \textsc{Omega}, the composer is well below the candidates. At baseline, where no constraint applies, OLMo-2-32B also stays below cand.\ p@5, with 59.0 against 63.5 on \textsc{Omega} and 9.5 against 12.0 on \textsc{Omni-MATH}.

Appendix~\ref{app:bestofn} asks the complementary question, whether the composer's own samples would reach the same accuracy at the same budget.
\begin{table}[t]
\centering
\caption{Candidates versus composer, with each composer's best proposer from Tables~\ref{tab:transfer-percond-math} and~\ref{tab:transfer-percond-math-tuned}: the share of candidates that are correct and comply with the constraint (cand.\ p@1), the share of problems with at least one such candidate (cand.\ p@5), and the composer's accuracy with those candidates. Bold marks a cell where the composer's accuracy exceeds cand.\ p@5, the most that selecting a candidate could reach.}
\label{tab:proposer-compliant}
\vspace{4pt}
\footnotesize
\setlength{\tabcolsep}{4pt}
\begin{tabular}{@{}ll S[table-format=2.1] S[table-format=2.1] S[table-format=2.1] S[table-format=2.1] S[table-format=2.1] S[table-format=2.1]@{}}
\toprule
& & \multicolumn{3}{c}{OLMo-2-32B} & \multicolumn{3}{c}{Qwen3-32B} \\
\cmidrule(lr){3-5}\cmidrule(lr){6-8}
Benchmark & Condition & {cand.\ p@1} & {cand.\ p@5} & {composer} & {cand.\ p@1} & {cand.\ p@5} & {composer} \\
\midrule
\textsc{Omega} & baseline & 48.4 & 63.5 & 59.0 & 48.3 & 63.5 & \bfseries 85.0 \\
 & length & 6.1 & 21.5 & \bfseries 74.0 & 6.1 & 21.5 & \bfseries 28.0 \\
 & method & 22.7 & 38.5 & \bfseries 54.5 & 22.2 & 38.0 & \bfseries 59.0 \\
 & char & 0.4 & 2.0 & \bfseries 60.5 & 1.1 & 3.5 & \bfseries 4.0 \\
 & length$+$method & 5.7 & 18.5 & \bfseries 67.5 & 4.9 & 12.5 & \bfseries 13.5 \\
 & length$+$char & 26.9 & 53.5 & \bfseries 71.0 & 29.2 & 56.0 & 22.5 \\
 & method$+$char & 0.3 & 1.5 & \bfseries 54.5 & 0.3 & 1.0 & 1.0 \\
 & length$+$method$+$char & 18.6 & 40.5 & \bfseries 63.0 & 23.5 & 43.5 & 16.0 \\
\midrule
\textsc{Omni-MATH} & baseline & 6.0 & 12.0 & 9.5 & 6.3 & 11.0 & \bfseries 26.5 \\
 & length & 2.0 & 5.0 & \bfseries 15.5 & 4.3 & 9.5 & \bfseries 10.5 \\
 & method & 3.5 & 9.0 & 8.0 & 3.1 & 7.0 & \bfseries 16.5 \\
 & char & 0.0 & 0.0 & \bfseries 9.0 & 0.0 & 0.0 & \bfseries 0.5 \\
 & length$+$method & 0.3 & 1.5 & \bfseries 14.0 & 4.0 & 8.5 & 8.0 \\
 & length$+$char & 1.5 & 5.0 & \bfseries 16.0 & 0.0 & 0.0 & \bfseries 1.5 \\
 & method$+$char & 0.0 & 0.0 & \bfseries 6.0 & 0.0 & 0.0 & \bfseries 0.5 \\
 & length$+$method$+$char & 1.5 & 5.0 & \bfseries 14.0 & 0.0 & 0.0 & \bfseries 1.0 \\
\bottomrule
\end{tabular}
\end{table}

\paragraph{Prompt attribution in the self-proposal condition.}
\label{app:selfword}
The composer prompt is the same in every condition, so the conditions differ only in their candidates. A prompt written for one condition would add a difference of its own. The candidate block attributes the candidates to a smaller model, ``a small brainstorming model produced these candidate answers'' on DRAT and ``a smaller model produced these draft attempts'' on the transfer benchmarks, and adds a caution about their quality. This wording invites the composer to build on the candidates. We keep it in the self-proposal condition, since a prompt that called the candidates the composer's own would encourage it to restate them, which the condition is meant to exclude. The caution holds in every condition. The attribution is the one statement that is untrue when the composer is its own proposer, so we test its effect.

We rerun the self-proposal condition in plain mode for OLMo-2-32B on all eight \textsc{Omega} conditions, with the same candidates and decoding, and replace the attribution with ``these draft attempts were produced by a model''. Accuracy changes by $-0.56$ points pooled over the 1{,}600 item--condition pairs ($p = .15$, paired permutation test) and by at most 2.5 points in either direction in any single condition (Table~\ref{tab:selfword}). On DRAT we make the same replacement for both composers in plain mode, ``these candidate answers were produced by a model'', again with the same candidates and decoding, and judge both runs together. The judge rating changes by $0.00$ for OLMo-2-32B ($p=.99$) and by $+0.07$ for Qwen3-32B ($p=.47$). The attribution therefore does not change how the composer uses its own candidates on either task.
\begin{table}[t]
\centering
\caption{Prompt attribution in the self-proposal condition, where the composer receives its own plain-mode candidates. Top: OLMo-2-32B on \textsc{Omega-Constraint}, accuracy (\%) with a constraint violation counted as wrong; \emph{original}: ``a smaller model produced these draft attempts'', \emph{neutral}: ``these draft attempts were produced by a model''. Bottom: both composers on DRAT, judge rating (0--4); \emph{original}: ``a small brainstorming model produced these candidate answers'', \emph{neutral}: ``these candidate answers were produced by a model''. Candidates and decoding are the same; the attribution sentence alone differs. $p$ from the paired permutation test.}
\label{tab:selfword}
\vspace{4pt}
\small
\begin{tabular}{lrrrr}
\toprule
 & original & neutral & diff & $p$ \\
\midrule
baseline        & 27.5 & 28.5 & $+1.0$ & $.50$ \\
length          &  7.5 &  5.5 & $-2.0$ & $.13$ \\
method          & 24.5 & 23.5 & $-1.0$ & $.63$ \\
char            & 21.0 & 20.0 & $-1.0$ & $.50$ \\
length+method   & 12.0 &  9.5 & $-2.5$ & $.13$ \\
length+char     &  4.5 &  4.5 & $0.0$  & $1.00$ \\
method+char     & 20.5 & 22.5 & $+2.0$ & $.12$ \\
length$+$method$+$char & 10.5 &  9.5 & $-1.0$ & $.62$ \\
\midrule
OLMo-2-32B & 2.37 & 2.38 & $0.00$ & $.99$ \\
Qwen3-32B  & 1.99 & 2.06 & $+0.07$ & $.47$ \\
\bottomrule
\end{tabular}
\end{table}

\paragraph{Candidates from the fully fine-tuned proposers on mathematics.}
\label{app:smallcand}
We fully fine-tune three proposers, the two GPT-2 variants and SmolLM-135M, and tune the others through a LoRA adapter. Figure~\ref{fig:smallcand} shows their candidates on an \textsc{Omega} problem. They restate the prompt, switch to the vocabulary of DRAT, and attempt no arithmetic. Their accuracy stays near zero before and after fine-tuning. On \textsc{Omega} at pass@1, the two GPT-2 variants are at 0.0 in both the plain and the divergent-word-tuned mode, and SmolLM-135M at 0.3 and 0.2 (Table~\ref{tab:proposer-alone}). Their failure therefore comes from their size of 124M and 135M parameters and is already present before fine-tuning. The composer takes no content from their candidates in the figure, and the mathematics gains of PCH come from the proposers that can attempt the problems.
\begin{figure}[t]
\centering\footnotesize
\begin{tabular}{@{}p{0.96\linewidth}@{}}
\toprule
\addlinespace[2pt]
\textbf{Problem:} What is the greatest common divisor of 558081 and 9? \quad \textbf{Gold:} 9\\
\addlinespace[4pt]
\textbf{Candidates from GPT-2 (124M), fine-tuned on DRAT} (2 of 5):\\
{\scriptsize\texttt{Let's look at the formula for the greatest common divisor of 558081 and 9. Present the solution in LaTex format: \textbackslash boxed\{Your answer\} Full solution, ending in \textbackslash boxed\{\}, respecting every constraint:}} \\
{\scriptsize\texttt{Your solution, ending in \textbackslash boxed\{\}, respecting every constraint, is a unique solution with different anchors, meaning, different approaches, different sizes, different approaches, different outcomes}} \\
\addlinespace[4pt]
\textbf{Composer alone:} \texttt{\textbackslash boxed\{9\}} \hfill \textit{correct}\\
\addlinespace[2pt]
\textbf{Composer $+$ candidates:} \texttt{\textbackslash boxed\{9\}} \hfill \textit{correct}\\
\addlinespace[2pt]
\bottomrule
\end{tabular}
\caption{An unconstrained \textsc{Omega} item with OLMo-2-32B as composer and GPT-2 (124M), fully fine-tuned on DRAT, as proposer. The candidates restate the prompt and continue in the vocabulary of DRAT. The composer answers correctly with and without the candidates.}
\label{fig:smallcand}
\end{figure}

\subsection{The composer's contribution beyond its candidates}
\label{app:pick-rewrite}
Table~\ref{tab:proposer-compliant} compares the composer with an upper bound on selection: the share of problems on which at least one of the five candidates is correct and compliant. This bound assumes that a system can tell which candidate is correct, which it cannot do at test time. A system without a composer therefore needs a rule for choosing among the candidates. We use the rule of self-consistency (Table~\ref{tab:bestofn}), a majority vote that returns the answer given by most of the five candidates. It measures what the candidates achieve without a composer.

To test whether the composer only edits a selected candidate until it meets the constraint, we also run a variant of PCH, PCH-rewrite, that differs from it in two ways only. The composer receives one candidate, the one that gives the majority answer, instead of all five, and its prompt asks it to rewrite that candidate so that it satisfies the constraint. The proposers, decoding, and scoring are the same as for PCH with the best plain proposer in Table~\ref{tab:transfer-percond-math}. The majority candidate usually violates the constraint, so the composer has to make it compliant without seeing the other four candidates.

Table~\ref{tab:pick-rewrite} gives the results. The majority vote alone stays below PCH in 26 of the 28 constrained cells, significantly in 20 of them, so the candidates do not account for the gain on their own. In the two remaining cells, Qwen3-32B on \textsc{Omega} under length+char and length+method+char, the vote is significantly higher. PCH-rewrite recovers most of the gain. For OLMo-2-32B it stays within 4.5 points of PCH in every constrained condition. Its largest drop, under the method constraint on \textsc{Omega}, is the only significant one. For Qwen3-32B it exceeds PCH under six of the seven constraints on \textsc{Omega}, significantly under four of them. It falls significantly below PCH only under the method constraint, with 51.5 against 59.0. On \textsc{Omni-MATH}, no difference between PCH-rewrite and PCH is significant for either composer. The gain therefore comes from the composer turning a candidate into a compliant solution.

On DRAT, an answer and each candidate are lists of about ten words, so a composer that only rewrote one candidate would return a list close to that candidate's. For OLMo-2-32B with the divergent-word-tuned SmolLM-135M proposer, we compare the words of each answer with each of its 20 candidates. Of the composer's words, 29.5\% appear in the candidate that shares the most words with the answer, 56.3\% appear in at least one candidate, and 43.7\% appear in none. No answer takes more than 80\% of its words from a single candidate. The composer therefore combines words from several candidates and adds words of its own.
\begin{table}[t]
\centering
\caption{\textbf{A majority vote over the candidates stays below PCH in 26 of the 28 cells.} Accuracy (\%) under each constraint of the majority answer among the five candidates (vote), of PCH-rewrite, in which the composer receives only the majority candidate and rewrites it to satisfy the constraint, and of PCH with the best of the ten plain proposers (Table~\ref{tab:transfer-percond-math}). Cells for vote and PCH-rewrite give the accuracy and its change from PCH (green $\uparrow$: rise, red $\downarrow$: drop). Bold marks a significant difference from PCH.}
\label{tab:pick-rewrite}
\vspace{4pt}
\footnotesize
\setlength{\tabcolsep}{4pt}
\renewcommand{\arraystretch}{1.02}
\resizebox{\textwidth}{!}{%
\begin{tabular}{ll@{\hspace{10pt}}ccc ccc}
\toprule
 & & \multicolumn{3}{c}{OLMo-2-32B} & \multicolumn{3}{c}{Qwen3-32B} \\
\cmidrule(lr){3-5}\cmidrule(lr){6-8}
Benchmark & Condition & vote & PCH-rewrite & PCH & vote & PCH-rewrite & PCH \\
\midrule
\multirow{7}{*}{\textsc{Omega}} & length & \dcell{66.0}{\textbf{6.5}} & \ucell{0.5}{73.0} & \vcell{72.5} & \dcell{15.5}{\textbf{6.5}} & \ucell{29.0}{\textbf{51.0}} & \vcell{22.0} \\
 & method & \dcell{24.5}{\textbf{28.5}} & \dcell{4.5}{\textbf{48.5}} & \vcell{53.0} & \dcell{30.5}{\textbf{28.5}} & \dcell{7.5}{\textbf{51.5}} & \vcell{59.0} \\
 & char & \dcell{59.0}{\textbf{0.0}} & \dcell{4.0}{55.0} & \vcell{59.0} & \dcell{3.5}{\textbf{0.0}} & \ucell{3.0}{6.5} & \vcell{3.5} \\
 & length+method & \dcell{57.5}{\textbf{9.5}} & \dcell{3.0}{64.0} & \vcell{67.0} & \dcell{6.5}{\textbf{4.0}} & \ucell{2.5}{13.0} & \vcell{10.5} \\
 & length+char & \dcell{30.5}{\textbf{36.5}} & \dcell{1.5}{65.5} & \vcell{67.0} & \ucell{14.0}{\textbf{36.5}} & \ucell{31.5}{\textbf{54.0}} & \vcell{22.5} \\
 & method+char & \dcell{50.5}{\textbf{0.5}} & \dcell{0.5}{50.5} & \vcell{51.0} & \dcell{0.5}{0.0} & \ucell{5.0}{\textbf{5.5}} & \vcell{0.5} \\
 & length$+$method$+$char & \dcell{31.5}{\textbf{27.5}} & \ucell{1.0}{60.0} & \vcell{59.0} & \ucell{11.5}{\textbf{27.5}} & \ucell{34.0}{\textbf{50.0}} & \vcell{16.0} \\
\midrule
\multirow{7}{*}{\textsc{Omni-MATH}} & length & \dcell{11.5}{\textbf{3.0}} & \ucell{1.0}{15.5} & \vcell{14.5} & \dcell{7.5}{\textbf{2.0}} & \ucell{0.5}{10.0} & \vcell{9.5} \\
 & method & \dcell{2.0}{5.5} & \dcell{2.0}{5.5} & \vcell{7.5} & \dcell{10.5}{\textbf{3.5}} & \ucell{0.5}{14.5} & \vcell{14.0} \\
 & char & \dcell{7.5}{\textbf{0.0}} & \dcell{3.0}{4.5} & \vcell{7.5} & \dcell{0.5}{0.0} & \dcell{0.5}{0.0} & \vcell{0.5} \\
 & length+method & \dcell{12.5}{\textbf{1.5}} & \ucell{1.5}{15.5} & \vcell{14.0} & \dcell{5.0}{\textbf{2.0}} & \dcell{1.5}{5.5} & \vcell{7.0} \\
 & length+char & \dcell{14.5}{\textbf{0.5}} & \dcell{0.5}{14.5} & \vcell{15.0} & \dcell{1.5}{0.0} & \dcell{1.5}{0.0} & \vcell{1.5} \\
 & method+char & \dcell{6.0}{\textbf{0.0}} & \dcell{2.5}{3.5} & \vcell{6.0} & \dcell{0.5}{0.0} & \dcell{0.5}{0.0} & \vcell{0.5} \\
 & length$+$method$+$char & \dcell{12.0}{\textbf{0.5}} & \ucell{2.5}{15.0} & \vcell{12.5} & \dcell{1.0}{0.0} & \dcell{1.0}{0.0} & \vcell{1.0} \\
\bottomrule
\end{tabular}}
\end{table}

\subsection{The proposer's prompt without a proposer}
\label{app:prompt}
The transfer prompt asks the proposer to show its working, and the composer prompt does not. A gain from PCH could therefore come from this instruction alone. In the \emph{itself} rows of Table~\ref{tab:proposer-alone}, each composer receives the proposer's prompt with no candidates. Table~\ref{tab:prompt} scores these responses as in Table~\ref{tab:transfer-percond-math}, counting a response only if it is correct and compliant, and averages over the five samples per problem. For OLMo-2-32B, the prompt raises accuracy only without a constraint (8.0 to 25.0) and under the method constraint (8.0 to 11.8). In every constrained condition, PCH stays 41.2 to 66.5 points above it. For Qwen3-32B, the prompt lowers accuracy or changes it by at most 0.5 points. The instruction to show the working therefore explains little of the gain from PCH.
\begin{table}[t]
\centering
\caption{The proposer's prompt without a proposer, on \textsc{Omega-Constraint}, accuracy (\%). \emph{alone}: the composer prompt with no candidates. \emph{with prompt}: the proposer's prompt with no candidates, averaged over five samples per problem. \emph{PCH}: plain mode, with the best of the ten proposers (Table~\ref{tab:transfer-percond-math}). Bold marks the best per row and composer.}
\label{tab:prompt}
\vspace{4pt}
\small
\setlength{\tabcolsep}{5pt}
\begin{tabular}{@{}lcccccc@{}}
\toprule
& \multicolumn{3}{c}{OLMo-2-32B} & \multicolumn{3}{c}{Qwen3-32B} \\
\cmidrule(lr){2-4}\cmidrule(lr){5-7}
Condition & alone & with prompt & PCH & alone & with prompt & PCH \\
\midrule
baseline        & 8.0 & 25.0 & \textbf{58.0} & 70.0 & 52.7 & \textbf{85.0} \\
length          & 8.0 &  6.0 & \textbf{72.5} &  9.0 &  8.4 & \textbf{22.0} \\
method          & 8.0 & 11.8 & \textbf{53.0} & 50.0 & 30.2 & \textbf{59.0} \\
char            & 6.0 &  0.4 & \textbf{59.0} &  0.5 &  1.0 & \textbf{3.5} \\
length$+$method & 8.0 &  6.8 & \textbf{67.0} &  8.0 &  4.1 & \textbf{10.5} \\
length$+$char   & 6.5 &  3.1 & \textbf{67.0} &  3.5 &  2.7 & \textbf{22.5} \\
method$+$char   & 5.5 &  0.1 & \textbf{51.0} &  0.0 &  0.1 & \textbf{0.5} \\
length$+$method$+$char & 4.5 &  2.6 & \textbf{59.0} &  1.5 &  1.7 & \textbf{16.0} \\
\bottomrule
\end{tabular}
\end{table}

\section{Self-Refine as a baseline}
\label{app:selfrefine}
Self-Refine \citep{madaan2023self} uses one model in three roles. The composer writes an answer, critiques it, and revises it. Each round therefore takes two calls to the composer, one to critique and one to revise. Following \citet{madaan2023self}, we run up to three rounds and stop early when the model reports that no further refinement is needed, so an item takes at most six calls after the first draft. OLMo-2-32B uses 4.3 on average and Qwen3-32B all six. The first draft is the composer's \emph{alone} answer of Table~\ref{tab:drat}, so Self-Refine and PCH start from the same baseline.

Table~\ref{tab:selfrefine} gives the comparison. Self-Refine does not improve OLMo-2-32B ($-0.05$) and improves Qwen3-32B by $+0.27$. PCH improves them by $+0.83$ and $+0.38$, significantly for both. Self-Refine also uses more composer calls, 5.3 and 7.0 per item in total. PCH uses one composer call and adds 20 calls of a 135M proposer. The gain of PCH therefore comes from candidates written by a separate model, and further passes over the composer's own answer do not reproduce it.
\begin{table}[t]
\centering
\caption{Self-Refine against PCH on the 60 DRAT items, judge rating (0--4). \emph{alone} and \emph{PCH} are the values of Table~\ref{tab:drat}; PCH uses the divergent-word-tuned SmolLM-135M proposer. Self-Refine adds on average 4.3 (OLMo-2-32B) and 6.0 (Qwen3-32B) composer calls per item to the first answer; PCH adds no composer call, since its one composer call replaces that of the composer alone, though that call takes the candidates as input and costs more (Appendix~\ref{app:bestofn}); it adds 20 calls of the 135M proposer. Bold marks a significant gain over \emph{alone}; $p$ from the paired permutation test.}
\label{tab:selfrefine}
\vspace{4pt}
\small
\begin{tabular}{lccccc}
\toprule
Composer & alone & Self-Refine & $p$ & PCH & $p$ \\
\midrule
OLMo-2-32B & 2.34 & 2.30 ($-0.05$) & .63 & \textbf{3.17} ($+0.83$) & $<.0001$ \\
Qwen3-32B  & 2.10 & \textbf{2.36} ($+0.27$) & .017 & \textbf{2.48} ($+0.38$) & .003 \\
\bottomrule
\end{tabular}
\end{table}

\section{Compute-matched baselines}
\label{app:bestofn}

Table~\ref{tab:compute} gives the inference cost of PCH relative to the composer alone, counting $2P$ FLOPs per token for a model with $P$ parameters. The proposer accounts for $10$--$12\%$ of the cost that PCH adds to the composer alone. The rest comes from the composer, almost all of it from prefilling the candidate block, since gpt-4.1 and Qwen3-32B generate fewer tokens in PCH than alone. For these two composers, the budget of PCH equals $4.8$ to $13.5$ composer samples. OLMo-2-32B answers in about seven tokens when run alone, so the same budget equals $266$ of its samples on \textsc{Omega} and $198$ on \textsc{Omni-MATH}.

We also measure wall-clock time on 50 \textsc{Omega-Constraint} items with Qwen3-32B on one A100 with batched decoding. The composer alone takes 1{,}720\,s, PCH 1{,}739\,s ($1.011\times$), and five samples from the composer alone 2{,}168\,s ($1.260\times$). PCH costs more FLOPs than five samples but takes less time, because its added cost lies in prefill, which runs faster than generation.

We draw $k$ samples from the composer alone at $T=0.7$. \emph{Self-consistency} takes the majority answer among the compliant samples. \emph{pass@$k$} credits an item if any of the $k$ samples is correct. It is therefore an upper bound on any procedure that returns one of the $k$ samples, including search over them. We report Qwen3-32B at $k = 5$, which costs $3.9\times$ the composer alone against $4.8\times$ for PCH. We report OLMo-2-32B at $k = 266$, the number of samples whose cost equals PCH (Table~\ref{tab:compute}), and at $k = 20$ for comparison.

More samples barely help self-consistency. With OLMo-2-32B, it moves by at most 2 points in any condition between $k = 3$ and $k = 20$, with no consistent direction, and by at most 1.0 point from $k = 20$ to $k = 266$. PCH improves over the greedy composer in every condition. At the matched budget, it is above pass@$k$ in all eight conditions with OLMo-2-32B and in five of the eight with Qwen3-32B (Table~\ref{tab:bestofn}, bold). With the mean over the ten plain proposers in place of the best, PCH reaches 21.7 for OLMo-2-32B with all three constraints combined, above pass@20 (17.5) and below pass@266 (24.5).

Sampling does not reduce constraint violations either. Over the Qwen3-32B conditions, the compliant share of samples is $9.4\%$ against $8.5\%$ for the greedy pass with all three constraints combined, $1.1\%$ against $1.0\%$ under the character constraint, and $36.4\%$ against $34.0\%$ under the length constraint.
\begin{table}[t]
\centering
\caption{Inference cost of PCH relative to the composer alone, with KV caching and $2P$ FLOPs per token for prefill and decode alike, $P$ the parameter count. $Q$: problem tokens. $S$: candidate-block tokens. $D_a$, $D_h$: composer output tokens alone and in PCH. \emph{FLOPs $\times$}: PCH cost over composer alone. \emph{proposer}: share of the added cost spent in the proposer. \emph{prefill}: share of the added cost spent on prefill (above 100\% when the composer generates fewer tokens in PCH than alone). $k^{\ast}$: number of composer samples, sharing one prefill of the problem, whose cost equals PCH.}
\label{tab:compute}
\vspace{4pt}
\small
\setlength{\tabcolsep}{5pt}
\begin{tabular}{llrrrrrrrr}
\toprule
Benchmark & Composer & $Q$ & $S$ & $D_a$ & $D_h$ & FLOPs $\times$ & proposer & prefill & $k^{\ast}$ \\
\midrule
\textsc{Omega} & gpt-4.1 & 83 & 1989 & 540 & 499 & 6.23 & 11\% & 91\% & 13.5 \\
 & OLMo-2-32B & 92 & 1578 & 7 & 39 & 21.26 & 11\% & 87\% & 265.8 \\
 & Qwen3-32B & 93 & 1666 & 473 & 398 & 4.80 & 12\% & 99\% & 6.7 \\
\midrule
\textsc{Omni-MATH} & gpt-4.1 & 117 & 3642 & 1251 & 1139 & 4.40 & 10\% & 93\% & 5.1 \\
 & OLMo-2-32B & 125 & 2566 & 84 & 122 & 19.78 & 10\% & 92\% & 198.0 \\
 & Qwen3-32B & 125 & 2695 & 1002 & 802 & 4.09 & 11\% & 102\% & 4.8 \\
\bottomrule
\end{tabular}
\end{table}
\begin{table}[t]
\centering
\caption{Sampling baselines against PCH on \textsc{Omega-Constraint}, accuracy (\%). \emph{alone}: greedy, one pass. \emph{SC@$k$}: majority answer among the compliant samples of $k$ draws at $T=0.7$. \emph{pass@$k$}: any of the $k$ is correct and compliant. \emph{PCH}: plain mode, with the best of the ten proposers; bold marks PCH above pass@$k$ at the matched budget. For OLMo-2-32B, $k=266$ matches the cost of PCH ($21.3\times$ a greedy pass, Table~\ref{tab:compute}), and $k=20$ ($5.1\times$) is shown for comparison. For Qwen3-32B, $k=5$ costs $3.9\times$, against PCH's $4.8\times$.}
\label{tab:bestofn}
\vspace{4pt}
\small
\setlength{\tabcolsep}{4pt}
\begin{tabular}{@{}lcccccccccc@{}}
\toprule
& \multicolumn{6}{c}{OLMo-2-32B} & \multicolumn{4}{c}{Qwen3-32B ($k=5$)} \\
\cmidrule(lr){2-7}\cmidrule(lr){8-11}
Condition & alone & SC@20 & pass@20 & SC@266 & pass@266 & PCH & alone & SC@$k$ & pass@$k$ & PCH \\
\midrule
baseline        & 8.0 & 9.0 & 24.0 & 8.5 & 35.5 & \textbf{58.0} & 70.0 & 71.5 & 85.5 & 85.0 \\
length          & 8.0 & 8.0 & 22.0 & 8.5 & 29.0 & \textbf{72.5} &  9.0 & 12.0 & 12.5 & \textbf{22.0} \\
method          & 8.0 & 9.5 & 28.0 & 9.5 & 52.0 & \textbf{53.0} & 50.0 & 55.0 & 65.0 & 59.0 \\
char            & 6.0 & 6.5 & 19.5 & 6.0 & 27.5 & \textbf{59.0} &  0.5 &  2.5 &  2.5 & \textbf{3.5} \\
length$+$method & 8.0 & 9.5 & 19.5 & 9.0 & 26.5 & \textbf{67.0} &  8.0 & 15.5 & 16.5 & 10.5 \\
length$+$char   & 6.5 & 7.5 & 16.5 & 7.0 & 26.5 & \textbf{67.0} &  3.5 &  7.0 &  7.5 & \textbf{22.5} \\
method$+$char   & 5.5 & 6.0 & 19.0 & 5.0 & 25.5 & \textbf{51.0} &  0.0 &  0.0 &  0.0 & \textbf{0.5} \\
length$+$method$+$char & 4.5 & 5.5 & 17.5 & 5.0 & 24.5 & \textbf{59.0} &  1.5 &  5.5 &  5.5 & \textbf{16.0} \\
\bottomrule
\end{tabular}
\end{table}

\subsection{Mixture-of-Agents}
\label{app:moa}
Mixture-of-Agents \citep{wang2025mixture} also has one model write its answer from the answers of other models. In MoA, each of these models is a large model that answers the question itself. We run its two-layer form on \textsc{Omega-Constraint} with the models of Table~\ref{tab:transfer-percond-math}. OLMo-2-32B and Qwen3-32B each answer the constrained question directly. Either of the two then serves as aggregator. It receives both answers with the Aggregate-and-Synthesize prompt of \citet{wang2025mixture} and writes the final answer. We use the same problems, greedy decoding, 2{,}048-token budget, and scoring as in Table~\ref{tab:transfer-percond-math}. In the accounting of Table~\ref{tab:compute}, this costs 0.4 to 1.0 times PCH, depending on the condition. To rule out a smaller budget as the reason for any gap, we also run OLMo-2-32B as aggregator with four answers, two from each 32B model, which costs at least as much as PCH.

Table~\ref{tab:moa} gives the results. With OLMo-2-32B as aggregator, PCH is above MoA in every constrained condition, by 5.5 to 33.5 points with two answers and by 20.0 to 30.5 points with four. MoA leads only at baseline with two answers (63.0 against 58.0), where Qwen3-32B already solves 70\% of the problems and the aggregator mostly adopts its answer. With Qwen3-32B as aggregator, PCH is above MoA in every condition, by 0.5 to 14.5 points.

\begin{table}[t]
\centering
\caption{Mixture-of-Agents (MoA) against PCH on \textsc{Omega-Constraint}, accuracy (\%). \emph{alone}: the aggregator or composer with no other answers. \emph{MoA, 2}: the aggregator receives one answer from each 32B model. \emph{MoA, 4}: two answers from each, at a cost at least that of PCH. \emph{PCH}: plain mode, with the best of the ten proposers (Table~\ref{tab:transfer-percond-math}). Bold marks the best per row and composer.}
\label{tab:moa}
\vspace{4pt}
\small
\setlength{\tabcolsep}{4pt}
\begin{tabular}{@{}lccccccc@{}}
\toprule
& \multicolumn{4}{c}{OLMo-2-32B as aggregator} & \multicolumn{3}{c}{Qwen3-32B as aggregator} \\
\cmidrule(lr){2-5}\cmidrule(lr){6-8}
Condition & alone & MoA, 2 & MoA, 4 & PCH & alone & MoA, 2 & PCH \\
\midrule
baseline        & 8.0 & \textbf{63.0} & 47.0 & 58.0 & 70.0 & 73.0 & \textbf{85.0} \\
length          & 8.0 & 39.0 & 44.5 & \textbf{72.5} &  9.0 & 12.0 & \textbf{22.0} \\
method          & 8.0 & 41.5 & 29.0 & \textbf{53.0} & 50.0 & 51.5 & \textbf{59.0} \\
char            & 6.0 & 46.5 & 30.5 & \textbf{59.0} &  0.5 &  2.0 & \textbf{3.5} \\
length$+$method & 8.0 & 37.5 & 45.5 & \textbf{67.0} &  8.0 &  9.5 & \textbf{10.5} \\
length$+$char   & 6.5 & 37.0 & 36.5 & \textbf{67.0} &  3.5 &  8.0 & \textbf{22.5} \\
method$+$char   & 5.5 & 45.5 & 24.5 & \textbf{51.0} &  0.0 &  0.0 & \textbf{0.5} \\
length$+$method$+$char & 4.5 & 36.0 & 39.0 & \textbf{59.0} &  1.5 &  4.0 & \textbf{16.0} \\
\bottomrule
\end{tabular}
\end{table}

\subsection{SciMON- and VirSci-style baselines}
\label{app:scimon}
SciMON \citep{wang2024scimon} and VirSci \citep{su2025many} were built for research ideation, and both use large models in every role. We adapt each to our setting with the same composers, problems, and decoding as PCH, and with no small proposer or divergent-word tuning. In the SciMON-style baseline, the composer generates 20 candidates itself. In place of SciMON's novelty check against prior work, we keep the 5 candidates that are most distant from each other in embedding space, and the same composer writes its answer from them. In the VirSci-style baseline, three copies of the composer answer on their own and then discuss for two rounds. In each round, every copy sees the others' answers and revises its own. A final vote keeps the majority answer. On \textsc{Omega} the copies sample at $T=0.7$ so that their answers differ.

Table~\ref{tab:scimon} gives the results on \textsc{Omega-Constraint} with OLMo-2-32B as composer. PCH is above both baselines in every condition (McNemar, $p<.001$). In the accounting of Table~\ref{tab:compute}, the SciMON-style baseline uses about 3 to 4.5 times the compute of PCH in four conditions (baseline, method, character, and method+character), and PCH still leads there by 30.5 to 42.0 points. On DRAT, neither baseline improves on the composer alone, and PCH improves both composers. OLMo-2-32B rates 2.34 alone, 2.32 SciMON-style, 2.25 VirSci-style, and 3.17 with PCH. Qwen3-32B rates 2.10, 1.95, 2.01, and 2.48. Both baselines use more compute than PCH on DRAT, because the 32B composer does the work of the 135M proposer.
\begin{table}[t]
\centering
\caption{SciMON- and VirSci-style baselines against PCH on \textsc{Omega-Constraint}, with OLMo-2-32B as composer, accuracy (\%). \emph{alone}: the composer with no candidates. \emph{PCH}: plain mode, with the best of the ten proposers (Table~\ref{tab:transfer-percond-math}). Bold marks the best per row.}
\label{tab:scimon}
\vspace{4pt}
\small
\setlength{\tabcolsep}{6pt}
\begin{tabular}{@{}lcccc@{}}
\toprule
Condition & alone & SciMON-style & VirSci-style & PCH \\
\midrule
baseline        & 8.0 & 27.5 &  7.5 & \textbf{58.0} \\
length          & 8.0 &  7.5 &  6.0 & \textbf{72.5} \\
method          & 8.0 & 20.5 & 15.0 & \textbf{53.0} \\
char            & 6.0 & 17.0 &  4.5 & \textbf{59.0} \\
length$+$method & 8.0 & 14.0 &  6.0 & \textbf{67.0} \\
length$+$char   & 6.5 &  7.5 &  4.5 & \textbf{67.0} \\
method$+$char   & 5.5 & 18.0 &  5.0 & \textbf{51.0} \\
length$+$method$+$char & 4.5 &  8.5 &  7.0 & \textbf{59.0} \\
\bottomrule
\end{tabular}
\end{table}

\section{Compute and software environment}
\label{app:compute}
All open-weight models were served and fine-tuned on an HPC cluster with NVIDIA A100 (80\,GB), RTX PRO 6000, and A40 GPUs, using the software listed in \S\ref{app:libraries}. The API models were queried through their providers.

\subsection{Compute resources}
\label{app:compute-resources}
The reported experiments took about 5{,}200 GPU-hours, nearly all in inference, with roughly 3{,}300 for PCH (about 950 for candidate generation and 2{,}300 for composition, over DRAT and the 1{,}560-run transfer grid), 1{,}500 for LLM judging and compliance checks, and 350 for evaluating the locally served models on the remaining experiments. Fine-tuning the proposers (Appendix~\ref{app:proposer-ft}) took about 10 GPU-hours in total.
The API models (gpt-4.1, gpt-5.5, gpt-5.4-mini, claude-sonnet-4.6, and kimi-k2-thinking) cost roughly \$600--700 in total.

\subsection{Libraries}
\label{app:libraries}
Table~\ref{tab:libraries} lists the software used.
\begin{table}[H]
\centering
\caption{Software used, with version, license, and GitHub repository.}
\label{tab:libraries}
\vspace{4pt}
\footnotesize
\setlength{\tabcolsep}{5pt}
\renewcommand{\arraystretch}{1.15}
\begin{tabular*}{\textwidth}{@{\extracolsep{\fill}}l l l l@{}}
\toprule
Library & Version & License & Repository \\
\midrule
PyTorch & 2.12.0 & BSD-3-Clause & \href{https://github.com/pytorch/pytorch}{\texttt{pytorch/pytorch}} \\
Transformers & 5.9.0 & Apache-2.0 & \href{https://github.com/huggingface/transformers}{\texttt{huggingface/transformers}} \\
PEFT & 0.20.0 & Apache-2.0 & \href{https://github.com/huggingface/peft}{\texttt{huggingface/peft}} \\
Accelerate & 1.13.0 & Apache-2.0 & \href{https://github.com/huggingface/accelerate}{\texttt{huggingface/accelerate}} \\
Datasets & 4.8.5 & Apache-2.0 & \href{https://github.com/huggingface/datasets}{\texttt{huggingface/datasets}} \\
sentence-transformers & 5.5.1 & Apache-2.0 & \href{https://github.com/UKPLab/sentence-transformers}{\texttt{UKPLab/sentence-transformers}} \\
NumPy & 2.4.6 & BSD-3-Clause & \href{https://github.com/numpy/numpy}{\texttt{numpy/numpy}} \\
SymPy & 1.14.0 & BSD-3-Clause & \href{https://github.com/sympy/sympy}{\texttt{sympy/sympy}} \\
SciPy & 1.17.1 & BSD-3-Clause & \href{https://github.com/scipy/scipy}{\texttt{scipy/scipy}} \\
pandas & 3.0.3 & BSD-3-Clause & \href{https://github.com/pandas-dev/pandas}{\texttt{pandas-dev/pandas}} \\
Matplotlib & 3.11.1 & PSF-based & \href{https://github.com/matplotlib/matplotlib}{\texttt{matplotlib/matplotlib}} \\
NLTK & 3.9.4 & Apache-2.0 & \href{https://github.com/nltk/nltk}{\texttt{nltk/nltk}} \\
wordfreq & 3.1.1 & Apache-2.0 & \href{https://github.com/rspeer/wordfreq}{\texttt{rspeer/wordfreq}} \\
OpenAI SDK & 2.40.0 & Apache-2.0 & \href{https://github.com/openai/openai-python}{\texttt{openai/openai-python}} \\
Anthropic SDK & 0.125.0 & MIT & \href{https://github.com/anthropics/anthropic-sdk-python}{\texttt{anthropics/anthropic-sdk-python}} \\
\bottomrule
\end{tabular*}
\end{table}

\end{document}